%% file: main.tex
\documentclass{article} 
\usepackage{iclr2027_conference,times}

\input{math_commands.tex}

\usepackage{booktabs}
\usepackage{adjustbox}
\usepackage[table]{xcolor}
\definecolor{lightblue}{RGB}{230,230,255}
\usepackage{hyperref}
\usepackage{url}

\usepackage[table]{xcolor}
\usepackage{graphicx}
\usepackage{subcaption}
\usepackage{bbm}
\usepackage{amsmath}
\usepackage{wrapfig}
\usepackage{algorithm}
\usepackage{multirow}
\usepackage{algpseudocode}
\title{Extra Dimensions, Simpler Flows: Accelerating Flow Matching Training with Pretrained Visual Representations}

\author{%
  Zhenyu~Gu\textsuperscript{1},
  Yubin~Guo\textsuperscript{2},
  Jiacheng~Sun\textsuperscript{3},
  Ping~Luo\textsuperscript{4},
  Hongyuan~Zhang\textsuperscript{4,}\thanks{Corresponding author.}\\[4pt]
  \normalfont\small
  \textsuperscript{1}Research Institute of Intelligent Complex Systems, Fudan University\\
  \normalfont\small
  \textsuperscript{2}School of Computer Science and Technology, University of Science and Technology of China\\
  \normalfont\small
  \textsuperscript{3}Huawei Foundation Model Department,
  \textsuperscript{4}The University of Hong Kong\\[2pt]
    \normalfont\small\ttfamily
    \{\href{mailto:mguzhenyu@outlook.com}{mguzhenyu@outlook.com},
    \href{mailto:hyzhang98@gmail.com}{hyzhang98@gmail.com}\}%
}
\iclrfinalcopy

\begin{document}
\setcounter{footnote}{1}

\maketitle

\input{sec/abstract}

\input{sec/introduction}
\input{sec/related}

\input{sec/method}

\input{sec/Experiments}
\input{sec/conclusion}
\subsection*{Acknowledgement}
This paper was partially supported by the General Research Fund of Hong Kong ID 17208825 and 17209324.
\subsection*{AI Use Statement}
We used generative AI tools to assist with manuscript translation, 
grammar checking, data preprocessing, and code writing. 
The authors reviewed the AI-assisted text and code for accuracy 
and correctness and take full responsibility for the final manuscript 
and implementation.
\bibliography{iclr2027_conference}
\bibliographystyle{iclr2027_conference}
 \clearpage\newpage
 \input{sec/appendix}

\end{document}

%% file: math_commands.tex
\usepackage{amsmath,amsfonts,bm}

\def\eqref#1{equation~\ref{#1}}

\def\1{\bm{1}}

\DeclareMathAlphabet{\mathsfit}{\encodingdefault}{\sfdefault}{m}{sl}
\SetMathAlphabet{\mathsfit}{bold}{\encodingdefault}{\sfdefault}{bx}{n}



%% file: sec/abstract.tex
\begin{abstract}
It is an effective strategy to accelerate the training of diffusion and flow-based generative models by jointly modeling image latent features and semantic representations extracted from pretrained vision encoders. However, stronger
encoders do not always improve generation quality and can hinder
optimization. We show that a semantic representation reduces velocity
ambiguity only when it provides velocity-relevant information that is
unavailable from the noisy image state, thereby distinguishing
otherwise ambiguous velocity targets. Motivated by this insight, we propose Joint Semantic Flow Matching
(JsFlow), which jointly transports the image state and semantic
variables from multiple pretrained encoders. JsFlow accelerates semantic
transport to provide more informative semantic states throughout the
trajectory. Joint image--semantic prediction can still introduce
gradient interference through the shared backbone. To address this
issue, we predict semantic velocities through a separate branch that
takes detached backbone features as input. This preserves semantic
guidance during transport while preventing semantic-loss gradients from
updating the image backbone. On ImageNet $256\times256$, JsFlow with LightningDiT-XL/1 achieves an
unguided FID of $5.91$ after only $50$K iterations. It outperforms
SiT-XL/2 trained for $7$M iterations (FID $8.30$) and
LightningDiT-XL/1 trained for $4$M iterations (FID $6.47$), requiring only $1/140$ and $1/80$ of their training iterations, respectively.
\end{abstract}


\begin{figure*}[!htbp]
    \centering
    \includegraphics[width=0.95\textwidth]{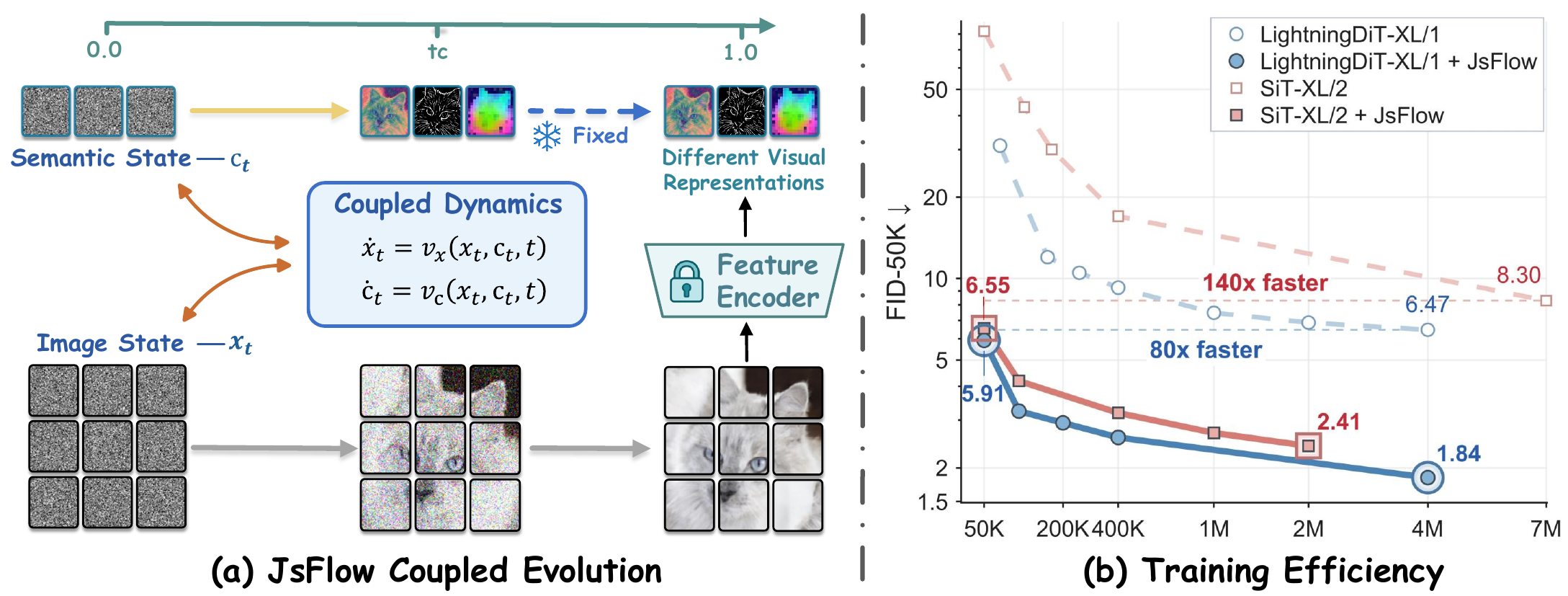}
    \caption{
    \textbf{(a) JsFlow Coupled Evolution.}
    JsFlow jointly evolves the image state \(x_t\) and multi-view semantic state \(c_t\) through coupled dynamics. The semantic state evolves towards high-level class tokens extracted from multiple pretrained encoders, reaching fixed semantic anchors at \(t_c<1\), while the image state continues evolving.
    \textbf{(b) Training Efficiency.}
JsFlow uses approximately $80\times$ and $140\times$ fewer training iterations than LightningDiT-XL/1 and SiT-XL/2, respectively.
    }
    \label{fig:jsflow_overview}
\end{figure*}

%% file: sec/introduction.tex
\section{Introduction}

Flow Matching (FM) learns continuous velocity fields that transport samples from a simple prior distribution to the data distribution along continuous probability paths, providing a flexible and effective framework for high-quality image generation. \citep{lipman2023flow,liu2023rectified,albergo2023interpolants,sit}.
However, it still requires substantial training computation to achieve high quality generation\citep{dit,esser2024scaling}.
Recent methods improve training efficiency through pretrained visual
representations, using feature alignment \citep{repa,repae},
semantic conditioning \citep{li2024rcg}, or enriched latent
spaces \citep{lightningdit,rae}.
In particular, jointly modeling latent image and high-level semantics
has emerged as an effective approach to accelerating convergence and
improving generation quality \citep{reg,redi,sfd}.

\begin{figure}[t]
    \centering
    \includegraphics[width=0.95\linewidth]{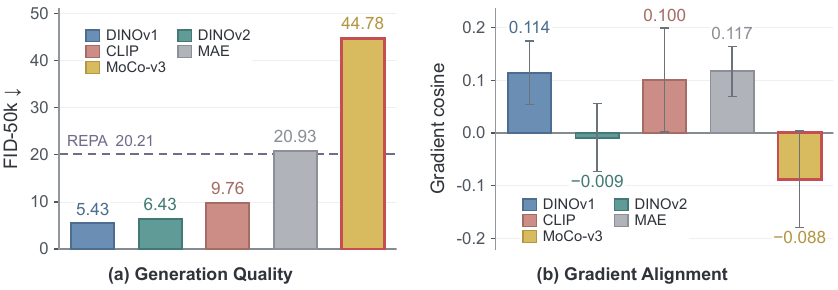}
    \caption{
    \textbf{Joint image--semantic modeling with different  visual representations.}
    \textbf{(a) Generation Quality.}
    Different visual representations yield different generation performance. MoCo-v3 features substantially degrade FID-50K compared with the REPA baseline.
    \textbf{(b) Gradient Alignment.}
    Cosine similarity between the semantic-loss and image-loss gradients on the shared backbone. Negative values indicate conflicting update directions.
    }
    \label{fig:encoder_comparison}
\end{figure}

However, strong visual representations do not uniformly benefit generation.
Generation quality varies substantially with the choice of pretrained
visual encoder used to extract the global class token for the evolving
semantic representation (see Fig.~\ref{fig:encoder_comparison}(a)), and some exhibit
conflicting semantic and image gradients on the shared backbone
(see Fig.~\ref{fig:encoder_comparison}(b)).
Such interference is also recognized in multi-task
optimization \citep{yu2020pcgrad,liu2021cagrad}.
These observations raise a central question:
\textbf{\emph{What kind of semantic representation simplifies generative learning?}}

We study this problem through velocity ambiguity. Different noise--data
pairs may share an intermediate state but have different target
velocities, creating a one-to-many mapping whose conditional variance is
irreducible under the squared loss. Prior work reduces this ambiguity
through improved couplings or lower target variance
\citep{pooladian2023multisample,yang2026stable}. We prove that semantic
augmentation cannot increase this variance and reduces it when the
semantic representations distinguish ambiguous velocity targets.

Inspired by this insight, we propose Joint Semantic Flow Matching (JsFlow).
JsFlow augments the image state with multiple semantic variables derived
from global class tokens extracted by CLIP, DINOv1, and DINOv2
\citep{clip,dino,dinov2}. It jointly transports the image and semantic
variables, with semantic transport finishing earlier at $t_c<1$. The
semantic endpoints are then held fixed as anchors for the remaining
image transport. We further introduce an enhanced variant,
$\mathrm{JsFlow}^{\dagger}$, which predicts semantic velocities through
a dedicated branch. This design prevents semantic supervision from updating the image
backbone. 

Our main contributions are summarized as follows:

\smallskip
\noindent\textbullet\enspace
We prove that semantic representations reduce velocity ambiguity
when they provide information beyond the image state, explaining when
visual representations benefit FM.

\smallskip
\noindent\textbullet\enspace
We propose JsFlow, which jointly transports images and multiple
semantic representations, with semantics completed early to guide the
remaining image transport. We further introduce
$\mathrm{JsFlow}^{\dagger}$ to decouple semantic supervision from the
image backbone.

\smallskip
\noindent\textbullet\enspace
JsFlow consistently accelerates convergence across model scales
and backbones. On ImageNet $256\times256$, JsFlow achieves an unguided
FID of \textbf{5.91} after \textbf{50K} iterations.
$\mathrm{JsFlow}^{\dagger}$ further improves the FID to
\textbf{5.44}. 
After \textbf{4M} iterations, JsFlow reaches FIDs of \textbf{1.84}
without guidance and \textbf{1.18} with guidance.


%% file: sec/related.tex
\section{Related Work}


\begingroup
\subsection{Semantic Representation-Enhanced Generative Models}
Visual representations play several roles in diffusion and flow models~\citep{xu2026representation}.
RAE, RecTok, and VTP incorporate semantic information into visual tokenization~\citep{rae,rectok,vtp}, while REPA and REPA-E align intermediate features with pretrained representations~\citep{repa,repae}.
REG and ReDi jointly generate image latents and semantic features~\citep{reg,redi}.
SFD uses separate schedules for semantics and texture~\citep{sfd}, while Latent Forcing generates latent structure ahead of pixels~\citep{latentforcing}.
JsFlow asks when semantic features reduce the conditional variance of image-velocity targets.
We show that this reduction occurs precisely when conditioning on semantics changes the mean velocity at a given image state and time.
\par
\endgroup
   
\subsection{Variance Reduction in Diffusion and Flow Models}
Variance reduction has been widely explored to stabilize diffusion and flow model training. Existing diffusion methods use timestep importance sampling or control variates to reduce gradient noise  \citep{nichol2021improved,jeha2024variance}, while Stable Target Field and nearest-neighbor estimators aggregate multiple conditional scores into more stable targets  \citep{xu2023stable,niedoba2024nearest}. In Flow Matching, OT-CFM and Multisample Flow Matching redesign source--target couplings  \citep{tong2024improving,pooladian2023multisample}, stream-level Flow Matching models multiple stochastic paths  \citep{wei2025stream}, and Stable Velocity aggregates multiple reference velocities  \citep{yang2026stable}.
Complementary semantic representations can reduce ambiguity in
image-velocity targets and provide more stable
estimates.




%% file: sec/method.tex
\section{Method}
In this section, we develop JsFlow by extending FM to joint
image--semantic transport. Section~3.1 reviews FM through
stochastic interpolants. Section~3.2 defines joint FM in an
augmented state space. Section~3.3 shows how semantic augmentation
reduces velocity ambiguity. Based on this analysis, Section~3.4 presents
the main designs of JsFlow.

\subsection{Preliminaries}
    We present a brief overview of flow and diffusion-based models through the unified perspective of stochastic interpolants. 
    
    \textbf{Flow Matching.}
    FM learns a continuous transport from a simple prior distribution to the data distribution through a time-dependent velocity field.
    Let $\mathbf{x}_1 \sim p_{\mathrm{data}}$ denote a data sample and
    $\boldsymbol{\epsilon} \sim \mathcal{N}(\mathbf{0},\mathbf{I})$ denote Gaussian noise.
    Following the stochastic-interpolant formulation, we define a probability path
    \begin{equation}
        \mathbf{x}_t
        =
        \alpha_t \mathbf{x}_1
        +
        \sigma_t \boldsymbol{\epsilon},
        \qquad t\in[0,1],
    \end{equation}
    where $\alpha_t$ and $\sigma_t$ smoothly interpolate between noise and data, satisfying
    $\alpha_0=0$, $\sigma_0=1$, $\alpha_1=1$, and $\sigma_1=0$.
    The corresponding conditional velocity is
    \begin{equation}
        \mathbf{u}_t
        =
        \frac{d\mathbf{x}_t}{dt}
        =
        \dot{\alpha}_t\mathbf{x}_1
        +
        \dot{\sigma}_t\boldsymbol{\epsilon}.
    \end{equation}
    
    FM trains a neural velocity field $\mathbf{v}_{\theta}(\mathbf{x}_t,t)$ to predict this conditional velocity by minimizing
    \begin{equation}
        \mathcal{L}_{\mathrm{FM}}(\theta)
        =
        \mathbb{E}_{\mathbf{x}_1,\boldsymbol{\epsilon},t}
        \left[
            \left\|
            \mathbf{v}_{\theta}(\mathbf{x}_t,t)
            -
            \mathbf{u}_t
            \right\|_2^2
        \right].
    \end{equation}
    Under this squared regression objective, the population-optimal velocity field is given by the conditional expectation
    \begin{equation}
        \mathbf{v}(\mathbf{x},t)
        =
        \mathbb{E}
        \left[
            \mathbf{u}_t
            \mid
            \mathbf{x}_t=\mathbf{x}
        \right].
    \end{equation}
    Thus, $\mathbf{v}(\mathbf{x},t)$ averages the velocities of all conditional transport paths that reach the same intermediate state $\mathbf{x}$ at time $t$.
    At inference time, samples are generated by integrating the learned ODE
    $\dot{\mathbf{x}}_t=\mathbf{v}_{\theta}(\mathbf{x}_t,t)$
    from the prior distribution at $t=0$ to the data distribution at $t=1$.

\subsection{Joint Flow Matching in an Augmented State Space}
\label{sec:joint_flow}

\textbf{Joint image--semantic transport.}
Given an image, let $\mathbf{X}_1$ denote its VAE latent and
$\mathbf{C}_1$ its semantic representation, with independent Gaussian sources
$\mathbf{X}_0,\mathbf{C}_0\sim\mathcal{N}(\mathbf{0},\mathbf{I})$.
We lift Flow Matching to the augmented state
$\mathbf{Z}_t=[\mathbf{X}_t;\mathbf{C}_t]$ by defining
\begin{equation}
\mathbf{X}_t
=
(1-\alpha(t))\mathbf{X}_0+\alpha(t)\mathbf{X}_1,
\qquad
\mathbf{C}_t
=
(1-\beta(t))\mathbf{C}_0+\beta(t)\mathbf{C}_1,
\label{eq:augmented_path}
\end{equation}
where $\alpha(t)$ and $\beta(t)$ independently control the generation
progress of image and semantic coordinates, satisfying
$\alpha(0)=\beta(0)=0$ and $\alpha(1)=\beta(1)=1$.

The corresponding conditional velocity is
\begin{equation}
\mathbf{U}_Z(t)
:=
\begin{bmatrix}
\mathbf{U}_X(t)\\
\mathbf{U}_C(t)
\end{bmatrix}
=
\begin{bmatrix}
\dot{\alpha}(t)(\mathbf{X}_1-\mathbf{X}_0)\\
\dot{\beta}(t)(\mathbf{C}_1-\mathbf{C}_0)
\end{bmatrix}.
\label{eq:augmented_velocity}
\end{equation}
JsFlow models this joint field with a shared network,
$\mathbf{v}_\theta^Z(\mathbf{Z}_t,t)
=
[\mathbf{v}_\theta^X(\mathbf{Z}_t,t);
 \mathbf{v}_\theta^C(\mathbf{Z}_t,t)]$,
and optimizes
\begin{equation}
\mathcal{L}
=
\underbrace{
\mathbb{E}\!\left[
\left\|
\mathbf{v}_{\theta}^{X}(\mathbf{Z}_t,t)
-
\mathbf{U}_X(t)
\right\|_2^2
\right]
}_{\mathcal{L}_{\mathrm{img}}\;(\text{image loss})}
+
\lambda_C
\underbrace{
\mathbb{E}\!\left[
\left\|
\mathbf{v}_{\theta}^{C}(\mathbf{Z}_t,t)
-
\mathbf{U}_C(t)
\right\|_2^2
\right]
}_{\mathcal{L}_{C}\;(\text{semantic loss})}.
\end{equation}

Here, $\lambda_C$ controls the strength of semantic supervision.
Since our primary goal is image generation, the following analysis focuses
on the image branch. Importantly, semantics are not merely auxiliary targets:
they form jointly transported coordinates of the augmented generative state.

\subsection{Semantic Augmentation Reduces Velocity Ambiguity}
\label{sec:variance}

We next characterize when augmenting the image state with semantics can
simplify velocity prediction. Under the squared Flow Matching objective,
uncertainty in the conditional velocity target appears as an irreducible
component of the regression risk.


\textbf{Intrinsic velocity ambiguity.}
Let $\mathcal{D}$ index a random training run,
$\widehat{\mathbf{v}}_{\mathcal{D}}(\mathbf{X}_t,t)$ denote its velocity
predictor, and
$\overline{\mathbf{v}}(\mathbf{X}_t,t)
:=\mathbb{E}_{\mathcal{D}}[
\widehat{\mathbf{v}}_{\mathcal{D}}(\mathbf{X}_t,t)]$
denote the mean prediction across training runs.

\noindent
\textbf{Theorem 1 (Bias--variance decomposition of Flow Matching).}
For squared FM regression,
\begin{align}
&
\mathbb{E}_{\mathcal{D},\,\mathbf{U}_X(t)\mid\mathbf{X}_t,t}\!\left[
\left\|
\widehat{\mathbf{v}}_{\mathcal{D}}(\mathbf{X}_t,t)
-
\mathbf{U}_X(t)
\right\|_2^2
\mid \mathbf{X}_t,t
\right]
\nonumber\\
&=
\underbrace{
\left\|
\overline{\mathbf{v}}(\mathbf{X}_t,t)
-
\mathbb{E}\!\left[
\mathbf{U}_X(t)\mid\mathbf{X}_t,t
\right]
\right\|_2^2
}_{\text{squared bias}}
+
\underbrace{
\operatorname{tr}\operatorname{Cov}_{\mathcal{D}}\!\left(
\widehat{\mathbf{v}}_{\mathcal{D}}(\mathbf{X}_t,t)
\right)
}_{\text{estimation variance}}
+
\underbrace{
\operatorname{tr}\operatorname{Cov}\!\left(
\mathbf{U}_X(t)\mid\mathbf{X}_t,t
\right)
}_{\text{irreducible velocity variance}}.
\label{eq:fm_bias_variance}
\end{align}
The proof is deferred to Appendix~\ref{app:main_proofs}.

Thus, the population-optimal predictor is
$\mathbf{v}_{X}^{\star}
=
\mathbb{E}[\mathbf{U_X}(t)\mid\mathbf{X}_t,t]$,
and its minimum achievable risk is
\begin{equation}
\mathcal{L}_{\mathrm{FM}}^{\star}(t)
=
\mathbb{E}
\left[
    \operatorname{Tr}
    \operatorname{Cov}
    \left(
        \mathbf{U}_X(t)\mid\mathbf{X}_t,t
    \right)
\right].
\label{eq:bayes_velocity_risk}
\end{equation}
We refer to this irreducible uncertainty as \emph{velocity ambiguity}.
It creates a one-to-many mapping from an observed state to its target
velocities, making the velocity field harder for a neural network to
learn. This ambiguity cannot be eliminated by optimization alone.

\textbf{Reducing ambiguity through semantic augmentation.}
The same decomposition applies after adding semantic variables to the
state. We define the irreducible variances conditioned on the image-only and
augmented states by
\begin{align}
\mathcal{V}_{X}(t)
&=
\mathbb{E}
\left[
\operatorname{Tr}
\operatorname{Cov}
\left(
\mathbf{U}_X(t)\mid\mathbf{X}_t,t
\right)
\right],\quad
\mathcal{V}_{Z}(t)
=
\mathbb{E}
\left[
\operatorname{Tr}
\operatorname{Cov}
\left(
\mathbf{U}_X(t)\mid\mathbf{Z}_t,t
\right)
\right].
\end{align}

\noindent
\textbf{Theorem 2 (Semantic augmentation reduces velocity ambiguity).}
The reduction in the minimum achievable image-velocity regression risk is
\begin{align}
\Delta\mathcal{L}_{\mathrm{img}}^{\star}(t)
:=
\mathcal{V}_{X}(t)-\mathcal{V}_{Z}(t)
=
\mathbb{E}
\left[
\left\|
\mathbb{E}
\left[
\mathbf{U}_X(t)\mid\mathbf{Z}_t,t
\right]
-
\mathbb{E}
\left[
\mathbf{U}_X(t)\mid\mathbf{X}_t,t
\right]
\right\|_2^2
\right]
\ge 0 .
\label{eq:semantic_variance_reduction}
\end{align}
The proof is provided in Appendix \ref{app:main_proofs}.

Theorem~2 shows that semantic augmentation never increases the
irreducible image-velocity variance. It reduces the variance only when
$\mathbf{C}_t$ provides velocity information not contained in
$\mathbf{X}_t$. No reduction occurs when
$\mathbb{E}[\mathbf{U}_X(t)\mid\mathbf{Z}_t,t]
=
\mathbb{E}[\mathbf{U}_X(t)\mid\mathbf{X}_t,t]$
almost surely. The variance becomes zero if $\mathbf{Z}_t$ fully
determines $\mathbf{U}_X(t)$. Thus, a useful semantic coordinate only
needs to resolve the velocity uncertainty left by $\mathbf{X}_t$. 

\begingroup

\noindent
\textbf{Theorem 3 (Velocity variance controls the stochastic convergence term).}
Under the smoothness, bounded-Jacobian, and gradient-variance
assumptions stated in Appendix~\ref{app:further_analysis},
unbiased minibatch SGD with batch size $B$ and constant step size
$\eta\leq 1/L_{\mathcal L}$ satisfies
\begin{align}
\frac{1}{T}\sum_{k=0}^{T-1}
\mathbb{E}\left[
\|\nabla\mathcal{L}(\theta_k)\|_2^2
\right]
\leq
\frac{2\bigl(\mathcal{L}(\theta_0)-\mathcal{L}^{\star}\bigr)}
{\eta T}
+
\frac{L_{\mathcal L}\eta}{B}
\left(
\sigma_{\mathrm{state}}^2
+G^2\overline{\mathcal{V}}_Z
\right).
\label{eq:sgd_convergence_velocity_variance}
\end{align}
The proof is provided in Appendix~\ref{app:further_analysis}.

Theorem~3 characterizes how conditional velocity variance affects
optimization convergence: under otherwise comparable conditions,
reducing this variance decreases the stochastic term in the
convergence bound. Together with Theorem~2, this provides a
theoretical basis for semantic augmentation to improve training
convergence by reducing velocity uncertainty.

\par
\endgroup



\subsection{Semantic-Guided Velocity Simplification}
\label{sec:semantic_simplification}
To reduce the irreducible velocity variance, standard JsFlow combines multi-view semantic
augmentation with asynchronous transport. We further enhance JsFlow with gradient decoupling and denote this variant by $\mathrm{JsFlow}^{\dagger}$.

\textbf{Multi-view semantic augmentation.}
We augment the image state with multiple semantic coordinates:
\begin{equation}
\mathbf{Z}_t
=
\left[
\mathbf{X}_t^\top,
\mathbf{C}_t^{(1)\top},
\ldots,
\mathbf{C}_t^{(K)\top}
\right]^\top.
\end{equation}
Motivated by Corollary 1, additional views can reduce irreducible velocity
ambiguity when they provide information not already captured by the
current state. We use global class tokens from CLIP, DINOv2, and DINOv1 as
complementary semantic representations.

\textbf{Semantic-first asynchronous transport.}
We let semantic transport finish before image transport by setting
$\beta(t)=1$ for $t\geq t_c$, where $t_c<1$. 
Consequently, for $t\geq t_c$,
\begin{equation}
\mathbf{C}_t=\mathbf{C}_1,
\quad
\dot{\mathbf{C}}_t
=
\mathbf{0}.
\end{equation}
Accelerating semantic transport makes richer semantic information
available at each intermediate time. This design strengthens semantic
conditioning throughout image transport and helps reduce image velocity
ambiguity across the entire trajectory.

\textbf{Gradient-decoupled semantic prediction.}
To prevent semantic supervision from directly interfering with image
optimization, $\mathrm{JsFlow}^{\dagger}$ predicts semantic velocities
through a dedicated branch. The semantic branch takes features from the image backbone as input.
We detach these features before passing them to the branch, so the
semantic loss does not update the image backbone. Considering this branch introduces
additional parameters and computation, we include it only in the
enhanced variant.

\textbf{Representation alignment.}
Both standard JsFlow and $\mathrm{JsFlow}^{\dagger}$ use REPA to align
intermediate image features with DINOv2 patch features extracted from
clean images. This patch-level supervision complements the global
semantic tokens used for joint transport.

\textbf{Training objective.}
We train  both JsFlow and $\mathrm{JsFlow}^{\dagger}$ using the
following objective:
\begin{equation}
\mathcal{L}_{\mathrm{JsFlow}}
=
\mathcal{L}_{\mathrm{img}}
+\lambda_C\mathcal{L}_C
+\lambda_{\mathrm{REPA}}\mathcal{L}_{\mathrm{REPA}},
\end{equation}
where $\mathcal{L}_{\mathrm{img}}$ and $\mathcal{L}_C$ supervise the
image and semantic velocities, respectively, and
$\mathcal{L}_{\mathrm{REPA}}$ provides representation-level
supervision. 

Implementation details, comparisons with related methods, and analyses
of how the individual designs affect velocity variance are provided in
Appendix~\ref{app:implementation}.

%% file: sec/Experiments.tex
\section{Experiments}
We validate the performance of JsFlow and analyze the effect of its key designs through extensive experiments. In particular, we investigate the following questions:
\begin{figure*}[t]
    \centering
    \includegraphics[width=1\textwidth]{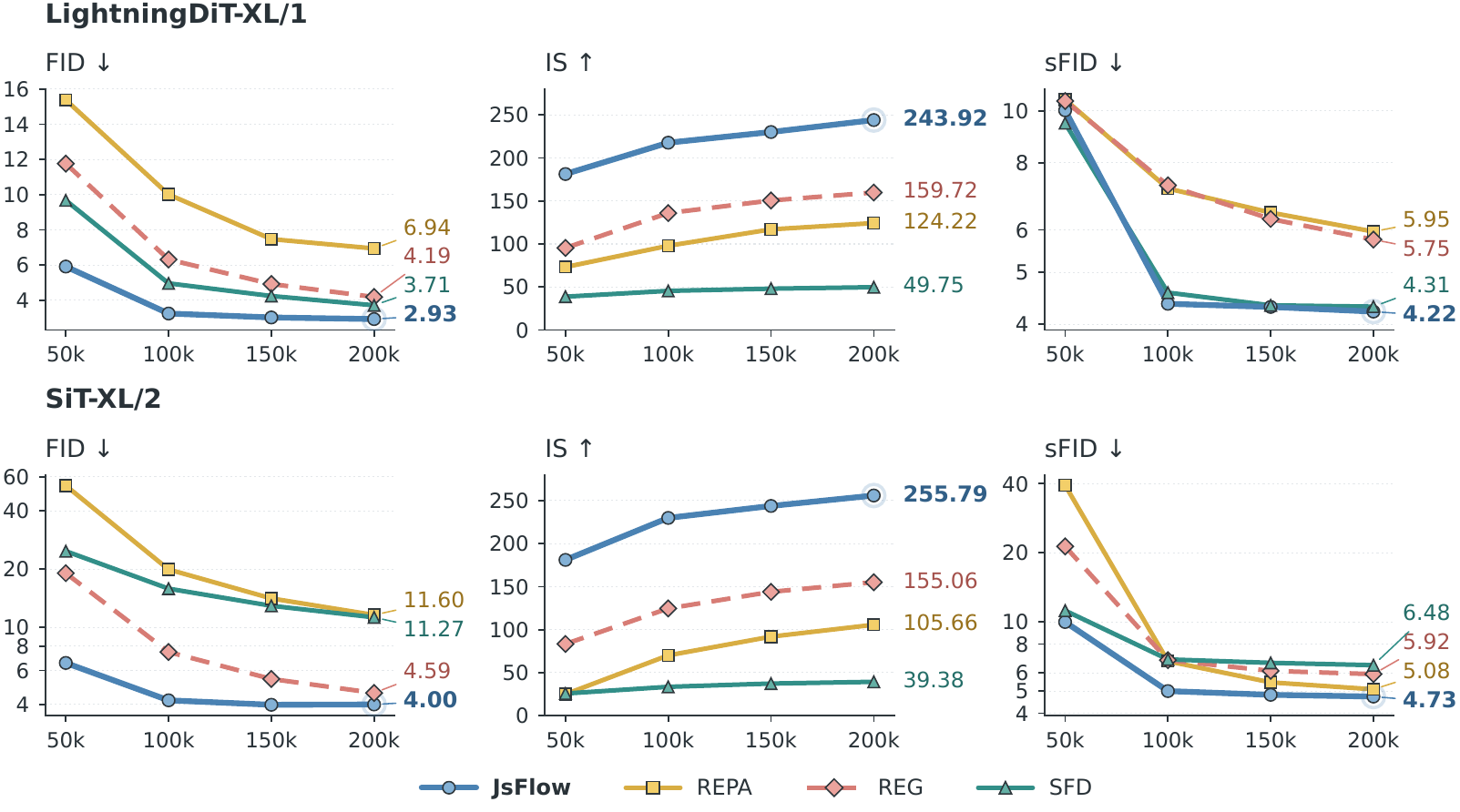}
    \caption{\textbf{Training convergence comparison on ImageNet $256\times256$.}
        We compare JsFlow with representative representation-enhanced baselines on LightningDiT-XL/1 and SiT-XL/2. All models are trained with a learning rate of \(2\times10^{-4}\). JsFlow consistently achieves better FID, sFID, and IS, demonstrating faster convergence across both backbones.
    }
    \label{fig:training_convergence}
\end{figure*}
\begin{enumerate}
    \item[\textbf{Q1}] Can JsFlow significantly improve generation performance? (Section 4.2)
    \item[\textbf{Q2}] What are the contributions of the proposed components in JsFlow? (Section 4.3)
    \item[\textbf{Q3}] Can the empirical gains of JsFlow be explained from the perspective of velocity ambiguity reduction? (Section 4.4)
\end{enumerate}

\subsection{Setup}
\label{sec:setup}
\textbf{Implementation details.}
We conduct class-conditional generation experiments on ImageNet
\citep{imagenet} at $256\times256$ resolution using LightningDiT-XL/1
\citep{lightningdit} and SiT-XL/2 \citep{sit}. LightningDiT uses VA-VAE
to produce $16\times16\times32$ image latents, whereas SiT uses
SD-VAE \citep{latent_diffusion} to produce
$32\times32\times4$ latents. Unless otherwise specified, JsFlow uses
3 semantic tokens from frozen CLIP ViT-B, DINOv1 ViT-B, and DINOv2
ViT-B encoders \citep{clip,dino,dinov2}. We train all models with AdamW
\citep{adamw} and a global batch size of $256$. We set
$\lambda_C=0.03$, $\lambda_{\mathrm{REPA}}=0.5$, and $t_c=0.7$.
Additional implementation details are provided in the Appendix.

\textbf{Sampling.}
We generate samples from EMA model weights using an Euler Maruyama sampler \citep{sit} with $250$ sampling steps unless otherwise stated. For evaluations with classifier-free guidance
(CFG) \citep{classifier_free_guidance}, we apply class-label guidance with image CFG \(w_1=3.0\) and semantic CFG \(w_2=1.25\). 

\textbf{Evaluation protocol.}
We report Fr\'echet Inception Distance (FID) \citep{fid}, spatial FID (sFID) \citep{sfid}, Inception Score (IS) \citep{inception_score}, and Precision (Prec.) and Recall (Rec.) \citep{precision_recall}. All metrics are computed on $50$K generated images unless otherwise specified.

\subsection{Generation Performance}

\begin{table*}[t]
    \centering

    \begin{minipage}[t]{0.36\textwidth}
        \centering
        \small

        \caption{
            \textbf{FID comparison on ImageNet $256\times256$ without guidance}
            across different model sizes and training iterations.
        }
        \label{tab:imagenet256_nocfg}

        \begin{adjustbox}{max width=\linewidth}
        \begin{tabular}{l c c c}
            \toprule
            \textbf{Model} & \textbf{\#Params} & \textbf{Iter.} & \textbf{FID$\downarrow$} \\
            \midrule

            DiT-B/2                       & 130M & 400K & 42.89 \\
            LightningDiT-B/1              & 130M & 400K & 22.63 \\
             + REPA                   & 130M & 400K & 21.42 \\
             + REG                    & 132M & 400K & 11.04 \\
            \rowcolor{lightblue}
             + JsFlow (Ours)          & 143M & 400K & \textbf{7.25} \\

            \midrule

            DiT-L/2                       & 458M & 400K & 23.31 \\
            LightningDiT-L/1              & 458M & 400K & 10.11 \\
             + REPA                   & 458M & 400K & 7.46 \\
             + REG                    & 460M & 400K & 3.86 \\
            \rowcolor{lightblue}
             + JsFlow (Ours)          & 474M & 400K & \textbf{2.53} \\

            \midrule

            DiT-XL/2                      & 675M & 400K & 19.51 \\
            DiT-XL/2                      & 675M & 7M   & 9.58 \\

            LightningDiT-XL/1             & 675M & 400K & 9.26 \\
            LightningDiT-XL/1             & 675M & 4M   & 6.47 \\

             + REPA                   & 675M & 400K & 6.49\\
             + REPA                   & 675M & 4M   & 5.86 \\

             + REG                    & 677M & 400K & 3.29 \\
             + REG                    & 677M & 4M   & 2.20 \\

            \rowcolor{lightblue}
             + JsFlow (Ours)          & 684M & 50K  & 5.91 \\
            \rowcolor{lightblue}
             + JsFlow$^{\dagger}$ (Ours)          & 784M & 50K  & 5.44 \\
            \rowcolor{lightblue}
             + JsFlow (Ours)          & 684M & 100K & 3.24 \\
            \rowcolor{lightblue}
             + JsFlow (Ours)          & 684M & 400K & 2.59 \\
            \rowcolor{lightblue}
             + JsFlow$^{\dagger}$ (Ours)          & 784M & 400K  & 2.56 \\
            \rowcolor{lightblue}
             + JsFlow (Ours)          & 684M & 1M   &2.51 \\
            \rowcolor{lightblue}
             + JsFlow (Ours)          & 684M & 4M   & \textbf{1.84} \\
            \bottomrule
        \end{tabular}
        \end{adjustbox}

    \end{minipage}
    \hfill
    \begin{minipage}[t]{0.61\textwidth}
        \centering
        \small

        \caption{
            \textbf{System-level comparison of class-conditional generation on
            ImageNet $256\times256$ with guidance.}
            Performance metrics are annotated with
            $\uparrow$ (higher is better) and
            $\downarrow$ (lower is better).
        }
        \label{tab:imagenet256_cfg}

        \begin{adjustbox}{max width=\linewidth}
        \begin{tabular}{l c c c c c c c}
            \toprule
            \textbf{Model} & \textbf{Epochs} & \textbf{\#Params} & \textbf{FID$\downarrow$} & \textbf{sFID$\downarrow$} & \textbf{IS$\uparrow$} & \textbf{Pre.$\uparrow$} & \textbf{Rec.$\uparrow$} \\
            \midrule

            \multicolumn{8}{c}{\textit{Autoregressive Models}} \\
            \midrule

            VAR                         & 350  & 2.0B & 1.80 & --   & 365.4 & 0.83 & 0.57 \\
            MAR                         & 800  & 943M & 1.55 & --   & 303.7 & 0.81 & 0.62 \\
            RAR-XXL                     & 400  & 1.5B & 1.48 & --   & 326.0 & 0.80 & 0.63 \\
            xAR-H                       & 800  & 1.1B & 1.24 & --   & 301.6 & 0.83 & 0.64 \\

            \midrule

            \multicolumn{8}{c}{\textit{Latent Diffusion and Flow Models}} \\
            \midrule

            DiT-XL/2                    & 1400 & 675M & 2.27 & 4.60 & 278.2 & 0.83 & 0.57 \\
            SiT-XL                      & 1400 & 675M & 2.06 & 4.50 & 270.3 & 0.82 & 0.59 \\
            U-ViT-H/2                   & 400  & 501M & 2.29 & 5.68 & 263.9 & 0.82 & 0.57 \\
            MaskDiT                     & 1600 & 675M & 2.28 & 5.67 & 276.6 & 0.80 & 0.61 \\
            DDT                         & 400  & 675M & 1.26 & --   & 310.6 & 0.79 & 0.65 \\
            DiffiT                      & 400  & 561M & 1.73 & 4.54   & 276.5 & 0.80 & 0.62 \\
            DiMR                        & 800  & 505M & 1.70 & --   & 289.0 & 0.79 & 0.63 \\

            \midrule

            \multicolumn{8}{c}{\textit{Representation-Enhanced Generative Models}} \\
            \midrule

            REPA                        & 800 & 675M & 1.42 & 4.70 & 305.7 & 0.80 & 0.65 \\
            REG                         & 800 & 677M & 1.36 & 4.25 & 299.4 & 0.77 & 0.66 \\
            ReDi                        & 800 & 675M & 1.61 & 4.66 & 295.1 & 0.78 & 0.64 \\
            REPA-E                      & 800 & 675M & 1.12 & 4.09 & 302.9 & 0.79 & 0.66 \\
            FAE                      & 800 & 675M & 1.29 & --   & 268.0 & 0.80 & 0.64 \\
            RiT                     & 800 & 676M & 1.14 & --   & 299.7 & 0.80 & 0.63 \\
            SFD                         & 800 & 675M & 1.06 & 3.89 & 267.0 & 0.78 & 0.67 \\
            \rowcolor{lightblue}
            JsFlow (Ours)               & 80 & 684M & 1.63 & 4.02 & 278.7 & 0.81 &0.62 \\
            \rowcolor{lightblue}
            JsFlow (Ours)               & 800 & 684M &1.18 & 3.93 &293.7  &0.78  &0.68 \\

            \bottomrule
        \end{tabular}
        \end{adjustbox}

    \end{minipage}

\end{table*}

\begin{figure}[t]
    \centering
    \includegraphics[width=\linewidth]{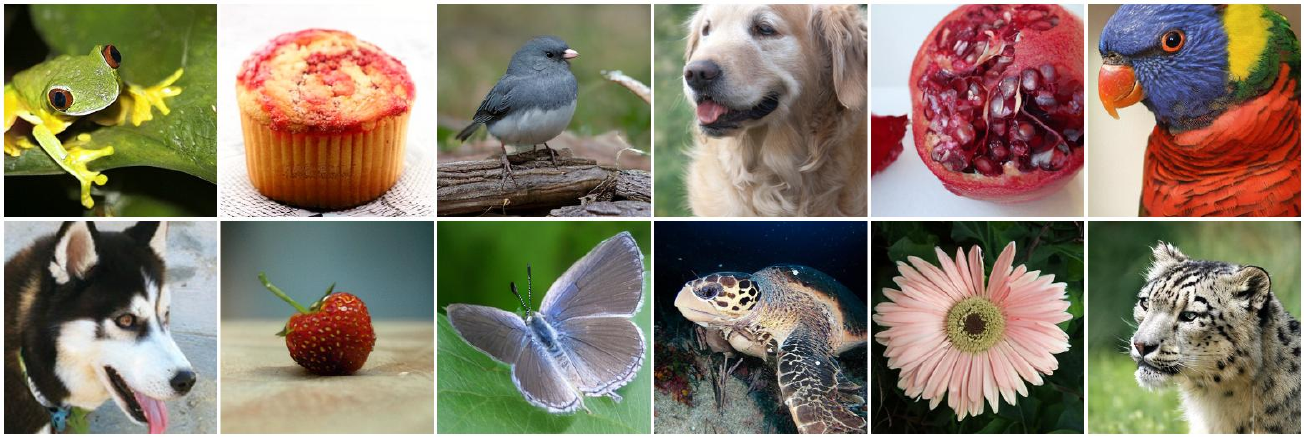}
    \caption{
        \textbf{Selected samples on ImageNet $256\times256$ from the LightningDiT-XL/1 + JsFlow model.}
        We train the model for 4M iterations and use classifier-free guidance with $w=3.0$.
    }
    \label{fig:jsflow_samples}
\end{figure}

\textbf{Accelerating training convergence.}
As shown in Table~\ref{tab:imagenet256_nocfg}, JsFlow achieves an
unguided FID of $5.91$ after only $50$K iterations. It outperforms
DiT-XL/2 \citep{dit} at $7$M iterations ($9.58$) and
LightningDiT-XL/1 \citep{lightningdit} at $4$M iterations ($6.47$),
using $140\times$ and $80\times$ fewer iterations, respectively.
$\mathrm{JsFlow}^{\dagger}$ further improves the $50$K FID to $5.44$.
With extended training, JsFlow reaches an FID of $1.84$ at $4$M
iterations.

\textbf{Consistent gains across scales and backbones.}
At $400$K iterations, JsFlow achieves FIDs of $7.25$, $2.53$, and
$2.59$ on LightningDiT-B/1, L/1, and XL/1, outperforming the
corresponding REPA and REG \citep{reg}. Similar gains are
observed on both LightningDiT and SiT backbones in
Figure~\ref{fig:training_convergence}. At $200$K iterations, JsFlow
achieves FIDs of $2.93$ on LightningDiT-XL/1 and $4.00$ on SiT-XL/2
\citep{sit}, together with the best IS and sFID among the compared
methods.

\textbf{Comparison with SOTA methods.}
With guidance, JsFlow achieves an FID of $1.63$ after only $80$ epochs,
outperforming DiT-XL/2 ($2.27$) and SiT-XL ($2.06$) trained for $1400$
epochs. At $800$ epochs, JsFlow reaches an FID of $1.18$, compared with
$1.42$ for REPA, $1.36$ for REG, and $1.61$ for ReDi \citep{redi}.
Selected samples are shown in Figure~\ref{fig:jsflow_samples}.

\textbf{Computational efficiency.}
As shown in Tables~\ref{tab:jsflow_cost_50k} and~\ref{tab:semantic_comparison},
JsFlow reduces FID by $49.7\%$ over REG with only $1.0\%$ more parameters
and FLOPs, increasing latency from $3.56$ to $4.24$ seconds.
$\mathrm{JsFlow}^{\dagger}$ further achieves an FID of $5.44$ and an IS
of $200.4$ at $4.87$ seconds.
Wavelet and Fourier offer over $1000\times$ faster feature extraction
than DINOv2 while outperforming REG in FID ($11.37$ and $11.55$ vs.\ $11.76$).

\subsection{Ablation Studies}

\textbf{Effect of semantic representations and multi-view augmentation.} Tables~\ref{tab:semantic_jsflow} and
\ref{tab:semantic_jsflow_dagger} reveal clear differences among semantic
representations. DINOv1 achieves the best single-encoder FID, whereas
DINOv2 gives higher IS. MAE and MoCo-v3 obtain higher recall but suffer
from much worse FID and precision, indicating a trade-off between
coverage and fidelity. Combining CLIP, DINOv1, and DINOv2 yields the best FID and IS for both
standard JsFlow ($4.89$ and $172.5$) and $\mathrm{JsFlow}^{\dagger}$ ($4.22$ and $197.88$), supporting the
effectiveness of multi-view augmentation in improving generation beyond
individual semantic representations.

\begin{table*}[t]
\centering

\begin{minipage}[t]{0.45\textwidth}
    \vspace{0pt}
    \begin{minipage}[t][4.2\baselineskip][t]{\linewidth}
        \vspace{0pt}
\caption[Generation quality and computational cost]{%
\textbf{Generation quality and com-\protect\linebreak[4]putational cost.}
All methods use the LightningDiT-XL/1 backbone
and are evaluated at 50K steps without guidance.}
        \label{tab:jsflow_cost_50k}
    \end{minipage}\par
    \centering
    \fontsize{8}{10}\selectfont
    \setlength{\tabcolsep}{1pt}
    \renewcommand{\arraystretch}{1.1}

    \begin{tabular*}{\linewidth}
        {@{\extracolsep{\fill}}lccccc@{}}
        \toprule
        Method & \#Params & FLOPs$\downarrow$
        & Latency(s)$\downarrow$ & FID$\downarrow$ & IS$\uparrow$ \\
        \midrule
        REPA
        & 675M & 237.3 & 3.30 & 15.38 & 73.2 \\
        REG
        & 677M & 238.2 & 3.56 & 11.76 & 95.4 \\
        \midrule
        JsFlow
        & 684M & 240.6 & 4.24 & 5.91 & 181.2 \\
        JsFlow$^{\dagger}$
        & 784M & 275.0 & 4.87
        & \textbf{5.44} & \textbf{200.4} \\
        \bottomrule
    \end{tabular*}
\end{minipage}\hfill
\begin{minipage}[t]{0.53\textwidth}
    \vspace{0pt}
    \begin{minipage}[t][4.2\baselineskip][t]{\linewidth}
        \vspace{0pt}
        \caption{\textbf{Comparison of feature sources at 50K training steps.}
        JsFlow$^{\dagger}$ uses Wavelet or Fourier features.
        Time reports feature extraction latency in ms/image.}
        \label{tab:semantic_comparison}
    \end{minipage}\par
    \centering
    \fontsize{8}{10}\selectfont
    \setlength{\tabcolsep}{1pt}
    \renewcommand{\arraystretch}{1.1}

    \begin{tabular*}{\linewidth}
        {@{\extracolsep{\fill}}lccccccc@{}}
        \toprule
        Method & Features & FID$\downarrow$ & sFID$\downarrow$
        & IS$\uparrow$ & Prec.$\uparrow$
        & Rec.$\uparrow$ & Time$\downarrow$ \\
        \midrule
        REPA & --
        & 15.38 & 10.50 & 73.2
        & 0.722 & 0.538 & -- \\
        REG & DINOv2
        & 11.76 & 10.43 & 95.4
        & \textbf{0.751} & 0.516 & 21.26 \\
        \midrule
        JsFlow$^{\dagger}$ & Wavelet
        & \textbf{11.37} & 7.92 & \textbf{96.7}
        & 0.750 & 0.550 & \textbf{0.014} \\
        JsFlow$^{\dagger}$ & Fourier
        & 11.55 & \textbf{7.28} & 93.8
        & 0.736 & \textbf{0.556} & 0.018 \\
        \bottomrule
    \end{tabular*}
\end{minipage}
\end{table*}

\begin{wrapfigure}[14]{r}{0.5\textwidth}
   \vspace{0pt}
    \centering
    \includegraphics[width=0.8\linewidth]{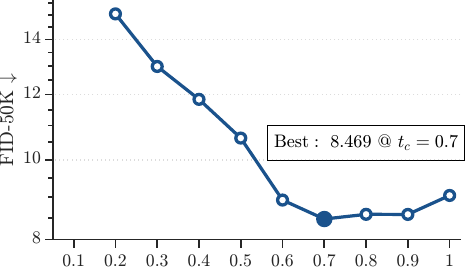}
    \caption{\textbf{Effect of the transition time.} JsFlow achieves the best generation quality when semantic transport finishes at $t_c=0.7$.}
    \label{fig:transition_time}
    \vspace{-0.6\baselineskip}
\end{wrapfigure}
\textbf{Effect of the transition time.} The transition time $t_c$ determines when semantic generation finishes
and the semantic state becomes a fixed anchor for subsequent image
generation. It therefore controls the balance between forming reliable
semantic anchors and using them to guide image refinement.
Figure~\ref{fig:transition_time} shows that an intermediate transition
works best, achieving an FID of $8.47$ at $t_c=0.7$. An earlier
transition provides insufficient time to generate reliable semantic
anchors, whereas a later transition leaves less time to refine the image
under fixed semantic guidance. The observed optimum is consistent with
this trade-off and suggests that semantic generation should finish early
enough to guide the remaining image transport.

\textbf{Effect of optimization decoupling.} Tables~\ref{tab:semantic_jsflow} and
\ref{tab:semantic_jsflow_dagger} compare standard JsFlow with
$\mathrm{JsFlow}^{\dagger}$ under the same setting.
$\mathrm{JsFlow}^{\dagger}$ improves FID and IS for every semantic
representation. With multi-view semantics, FID improves from $4.89$ to
$4.22$ and IS increases from $172.5$ to $197.88$. The largest gain is
observed with MoCo-v3, whose FID decreases from $44.78$ to $18.22$ and
IS increases from $35.9$ to $85.5$. These results show that optimization decoupling improves generation
across semantic representations, especially for weaker representations
such as MoCo-v3.

\begin{table*}[t]
\centering

\begin{minipage}[t]{0.485\textwidth}
    \vspace{0pt}

    \begin{minipage}[t][3.5\baselineskip][t]{\linewidth}
        \vspace{0pt}
        \caption{Semantic representation comparison with \textbf{JsFlow} on SiT-B/2 at 1M iterations without guidance.}
        \label{tab:semantic_jsflow}
    \end{minipage}\par

    \centering
    \fontsize{8}{10}\selectfont
    \setlength{\tabcolsep}{2pt}
    \renewcommand{\arraystretch}{1.1}

    \begin{tabular*}{\linewidth}
        {@{\extracolsep{\fill}}lccccc@{}}
        \toprule
        Representation
        & FID$\downarrow$
        & sFID$\downarrow$
        & IS$\uparrow$
        & Prec.$\uparrow$
        & Rec.$\uparrow$ \\
        \midrule

        \textbf{Multi-Enc}
        & \textbf{4.89}
        & \textbf{5.71}
        & \textbf{172.5}
        & \textbf{0.81}
        & 0.50 \\

        \midrule

        DINOv1 ViT-B
        & 5.43
        & 5.83
        & 157.9
        & 0.77
        & 0.57 \\

        DINOv2 ViT-B
        & 6.43
        & 6.44
        & 166.3
        & 0.74
        & 0.57 \\

        CLIP ViT-B
        & 9.76
        & 6.22
        & 126.5
        & 0.71
        & 0.60 \\

        MAE ViT-L
        & 20.93
        & 8.32
        & 81.1
        & 0.60
        & 0.63 \\

        MoCo-v3 ViT-B
        & 44.78
        & 7.75
        & 35.9
        & 0.46
        & \textbf{0.68} \\

        \bottomrule
    \end{tabular*}

\end{minipage}
\hfill
%
\begin{minipage}[t]{0.485\textwidth}
    \vspace{0pt}

    \begin{minipage}[t][3.5\baselineskip][t]{\linewidth}
        \vspace{0pt}
        \caption{Semantic representation comparison with \textbf{JsFlow}$^{\dagger}$ on SiT-B/2 at 1M iterations without guidance.}
        \label{tab:semantic_jsflow_dagger}
    \end{minipage}\par

    \centering
    \fontsize{8}{10}\selectfont
    \setlength{\tabcolsep}{2pt}
    \renewcommand{\arraystretch}{1.1}

    \begin{tabular*}{\linewidth}
        {@{\extracolsep{\fill}}lccccc@{}}
        \toprule
        Representation
        & FID$\downarrow$
        & sFID$\downarrow$
        & IS$\uparrow$
        & Prec.$\uparrow$
        & Rec.$\uparrow$ \\
        \midrule

        \textbf{Multi-Enc}
        & \textbf{4.22}
        & 6.06
        & \textbf{197.88}
        & \textbf{0.80}
        & 0.53 \\

        \midrule

        DINOv1 ViT-B
        & 4.31
        & \textbf{5.48}
        & 174.09
        & 0.78
        & 0.57 \\

        DINOv2 ViT-B
        & 5.02
        & 5.92
        & 180.73
        & 0.76
        & 0.59 \\

        CLIP ViT-B
        & 7.38
        & 5.87
        & 148.71
        & 0.73
        & 0.59 \\

        MAE ViT-L
        & 19.40
        & 8.45
        & 83.39
        & 0.64
        & \textbf{0.63} \\

        MoCo-v3 ViT-B
        & 18.22
        & 6.19
        & 85.5
        & 0.63
        & \textbf{0.63} \\

        \bottomrule
    \end{tabular*}

\end{minipage}

\end{table*}

\begingroup

\subsection{Velocity Ambiguity Analysis}
\label{sec:velocity_ambiguity}

JsFlow augments the image state with semantic information to reduce
uncertainty in image-velocity prediction.
Training MSE contains both conditional velocity variance and errors
from model approximation and optimization.
We therefore combine training-loss comparisons, VarField variance
estimates, and a convergence-bound-inspired fit to examine this mechanism.

Figure~\ref{fig:loss-convergence}(a) shows that JsFlow and
$\mathrm{JsFlow}^{\dagger}$ reduce regression loss more rapidly
and maintain lower late-stage MSE than REPA and REG.
Figure~\ref{fig:loss-convergence}(b) further shows that DINOv1
and the multi-encoder combination achieve the lowest losses
among the tested representations.
These results indicate easier image-velocity prediction,
although lower training MSE alone does not establish reduced
irreducible variance.

\begin{figure*}[t]
    \centering
    \begin{subfigure}[t]{0.48\textwidth}
        \centering
        \includegraphics[width=\linewidth]{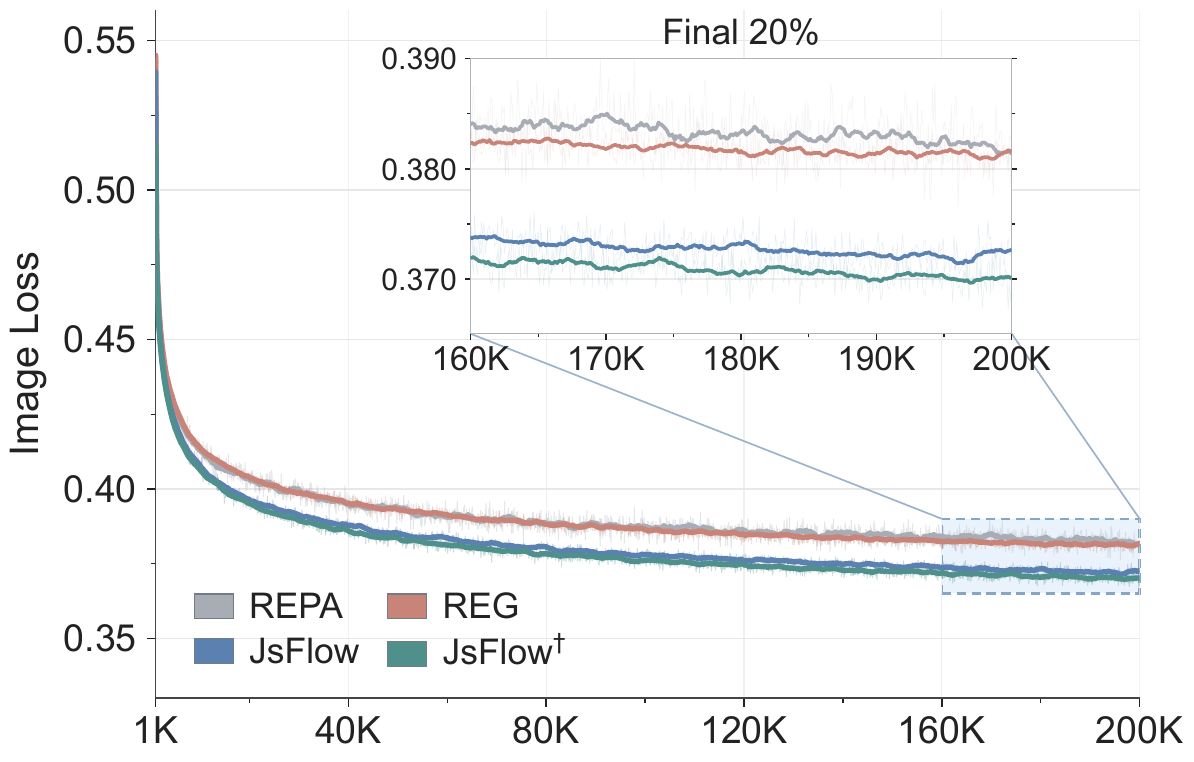}
        \caption{Comparison across methods.}
        \label{fig:loss-methods}
    \end{subfigure}\hfill
    \begin{subfigure}[t]{0.48\textwidth}
        \centering
        \includegraphics[width=\linewidth]{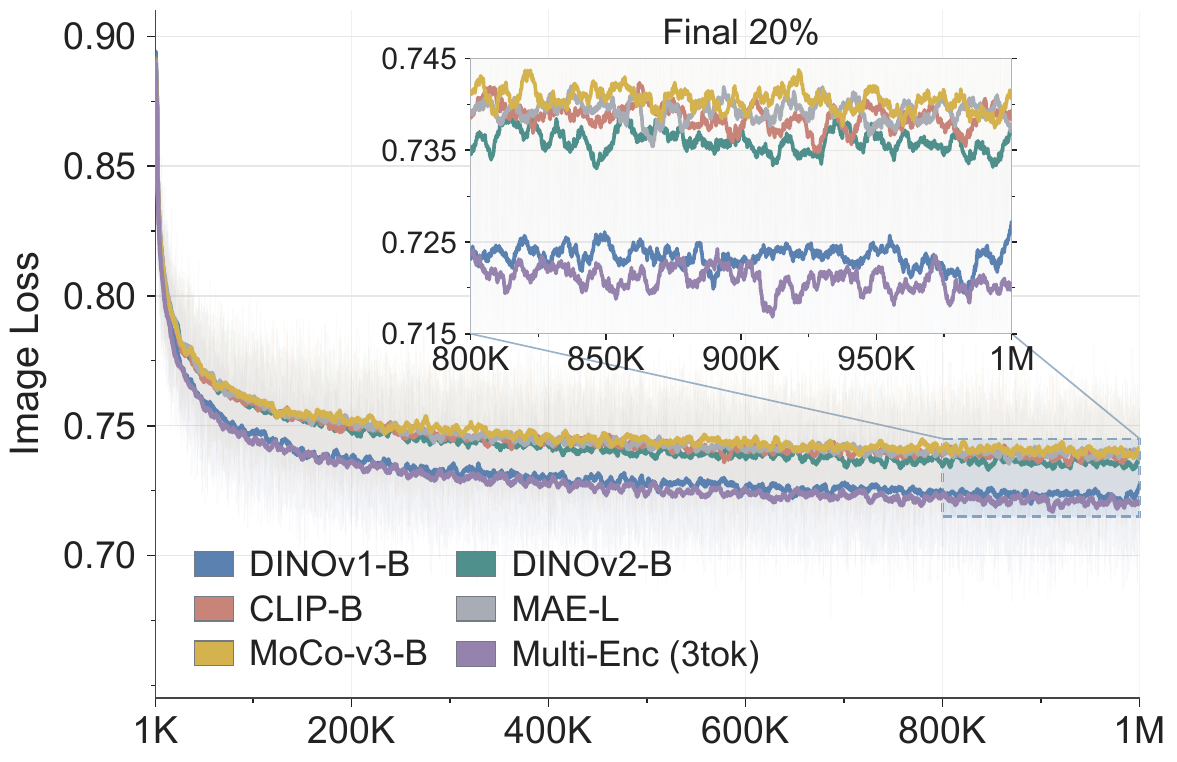}
        \caption{Comparison across semantic encoders.}
        \label{fig:loss-encoders}
    \end{subfigure}
    \caption{Image-branch regression loss across methods and encoders.}
    \label{fig:loss-convergence}
\end{figure*}

To complement the loss curves, we use VarField to estimate
time-dependent velocity variance.
The estimator and its accuracy validation are presented
in Appendix~\ref{app:variance_convergence}.
Figure~\ref{fig:encoder-variance} shows that DINOv1 and DINOv2
yield lower estimates over much of the intermediate-time region,
while all curves approach one near the data endpoint.

\begingroup

The endpoint behavior is consistent with the theoretical relations.
Under independent standard Gaussian source noise
$\boldsymbol{\epsilon}\sim\mathcal{N}(\mathbf{0},\mathbf{I}_d)$
and linear interpolation, the velocity target is
$\mathbf{u}=\mathbf{x}_1-\boldsymbol{\epsilon}$.
At the noise endpoint, $\mathbf{x}_0=\boldsymbol{\epsilon}$.
At the data endpoint, conditioning on $\mathbf{x}_1$ and
$\mathbf{c}_1$ fixes the data sample, while the source noise
remains independent. Consequently,
\begin{equation}
\begin{aligned}
\frac{1}{d}\operatorname{tr}\!\left[
\operatorname{Cov}(\mathbf{u}\mid\mathbf{x}_0,\mathbf{c}_0)
\right]
&=
\frac{1}{d}\operatorname{tr}\!\left[
\operatorname{Cov}(\mathbf{x}_1\mid\mathbf{c}_0)
\right]\approx 0.63,\\[6pt]
\frac{1}{d}\operatorname{tr}\!\left[
\operatorname{Cov}(\mathbf{u}\mid\mathbf{x}_1,\mathbf{c}_1)
\right]
&=
\frac{1}{d}\operatorname{tr}\!\left[
\operatorname{Cov}(\boldsymbol{\epsilon}\mid\mathbf{x}_1,\mathbf{c}_1)
\right]=\frac{1}{d}\operatorname{tr}(\mathbf{I}_d)=1.
\end{aligned}
\end{equation}
Across encoders, VarField consistently recovers these endpoint
values. Although this consistency does not rule out predictor
error at intermediate times, it provides additional evidence
supporting the validity of VarField's estimates.

\par
\endgroup


To connect variance with training efficiency, we consider
the fixed-learning-rate convergence bound in Theorem~3.
For a target average squared gradient norm $\varepsilon$,
the corresponding sufficient training horizon takes the form
\begin{equation}
T_{\mathrm{bound}}
=
\frac{2\Delta_0}
{\eta\left[
\varepsilon
-
\frac{L\eta}{B}
\left(
\sigma_{\mathrm{state}}^2
+
G^2\overline{V}
\right)
\right]},
\label{eq:variance_step_bound}
\end{equation}
provided that the denominator is positive.
Here,
$\Delta_0=\mathcal{L}(\theta_0)-\mathcal{L}^{\star}$,
and the remaining quantities follow Theorem~3.

Motivated by this reciprocal dependence, we fit
$\widehat{T}(\overline{V})=a/(b-\overline{V})$
to the observed steps required to first reach
training image MSE $\leq 0.76$.
Nonlinear least squares jointly fits the two parameters using
all six methods, with average VarField estimates as inputs
and observed threshold-reaching steps as targets.
The resulting heuristic fit is
\begin{equation}
\widehat{T}(\overline{V})
=
\frac{2019.53}{0.755435-\overline{V}},
\label{eq:variance_step_fit}
\end{equation}
where $\widehat{T}$ is measured in training updates.

\begin{figure*}[t]
    \centering
    \begin{minipage}[t]{0.47\textwidth}
        \vspace{0pt}
        \centering
        \includegraphics[width=\linewidth]{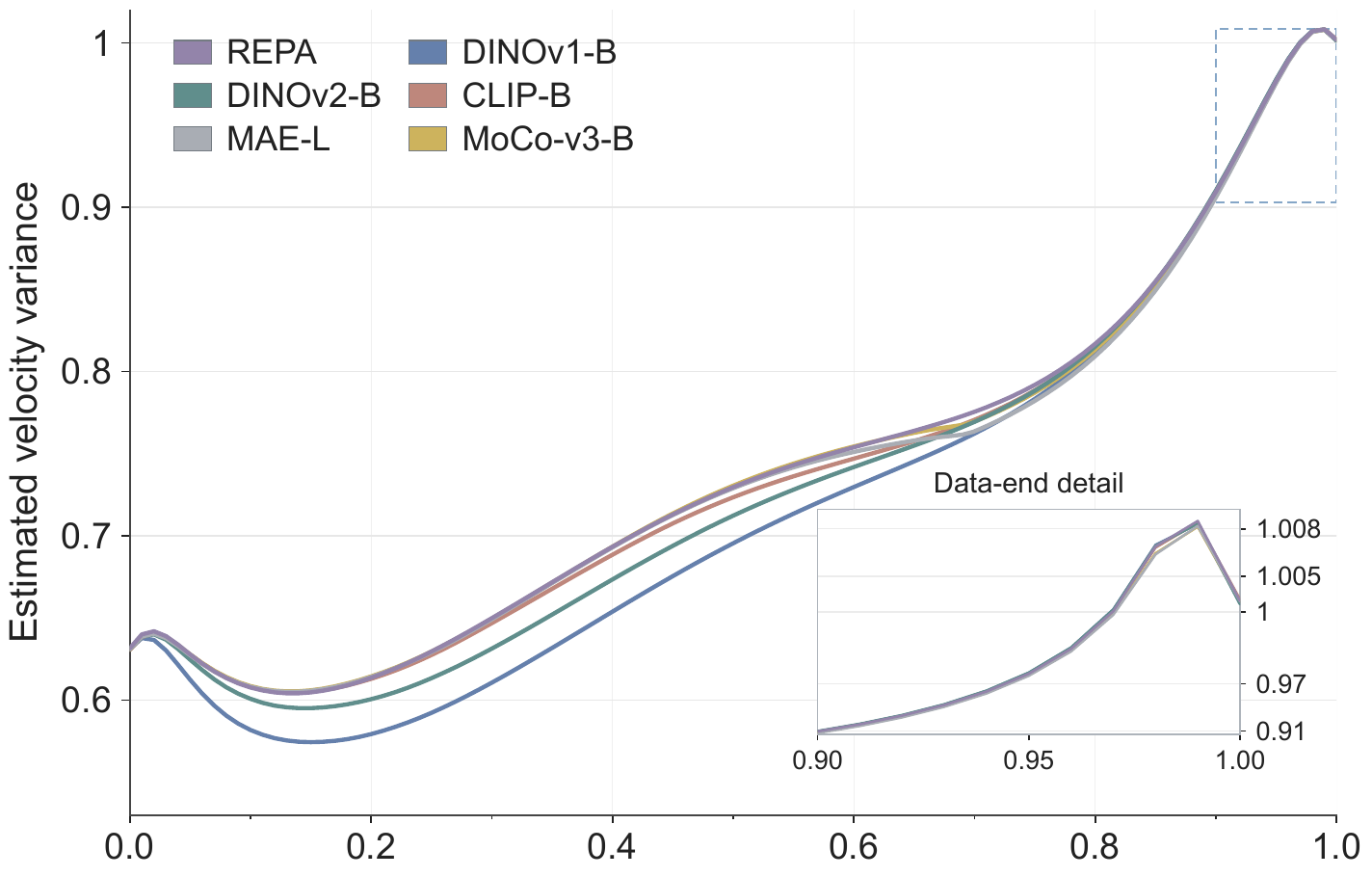}
        \caption{Velocity variance across encoders.}
        \label{fig:encoder-variance}
    \end{minipage}\hfill
    \begin{minipage}[t]{0.5\textwidth}
        \vspace{0pt}
        \centering
        \captionof{table}{Variance and training efficiency.}
        \label{tab:variance_convergence_fit}
        \renewcommand{\arraystretch}{1.8}
        \setlength{\tabcolsep}{4pt}
        \resizebox{\linewidth}{!}{%
        \begin{tabular}{@{}lrrrrr@{}}
            \toprule
            Method & Variance & Actual steps & Fitted steps
            & Error (\%) & FID $\downarrow$ \\
            \midrule
            REPA
            & 0.737716 & 120K & 113.98K & $-5.02$ & 20.21 \\
            DINOv1-B
            & \textbf{0.715494} & \textbf{50K}
            & 50.56K & $+1.13$ & \textbf{4.31} \\
            DINOv2-B
            & 0.728244 & 80K & 74.27K & $-7.16$ & 5.02 \\
            CLIP-B
            & 0.735372 & 90K & 100.66K & $+11.84$ & 7.38 \\
            MAE-L
            & 0.735417 & 100K & 100.88K & $+0.88$ & 19.40 \\
            MoCo-v3-B
            & 0.736955 & 110K & 109.28K & $-0.66$ & 18.22 \\
            \bottomrule
        \end{tabular}%
        }
    \end{minipage}
\end{figure*}

In Table~\ref{tab:variance_convergence_fit}, the six-point,
bound-inspired fit yields an in-sample $R^2=0.9402$ and a mean
absolute relative error of $4.45\%$. DINOv1 and DINOv2 exhibit lower
estimated variance, reach the same MSE threshold in fewer steps,
and achieve lower FID. Together with the loss curves, these results
motivate using conditional velocity variance to guide semantic design.

\par
\endgroup


%% file: sec/conclusion.tex
\section{Conclusion}
In this work, we study how semantic representations facilitate FM through
the lens of velocity ambiguity. We show that semantic augmentation lowers irreducible image-velocity variance when semantics improve velocity prediction and leaves it
unchanged otherwise. JsFlow jointly transports image states and
multi-view semantics, using accelerated semantic transport for guidance
and detached backbone features to reduce gradient interference.
Across model scales and backbones, JsFlow converges faster and improves
generation quality. Lower late-stage regression losses are consistent
with reduced conditional velocity variance.

%% file: sec/appendix.tex

\makeatletter
\@ifpackageloaded{hyperref}{}{%
    \usepackage{hyperref}
}
\makeatother

\hypersetup{
    colorlinks=false,
    pdfborder={0 0 0},
    pdfborderstyle={/S/U/W 0}
}


%
\newcommand{\appsectionentry}[2]{%
    \noindent
    \leavevmode
    \hyperref[#2]{%
        \makebox[2.15em][l]{\textbf{\ref*{#2}}}%
        \textbf{#1}%
    }%
    \kern0.55em
    \nobreak\leaders\hbox{\normalfont .\kern0.36em}\hfill
    \kern0.40em
    \nobreak
    \hyperref[#2]{\pageref*{#2}}%
    \par
}

%
\newcommand{\appsubsectionentry}[2]{%
    \noindent
    \leavevmode
    \hspace*{2.05em}%
    \hyperref[#2]{%
        \makebox[3.25em][l]{\ref*{#2}}%
        #1%
    }%
    \kern0.55em
    \nobreak\leaders\hbox{\normalfont .\kern0.36em}\hfill
    \kern0.40em
    \nobreak
    \hyperref[#2]{\pageref*{#2}}%
    \par
}

%
\newcommand{\appcontentsgap}{%
    \vspace{0.48em}%
}


\clearpage
\appendix

\begin{center}
    {\Large\bfseries Appendix}

    \vspace{0.30em}

    {\large\bfseries Contents}
\end{center}

\vspace{0.90em}

\begingroup

\fontsize{10.0}{13.6}\selectfont
\setlength{\parskip}{0pt}
\setlength{\parindent}{0pt}


\appsectionentry
{Additional Preliminaries and Related Work}
{app:prelim_related}

\appsubsectionentry
{Additional Preliminaries}
{app:additional_preliminaries}

\appsubsectionentry
{More Discussion on Related Work}
{app:additional_related_work}

\appcontentsgap


\appsectionentry
{Theoretical Analysis and Proofs}
{app:theory}

\appsubsectionentry
{Proofs of Main Theoretical Results}
{app:main_proofs}

\appsubsectionentry
{Variance Analysis of JsFlow Design}
{app:informative_expansion}

\appsubsectionentry
{Further Analysis}
{app:further_analysis}

\appcontentsgap


\appsectionentry
{Implementation Details}
{app:implementation}

\appsubsectionentry
{Comparison with Related Methods}
{app:method_comparison}

\appsubsectionentry
{JsFlow Design and Implementation}
{app:jsflow_details}

\appsubsectionentry
{Training and Sampling Configurations}
{app:training_sampling}

\appcontentsgap


\appsectionentry
{Additional Experiments and Ablations}
{app:experiments}

\appsubsectionentry
{Extended Quantitative Results}
{app:extended_convergence}

\appsubsectionentry
{Velocity Variance Estimation and Analysis}
{app:variance_convergence}   

\appsubsectionentry
{More Ablations and Experiments}
{ablation}

\appcontentsgap


\appsectionentry
{More Visualization Results}
{app:visualization_results}

\endgroup

\clearpage

\input{sec/app/pre}
\input{sec/app/theoretical}
\input{sec/app/implementation}







\clearpage
\newpage
\section{Additional Experiments and Ablations}
\label{app:experiments}
\begin{figure*}[t]
    \centering
    \includegraphics[width=\textwidth]{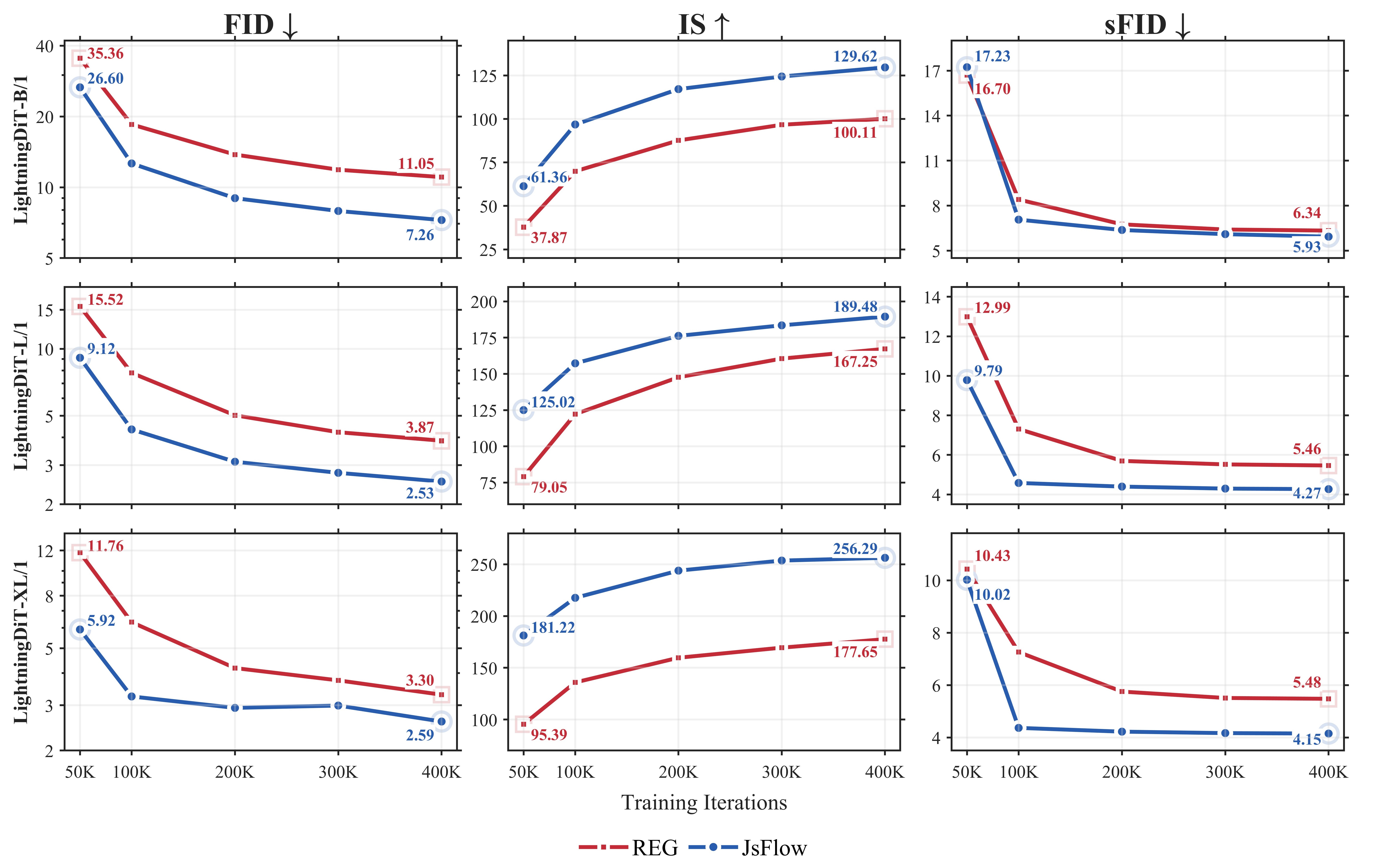}
    \caption{\textbf{Training convergence of REG and JsFlow across
    LightningDiT scales on ImageNet $256\times256$ without guidance.}
    Rows correspond to LightningDiT-B/1, L/1, and XL/1, while columns report
    FID, IS, and sFID. JsFlow consistently improves FID and IS and achieves
    better sFID after the early stage of training.}
    \label{fig:reg_jsflow_scaling}
\end{figure*}

\subsection{Extended Quantitative Results}
\label{app:extended_convergence}

\noindent\textbf{Training Convergence across Model Scales.}
We compare REG and JsFlow using the same LightningDiT-B/1, L/1, and XL/1
backbones on ImageNet $256\times256$. To isolate the effect of the training
objective, all results are reported without classifier-free guidance.
Figure~\ref{fig:reg_jsflow_scaling} shows FID, IS, and sFID from 50K to 400K
training iterations. JsFlow consistently obtains lower FID and higher IS
across all three model scales and improves substantially faster during early
training. In particular, JsFlow reaches a lower FID than the corresponding
REG model at 400K using only 200K iterations for B/1 and L/1, and 100K
iterations for XL/1.

The advantage remains clear at 400K iterations. For B/1, JsFlow reduces FID
from 11.05 to 7.26 and increases IS from 100.11 to 129.62. For L/1, FID
decreases from 3.87 to 2.53, while IS increases from 167.25 to 189.48. For
XL/1, JsFlow obtains an FID of 2.59 and an IS of 256.29, compared with 3.30
and 177.65 for REG. JsFlow also reduces the final sFID from 6.34 to 5.93,
from 5.47 to 4.27, and from 5.48 to 4.15 for B/1, L/1, and XL/1,
respectively. Detailed results at every checkpoint are provided in
Table~\ref{tab:reg_jsflow_detailed_comparison}.

\begin{table*}[t]
\centering
\small
\caption{\textbf{Detailed comparison of REG and JsFlow on ImageNet
$256\times256$ without guidance.} Both methods use the same
LightningDiT-B/1, L/1, and XL/1 backbone architectures.}
\label{tab:reg_jsflow_detailed_comparison}

\begin{minipage}[t]{0.49\textwidth}
\centering
\setlength{\tabcolsep}{3.2pt}

\textit{(a) REG}
\vspace{3pt}

\begin{adjustbox}{max width=\linewidth}
\begin{tabular}{lcccccc}
\toprule
Backbone
& Iter.
& FID$\downarrow$
& sFID$\downarrow$
& IS$\uparrow$
& Pre.$\uparrow$
& Rec.$\uparrow$ \\
\midrule
LightningDiT-B/1  & 50K  & 35.36 & 16.70 & 37.87  & 0.55 & 0.51 \\
LightningDiT-B/1  & 100K & 18.50 & 8.41  & 69.92  & 0.66 & 0.58 \\
LightningDiT-B/1  & 200K & 13.78 & 6.75  & 87.65  & 0.69 & 0.60 \\
LightningDiT-B/1  & 300K & 11.88 & 6.41  & 96.66  & 0.70 & 0.59 \\
LightningDiT-B/1  & 400K & 11.04 & 6.34  & 100.11 & 0.70 & 0.60 \\
\midrule
LightningDiT-L/1  & 50K  & 15.52 & 12.99 & 79.05  & 0.72 & 0.51 \\
LightningDiT-L/1  & 100K & 7.80  & 7.31  & 122.24 & 0.76 & 0.56 \\
LightningDiT-L/1  & 200K & 5.03  & 5.70  & 147.65 & 0.77 & 0.59 \\
LightningDiT-L/1  & 300K & 4.22  & 5.52  & 160.52 & 0.78 & 0.60 \\
LightningDiT-L/1  & 400K & 3.86  & 5.46  & 167.25 & 0.78 & 0.60 \\
\midrule
LightningDiT-XL/1 & 50K  & 11.76 & 10.43 & 95.39  & 0.75 & 0.52 \\
LightningDiT-XL/1 & 100K & 6.32  & 7.26  & 135.85 & 0.78 & 0.55 \\
LightningDiT-XL/1 & 200K & 4.19  & 5.75  & 159.72 & 0.79 & 0.59 \\
LightningDiT-XL/1 & 300K & 3.75  & 5.51  & 169.46 & 0.78 & 0.60 \\
LightningDiT-XL/1 & 400K & 3.29  & 5.48  & 177.65 & 0.78 & 0.61 \\
\bottomrule
\end{tabular}
\end{adjustbox}
\end{minipage}
\hfill
\begin{minipage}[t]{0.49\textwidth}
\centering
\setlength{\tabcolsep}{3.2pt}

\textit{(b) JsFlow}
\vspace{3pt}

\begin{adjustbox}{max width=\linewidth}
\begin{tabular}{lcccccc}
\toprule
Backbone
& Iter.
& FID$\downarrow$
& sFID$\downarrow$
& IS$\uparrow$
& Pre.$\uparrow$
& Rec.$\uparrow$ \\
\midrule
LightningDiT-B/1  & 50K  & 26.60 & 17.23 & 61.36  & 0.61 & 0.50 \\
LightningDiT-B/1  & 100K & 12.63 & 7.07  & 96.81  & 0.70 & 0.56 \\
LightningDiT-B/1  & 200K & 8.99  & 6.38  & 117.14 & 0.72 & 0.58 \\
LightningDiT-B/1  & 300K & 7.93  & 6.10  & 124.41 & 0.73 & 0.58 \\
LightningDiT-B/1  & 400K & 7.25  & 5.93  & 129.62 & 0.74 & 0.59 \\
\midrule
LightningDiT-L/1  & 50K  & 9.12 & 9.79 & 125.02 & 0.77 & 0.51 \\
LightningDiT-L/1  & 100K & 4.34 & 4.58 & 157.26 & 0.79 & 0.57 \\
LightningDiT-L/1  & 200K & 3.11 & 4.40 & 176.22 & 0.80 & 0.58 \\
LightningDiT-L/1  & 300K & 2.77 & 4.30 & 183.48 & 0.80 & 0.59 \\
LightningDiT-L/1  & 400K & 2.53 & 4.27 & 189.48 & 0.80 & 0.60 \\
\midrule
LightningDiT-XL/1 & 50K  & 5.92 & 10.02 & 181.22 & 0.84 & 0.45 \\
LightningDiT-XL/1 & 100K & 3.24 & 4.37  & 217.62 & 0.85 & 0.53 \\
LightningDiT-XL/1 & 200K & 2.93 & 4.22  & 243.92 & 0.85 & 0.54 \\
LightningDiT-XL/1 & 300K & 2.99 & 4.17  & 253.63 & 0.86 & 0.54 \\
LightningDiT-XL/1 & 400K & 2.59 & 4.15  & 256.29 & 0.84 & 0.56 \\
\bottomrule
\end{tabular}
\end{adjustbox}
\end{minipage}
\end{table*}

Overall, the gains are consistent across model capacities rather than being
specific to a single backbone size. The stronger early-checkpoint results
also indicate that JsFlow improves training efficiency in addition to final
generation quality.

\begingroup

\subsection{Velocity Variance Estimation and Convergence Analysis}
\label{app:variance_convergence}

Estimating conditional velocity variance in high-dimensional latent
spaces is challenging due to intractable posterior expectations and
potential importance-weight degeneracy.
We introduce VarField, a learnable estimator based on frozen-model
residuals, and compare it with self-normalized importance sampling
(SNIS).

For a fixed intermediate state $\mathbf{x}_t$, the marginal velocity
and its conditional variance are
\begin{align}
\mathbf{v}_t(\mathbf{x}_t)
&=
\mathbb{E}_{p_t(\mathbf{x}_0\mid\mathbf{x}_t)}
\left[
\mathbf{v}_t(\mathbf{x}_t\mid\mathbf{x}_0)
\right],
\\
\operatorname{Var}_t(\mathbf{x}_t)
&=
\mathbb{E}_{p_t(\mathbf{x}_0\mid\mathbf{x}_t)}
\left[
\left\|
\mathbf{v}_t(\mathbf{x}_t\mid\mathbf{x}_0)
-
\mathbf{v}_t(\mathbf{x}_t)
\right\|_2^2
\right].
\end{align}
Averaging over the intermediate states gives the time-wise variance
\begin{equation}
\mathcal{V}_X(t)
=
\mathbb{E}_{p_t(\mathbf{x}_t)}
\left[
\operatorname{Var}_t(\mathbf{x}_t)
\right].
\end{equation}
These definitions use total squared norms; per-coordinate variances
are obtained by dividing by the velocity dimension.

\subsubsection{SNIS-Based Variance Estimation}

Let $\mathcal{B}=\{\mathbf{x}_0^k\}_{k=1}^{K}$ be a reference bank
sampled independently from the data distribution $q(\mathbf{x}_0)$.
For a Gaussian conditional path,
\begin{equation}
p_t(\mathbf{x}_t\mid\mathbf{x}_0^k)
=
\mathcal{N}\left(
\mathbf{x}_t;
\alpha_t\mathbf{x}_0^k,
\sigma_t^2\mathbf{I}
\right),
\end{equation}
the self-normalized importance weights are
\begin{equation}
w_k(\mathbf{x}_t,t)
=
\frac{
p_t(\mathbf{x}_t\mid\mathbf{x}_0^k)
}{
\sum_{j=1}^{K}
p_t(\mathbf{x}_t\mid\mathbf{x}_0^j)
}.
\end{equation}
Because the reference samples follow the data prior, the weights
depend only on the conditional likelihood.

The marginal velocity and local conditional variance are estimated
using the resulting weighted reference distribution:
\begin{align}
\widehat{\mathbf{v}}_t(\mathbf{x}_t)
&=
\sum_{k=1}^{K}
w_k(\mathbf{x}_t,t)
\mathbf{v}_t(\mathbf{x}_t\mid\mathbf{x}_0^k),
\\
\widehat{\operatorname{Var}}_t^{\mathrm{SNIS}}(\mathbf{x}_t)
&=
\sum_{k=1}^{K}
w_k(\mathbf{x}_t,t)
\left\|
\mathbf{v}_t(\mathbf{x}_t\mid\mathbf{x}_0^k)
-
\widehat{\mathbf{v}}_t(\mathbf{x}_t)
\right\|_2^2.
\end{align}
For query states
$\{\mathbf{x}_t^{(i)}\}_{i=1}^{N}\sim p_t$
sampled independently of the reference bank, the time-wise
variance estimate is
\begin{equation}
\widehat{\mathcal{V}}_X^{\mathrm{SNIS}}(t)
=
\frac{1}{N}
\sum_{i=1}^{N}
\widehat{\operatorname{Var}}_t^{\mathrm{SNIS}}
\bigl(\mathbf{x}_t^{(i)}\bigr).
\end{equation}

Under standard importance-sampling conditions, SNIS is consistent
as the reference bank grows, but is generally biased for finite $K$.
In high dimensions, especially at low noise levels, the weights
may concentrate on very few reference samples, making variance
estimation unreliable.
For semantic-augmented states, the weights must account for the
full observed state; image-only likelihoods estimate a different
conditional variance.
\begin{figure*}[t]
\centering
\includegraphics[width=\textwidth]
{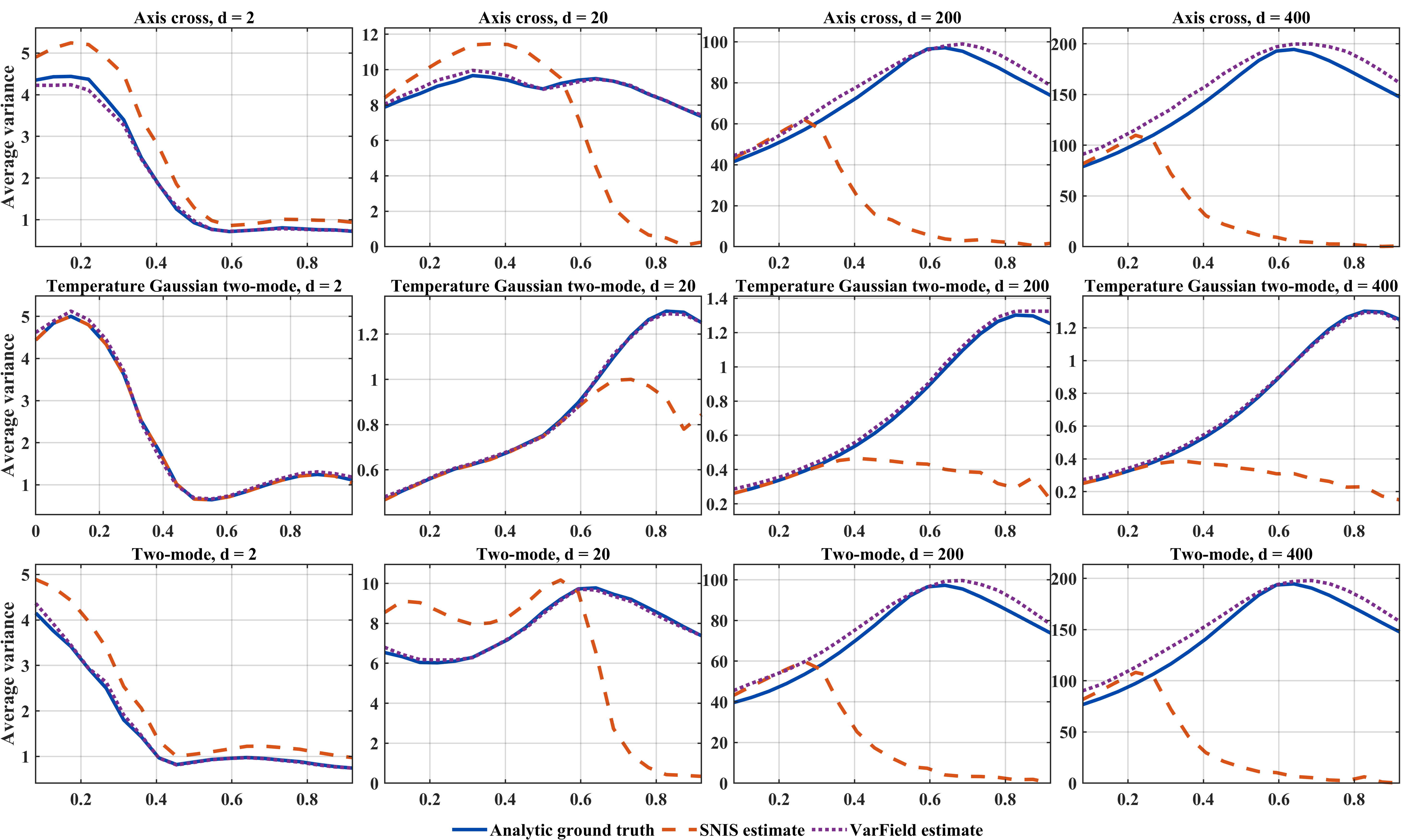}
\caption{
Per-coordinate variance across distributions and dimensions.
}
\label{fig:variance_comparison_dimensions}
\end{figure*}
\subsubsection{VarField: Learnable Variance Estimation}

VarField avoids repeated likelihood evaluations over a large
reference bank by learning a mapping from the intermediate state
and time to a positive scalar $a_\phi(\mathbf{x}_t,t)$.
Let $\mathbf{v}_0(\mathbf{x}_t,t)$ denote a pretrained velocity
model, which remains frozen while the variance estimator is trained.
The sample-wise residual is
\begin{equation}
\mathbf{r}_0(\mathbf{x}_t,t,\mathbf{x}_0)
=
\mathbf{v}_t(\mathbf{x}_t\mid\mathbf{x}_0)
-
\mathbf{v}_0(\mathbf{x}_t,t).
\end{equation}
We train VarField to predict its squared magnitude:
\begin{equation}
\mathcal{L}_{\mathrm{VarField}}
=
\mathbb{E}
\left[
\left(
a_\phi(\mathbf{x}_t,t)
-
\left\|
\mathbf{r}_0(\mathbf{x}_t,t,\mathbf{x}_0)
\right\|_2^2
\right)^2
\right],
\end{equation}
where the expectation is over the sampled time, data, and
conditional forward path.

Assuming the relevant moments are finite, the unrestricted
population optimum, whenever attained, satisfies
\begin{align}
a^\star(\mathbf{x}_t,t)
&=
\mathbb{E}
\left[
\left\|
\mathbf{r}_0(\mathbf{x}_t,t,\mathbf{x}_0)
\right\|_2^2
\mid \mathbf{x}_t,t
\right]
\\
&=
\operatorname{Var}_t(\mathbf{x}_t)
+
\left\|
\mathbf{v}_t(\mathbf{x}_t)
-
\mathbf{v}_0(\mathbf{x}_t,t)
\right\|_2^2.
\label{eq:varfield_population_target}
\end{align}
The decomposition follows from the zero conditional mean of
$\mathbf{v}_t(\mathbf{x}_t\mid\mathbf{x}_0)
-\mathbf{v}_t(\mathbf{x}_t)$.

Thus, VarField estimates a local residual second moment,
which contains both intrinsic conditional velocity variance and
the squared prediction bias of the frozen model.
When the frozen model accurately approximates the marginal
velocity, the bias term is small and VarField approximates the
conditional variance. Otherwise, its output also reflects local
model error.

Alternatively, VarField can be trained with a Gaussian negative
log-likelihood objective.
We parameterize $a_\phi(\mathbf{x}_t,t)
=\exp(\ell_\phi(\mathbf{x}_t,t))$ and model the residual with
covariance $(a_\phi/d)\mathbf{I}$, where $d$ is the velocity
dimension. Up to an additive constant, the objective is
\begin{equation}
\mathcal{L}_{\mathrm{NLL}}
=
\frac{d}{2}
\mathbb{E}
\left[
\frac{
\left\|
\mathbf{r}_0(\mathbf{x}_t,t,\mathbf{x}_0)
\right\|_2^2
}{
a_\phi(\mathbf{x}_t,t)
}
+
\log a_\phi(\mathbf{x}_t,t)
\right].
\end{equation}
For a positive conditional residual second moment, this objective
has the same unrestricted population optimum as squared
regression, although the two objectives weight training errors
differently.

\subsubsection{Comparison of Variance Estimation Methods}
\label{app:variance_method_comparison}

We evaluate VarField and self-normalized importance sampling
(SNIS) against analytic conditional velocity variances in
$d\in\{2,20,200,400\}$.
Analytic variances are used only for evaluation.

\paragraph{Distributions and analytic references.}
We independently sample noise $\mathbf{z}$ and data
$\mathbf{y}$ and use the linear path
$\mathbf{x}_t=(1-t)\mathbf{z}+t\mathbf{y}$ with velocity
$\mathbf{u}=\mathbf{y}-\mathbf{z}$.
Table~\ref{tab:variance_distributions} summarizes the
equally weighted target mixtures.
\begin{figure*}[t]
\centering
\includegraphics[width=\textwidth]
{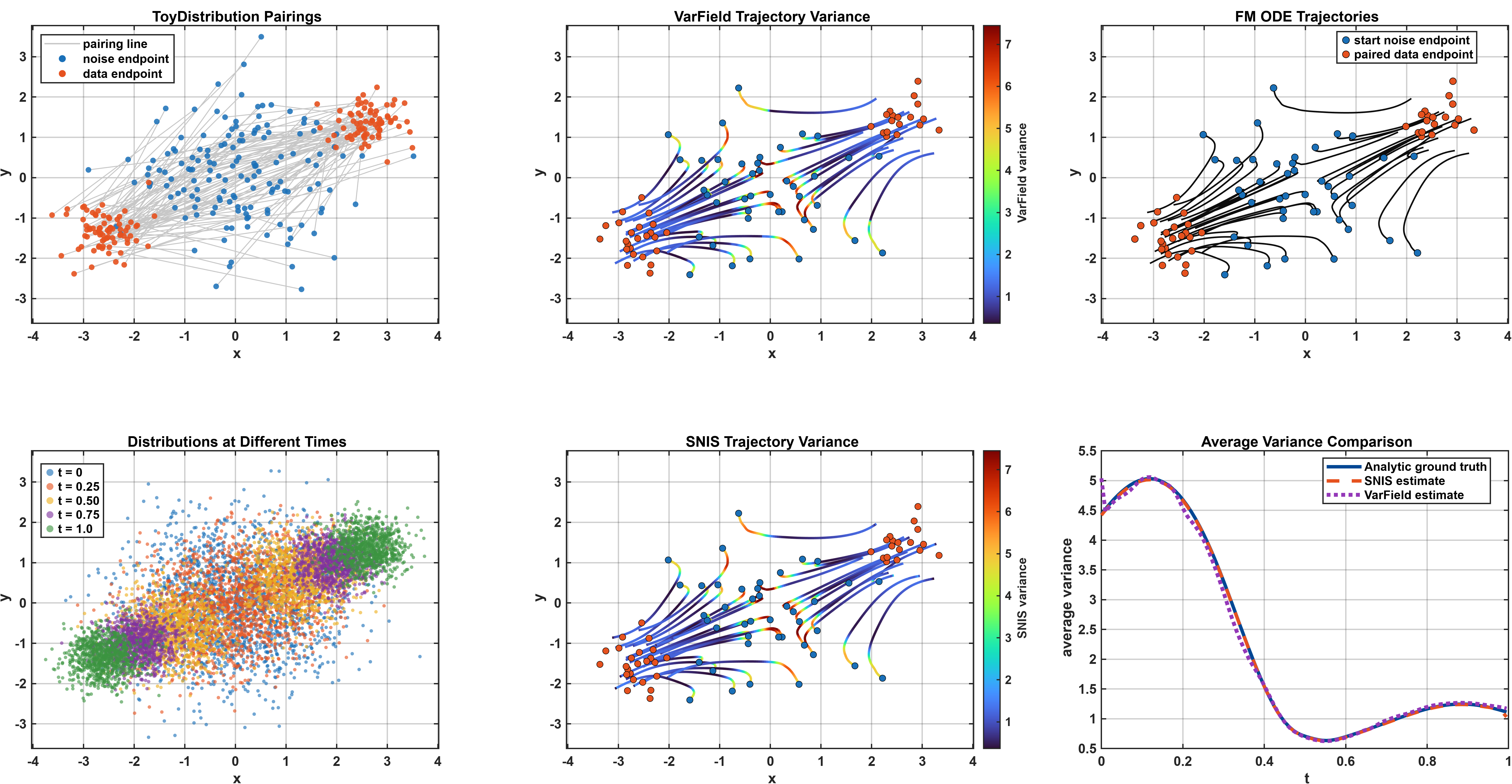}
\caption{
2D variance estimation on G.
VarField and SNIS color the same trajectories;
the final panel compares their average variances
with the analytic reference.
}
\label{fig:variance_comparison_toy}
\end{figure*}
\begin{table*}[t]
\centering
\caption{Benchmark distributions.}
\label{tab:variance_distributions}
\small
\begin{tabular}{lp{0.21\textwidth}p{0.53\textwidth}}
\toprule
Name & Source distribution & Target distribution \\
\midrule
Gaussian two-mode (G)
& $\mathcal{N}(\mathbf{0},1.05^2\mathbf{I})$
& Two Gaussian components centered at
  $\pm\boldsymbol{\mu}$ with covariance
  $\sigma_y^2\mathbf{I}$. \\

Uniform two-mode (U)
& Uniform on $[-1,1]^d$
& Two uniform boxes centered at
  $\pm2\mathbf{1}/\sqrt d$, with half-width $0.70$. \\

Axis cross (A)
& Uniform on $[-1,1]^d$
& $2m$ uniform boxes centered at
  $\{\pm2\mathbf{e}_j\}_{j=1}^{m}$,
  $m=\min(d,4)$; half-width $0.385$ along the
  corresponding axis and $0.70$ otherwise. \\
\bottomrule
\end{tabular}
\end{table*}

For G, $(\boldsymbol{\mu},\sigma_y)$ is
$((2.6,1.35),0.38)$ at $d=2$ and
$(2\mathbf{1}/\sqrt d,0.45)$ otherwise.
For all families, the exact per-coordinate conditional
variance follows the same mixture decomposition:
\begin{equation}
\nu(\mathbf{x},t)
=
\frac{1}{d}
\sum_k \rho_k(\mathbf{x},t)
\left[
\operatorname{Tr}\boldsymbol{\Sigma}_k(\mathbf{x},t)
+
\|\mathbf{m}_k(\mathbf{x},t)
-\overline{\mathbf{m}}(\mathbf{x},t)\|_2^2
\right].
\label{eq:variance_analytic_reference}
\end{equation}
Here $\rho_k$, $\mathbf{m}_k$, and
$\boldsymbol{\Sigma}_k$ are the posterior component
weight, conditional velocity mean, and covariance,
and $\overline{\mathbf{m}}=\sum_k\rho_k\mathbf{m}_k$.
These quantities are obtained by Gaussian conditioning
for G and uniform-box intersection for A and U.
The analytic time curve $\mathcal{V}_X(t)/d$ is
estimated by averaging $\nu(\mathbf{x}_t,t)$ over
sampled intermediate states.

\paragraph{Implementation and sampling.}
All methods use the same query states within each setting.
SNIS uses Gaussian likelihood weights for G;
for A and U, the implemented baseline uses soft-support
weights with temperature $0.03$.
We denote this reference-bank implementation by SNIS$^*$.

VarField is trained by residual NLL after freezing
the learned mean velocity model.
Both networks use SiLU MLPs, normalized spatial inputs,
and 12 pairs of Fourier time features.
The benchmark additionally uses layer normalization
and AdamW, with learning rate decaying from
$2\times10^{-4}$ to $7\times10^{-5}$.
Table~\ref{tab:variance_method_settings} lists the
dimension-dependent code defaults.

Benchmark training samples endpoint pairs online.
Evaluation uses 1,024 fresh queries at 19 times in
$[0.08,0.92]$.
For G at $d=2$, evaluation instead uses 1,300 queries
at 100 times in $[0,0.995]$, with 10,000 reference samples.
The separate 2D visualization uses 26,000 training pairs,
3,600 independent validation samples, and a
10,000-sample reference bank.
Its average curves use 1,300 pairs from the training pool;
42 shared trajectories are integrated with 100 Euler steps
of size $0.01$.

\begin{table*}[t]
\centering

\begin{minipage}[t]{0.49\textwidth}
\vspace{0pt}
\centering
\caption{Network and sampling settings.}
\label{tab:variance_method_settings}

\renewcommand{\arraystretch}{1.18}
\setlength{\tabcolsep}{5pt}
\resizebox{\linewidth}{!}{%
\begin{tabular}{@{}lrrrr@{}}
\toprule
Dimension & 2 & 20 & 200 & 400 \\
\midrule
FM width
& 384 & 832 & 1,280 & 1,408 \\
VarField width
& 384 & 832 & 1,280 & 1,408 \\

\addlinespace[4pt]
FM layers
& 4 & 7 & 9 & 10 \\
VarField layers
& 5 & 8 & 10 & 11 \\

\addlinespace[4pt]
FM updates
& 20,000 & 53,219 & 86,438 & 96,438 \\
VarField updates
& 20,000 & 53,219 & 86,438 & 96,438 \\

\addlinespace[4pt]
FM batch
& 512 & 366 & 284 & 267 \\
VarField batch
& 512 & 366 & 284 & 267 \\

\addlinespace[4pt]
SNIS bank
& 4,096 & 12,940 & 21,784 & 24,447 \\
\bottomrule
\end{tabular}%
}
\end{minipage}
\hfill
\begin{minipage}[t]{0.49\textwidth}
\vspace{0pt}
\centering
\caption{Variance estimation error (\%).}
\label{tab:variance_method_errors}

\renewcommand{\arraystretch}{1.18}
\setlength{\tabcolsep}{4pt}
\resizebox{\linewidth}{!}{%
\begin{tabular}{@{}clrrrr@{}}
\toprule
$d$ & Method & A & G & U & Mean \\
\midrule
\multirow{2}{*}{2}
& SNIS$^*$ & 27.87 & \textbf{0.22} & 29.31 & 19.13 \\
& VarField & \textbf{2.59} & 3.50
& \textbf{1.67} & \textbf{2.59} \\
\midrule
\multirow{2}{*}{20}
& SNIS$^*$ & 41.14 & 8.51 & 45.71 & 31.79 \\
& VarField & \textbf{1.59} & \textbf{0.86}
& \textbf{1.18} & \textbf{1.21} \\
\midrule
\multirow{2}{*}{200}
& SNIS$^*$ & 62.30 & 35.68 & 63.15 & 53.71 \\
& VarField & \textbf{5.74} & \textbf{4.17}
& \textbf{8.03} & \textbf{5.98} \\
\midrule
\multirow{2}{*}{400}
& SNIS$^*$ & 66.69 & 44.05 & 66.99 & 59.24 \\
& VarField & \textbf{9.73} & \textbf{2.69}
& \textbf{9.00} & \textbf{7.14} \\
\bottomrule
\end{tabular}%
}
\end{minipage}

\end{table*}

\paragraph{Results.}
We report mean relative error (MRE), obtained by averaging
the absolute relative deviation from the analytic reference
over the saved evaluation times.
Figure~\ref{fig:variance_comparison_toy} illustrates
similar local variance patterns for VarField and SNIS.
Figure~\ref{fig:variance_comparison_dimensions} and
Table~\ref{tab:variance_method_errors} demonstrate
VarField's accuracy in higher dimensions:
at $d=400$, its MRE remains between $2.69\%$ and $9.73\%$,
compared with $44.05\%$--$66.99\%$ for SNIS$^*$.
Across the three families, the mean error decreases
from $59.24\%$ to $7.14\%$. These experiments demonstrate the effectiveness of VarField in estimating conditional velocity variance, particularly in high-dimensional settings.
\par
\endgroup
\begingroup
\subsubsection{Effect of Variance Reduction on KL Divergence}
\label{app:variance_kl}

We investigate whether reducing conditional velocity variance
improves FM distribution fitting on 32D and 128D toy datasets.
The source and target distributions are
\begin{equation}
\mathbf{z}\sim\mathcal{N}(\mathbf{0},\mathbf{I}_D),
\qquad
\mathbf{y}\sim\frac{1}{16}\sum_{k=1}^{16}
\mathcal{N}(\boldsymbol{\mu}_k,0.1^2\mathbf{I}_D),
\label{eq:variance_kl_distributions}
\end{equation}
where $D\in\{32,128\}$ and the 16 component centers form
a regular simplex of rank 15.

We use two three-hidden-layer SiLU MLPs to fit the image
and semantic velocities through Flow Matching.
Both branches have width 128 in the 32D experiment;
their widths are 193 and 128, respectively, in the 128D
experiment. All settings use 4,000 training updates,
NFE 80, and 10 paired random seeds.

Semantic encodings are constructed from Gaussian component
identities. The 1D, 2D, and 4D encodings use one, two,
and four binary mode bits, respectively; four bits identify
all 16 modes. The 8D encoding adds four parity features,
while the 16D encoding uses whitened centered one-hot
representations with effective rank 15.
Semantic endpoints include Gaussian noise with standard
deviation $0.05$, and the semantic path finishes at time $0.7$.

The known Gaussian mixture admits analytic conditional velocity
moments, avoiding learned-predictor error.
Let $\mathbf{x}_t=(1-t)\mathbf{z}+t\mathbf{y}$,
$\mathbf{u}=\mathbf{y}-\mathbf{z}$, and let $\mathbf{s}_t$
denote the semantic state.
Writing $\mathbf{c}_k$ for the semantic code of component $k$,
define
\begin{equation}
\begin{aligned}
a_t &= (1-t)^2+0.1^2t^2, \\
\alpha_t &= \min(t/0.7,1), \\
b_t &= (1-\alpha_t)^2+0.05^2\alpha_t^2.
\end{aligned}
\end{equation}
With independent image and semantic path noises,
the component posterior weights satisfy
\begin{equation}
w_k
\propto
\exp\left(
-\frac{\|\mathbf{x}_t-t\boldsymbol{\mu}_k\|^2}{2a_t}
-\frac{\|\mathbf{s}_t-\alpha_t\mathbf{c}_k\|^2}{2b_t}
\right),
\qquad
\sum_{k=1}^{16}w_k=1.
\end{equation}
Let $\overline{\boldsymbol{\mu}}_t
=\sum_k w_k\boldsymbol{\mu}_k$.
The conditional velocity variance has the closed form
\begin{equation}
\begin{aligned}
\mathcal{V}_t(\mathbf{x}_t,\mathbf{s}_t)
&=
\operatorname{tr}\operatorname{Cov}
(\mathbf{u}\mid\mathbf{x}_t,\mathbf{s}_t,t) \\
&=
\frac{D\,0.1^2}{a_t}
+
\frac{(1-t)^2}{a_t^2}
\sum_{k=1}^{16}w_k
\|\boldsymbol{\mu}_k-\overline{\boldsymbol{\mu}}_t\|^2.
\end{aligned}
\label{eq:toy_analytic_velocity_variance}
\end{equation}
The image-only variance follows by omitting the semantic
likelihood from the posterior weights.

We use the analytic conditional velocity variance in
Eq.~\ref{eq:toy_analytic_velocity_variance} as ground truth
to assess variance reduction, avoiding learned-predictor error.
Distributional error is measured by cluster-KL, combining
mode-probability error with within-cluster diagonal Gaussian KL
and subtracting a target-sample baseline.
This is a diagnostic measure rather than the exact KL between
the full high-dimensional distributions.
Table~\ref{tab:variance_kl} reports variance reductions and
mean cluster-KL with standard errors across ten training seeds.

\begin{table*}[t]
\centering
\caption{Variance reduction and cluster-KL.}
\label{tab:variance_kl}
\small
\setlength{\tabcolsep}{4pt}
\renewcommand{\arraystretch}{1.2}
\resizebox{\textwidth}{!}{%
\begin{tabular}{@{}crrrrrr@{}}
\toprule
\shortstack{Semantic\\dim.}
& \multicolumn{3}{c}{32D data}
& \multicolumn{3}{c}{128D data} \\
\cmidrule(lr){2-4}\cmidrule(lr){5-7}
& \shortstack{Reduction\\(Analytic, \%) $\uparrow$}
& \shortstack{Reduction\\(MC, \%) $\uparrow$}
& Cluster-KL $\downarrow$
& \shortstack{Reduction\\(Analytic, \%) $\uparrow$}
& \shortstack{Reduction\\(MC, \%) $\uparrow$}
& Cluster-KL $\downarrow$ \\
\midrule
1
& 6.51 & $6.50\pm0.03$ & $8.329\pm0.051$
& 2.43 & $2.43\pm0.03$ & $39.665\pm0.269$ \\

2
& 13.19 & $13.19\pm0.05$ & $8.181\pm0.059$
& 4.93 & $4.93\pm0.03$ & $38.683\pm0.419$ \\

4
& 25.98 & $25.99\pm0.05$ & $4.365\pm0.118$
& 9.72 & $9.72\pm0.04$ & $40.504\pm0.712$ \\

8
& 30.85 & $30.86\pm0.04$ & $2.720\pm0.039$
& 11.54 & $11.55\pm0.04$ & $38.265\pm0.282$ \\

16
& \textbf{34.48}
& $\mathbf{34.49\pm0.05}$
& $\mathbf{2.471\pm0.056}$
& \textbf{12.90}
& $\mathbf{12.90\pm0.04}$
& $\mathbf{16.776\pm0.084}$ \\
\bottomrule
\end{tabular}%
}
\end{table*}

The 16D semantic encoding achieves both the largest
variance reduction and the lowest cluster-KL on both datasets.
Compared with 1D semantics, cluster-KL decreases by
$70.3\%$ and $57.7\%$ on the 32D and 128D datasets,
respectively. These results show that richer semantic
representations reduce conditional velocity uncertainty
and are accompanied by better distribution fitting,
providing empirical support for improving FM generation
through semantic variance reduction.

\par
\endgroup

\subsection{More Ablations and Experiments}
\label{ablation}
\subsubsection{Semantic Representation and Transport Schedule Ablations}
\label{sec:semantic-transport-ablation}

\noindent\textbf{Semantic Encoder Ablation without REPA.}
The preceding experiments use REPA together with JsFlow, so the effect of the
semantic representation may be coupled with representation alignment. To
isolate the semantic coordinates themselves, we remove REPA and
classifier-free guidance and compare different frozen visual encoders under
the same training setup. All variants use SiT-B/2, are trained for 600K
iterations, and use $t_c=0.5$. Table~\ref{tab:semantic_jsflow_no_repa}
therefore measures the effect of the semantic representation without the
additional benefit of REPA.

\begin{table}[t]
\caption{\textbf{Semantic encoder ablation without REPA.} All JsFlow variants
use SiT-B/2, are trained for 600K iterations without REPA or guidance, and
use $t_c=0.5$.}
\label{tab:semantic_jsflow_no_repa}
\centering
\fontsize{8}{10}\selectfont
\setlength{\tabcolsep}{4pt}
\renewcommand{\arraystretch}{1.1}

\begin{tabular*}{\linewidth}
{@{\extracolsep{\fill}}lccccc@{}}
\toprule
Representation
& FID$\downarrow$
& sFID$\downarrow$
& IS$\uparrow$
& Prec.$\uparrow$
& Rec.$\uparrow$ \\
\midrule

\textbf{Multi-Enc}
& \textbf{13.20}
& 7.03
& \textbf{101.88}
& \textbf{0.74}
& 0.50 \\

\midrule

DINOv1 ViT-B
& 13.31
& \textbf{6.45}
& 97.90
& 0.70
& 0.55 \\

DINOv2 ViT-B
& 16.46
& 6.58
& 94.17
& 0.66
& \textbf{0.58} \\

CLIP ViT-B
& 19.78
& 6.67
& 77.41
& 0.66
& 0.55 \\

MAE ViT-L
& 55.39
& 19.39
& 37.16
& 0.53
& 0.53 \\

MoCo-v3 ViT-B
& 117.14
& 33.70
& 13.94
& 0.35
& 0.28 \\

\bottomrule
\end{tabular*}
\end{table}

Multi-Enc combines CLIP, DINOv1, and DINOv2 representations. It achieves the
best FID of 13.20, the highest IS of 101.88, and the highest precision of
0.74. Among the individual encoders, DINOv1 performs best in FID and sFID,
reaching 13.31 and 6.45, respectively. DINOv2 obtains the highest recall of
0.58, indicating better sample coverage but lower fidelity than DINOv1.
CLIP remains competitive but is weaker on FID and IS. In contrast, MAE and
MoCo-v3 perform substantially worse, even though MAE uses a larger ViT-L
encoder.

These results show that semantic representation remains important even when
REPA is completely removed. In particular, the performance differences
between encoders cannot be attributed solely to the REPA alignment loss.
Instead, generation quality depends directly on how informative and
complementary the semantic coordinates are. The strong performance of
Multi-Enc further suggests that combining multiple semantic views is more
effective than simply increasing the capacity of a single encoder.

\begin{figure*}[t]
    \centering
    \includegraphics[width=\textwidth]
    {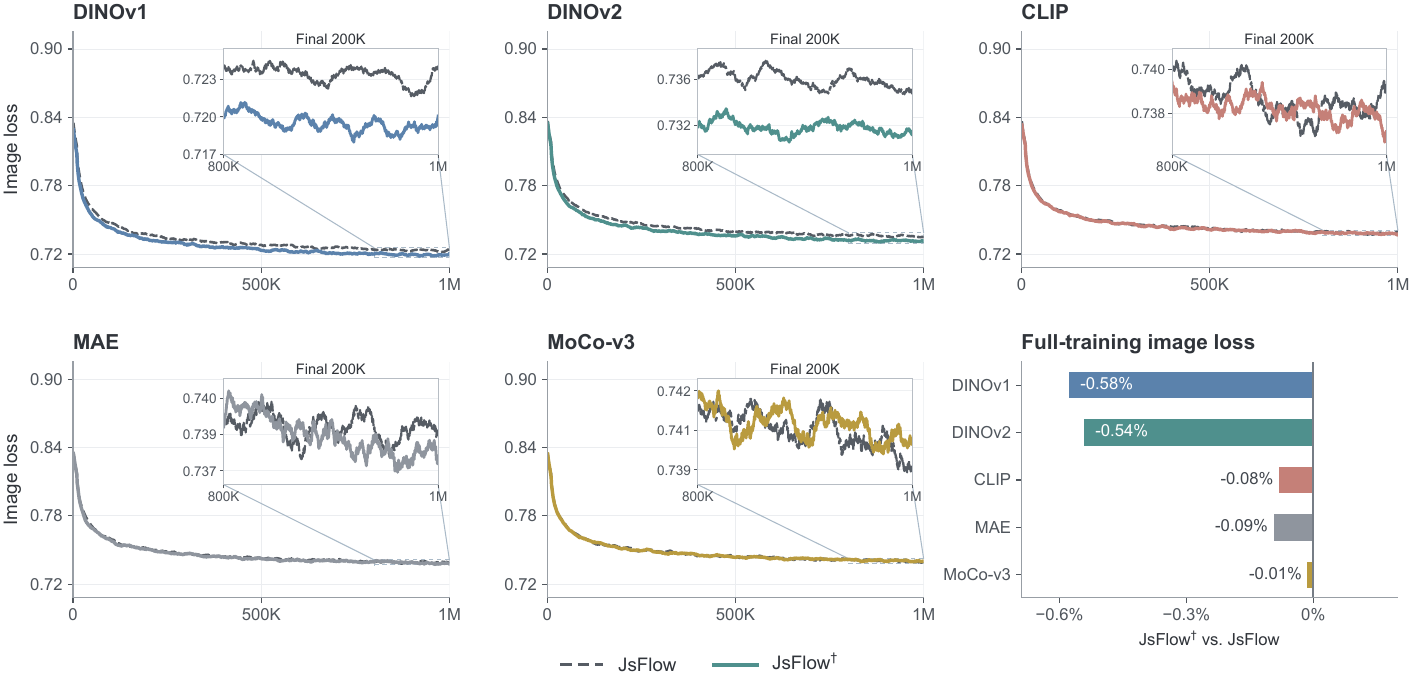}
    \caption{\textbf{Image training loss of JsFlow and
    JsFlow$^{\dagger}$ across five semantic encoders.}
    Each inset enlarges the final 200K training steps. The rightmost panel
    reports the relative change in image loss averaged over the full training
    trajectory, where negative values indicate lower loss for
    JsFlow$^{\dagger}$.}
    \label{fig:jsflow_image_loss_comparison}
\end{figure*}

\noindent\textbf{Image-loss Analysis.}
We further compare the optimization behavior of JsFlow and
JsFlow$^{\dagger}$ across five individual semantic encoders.
JsFlow$^{\dagger}$ uses gradient-decoupled semantic prediction
to reduce interference between semantic prediction and image generation.
Figure~\ref{fig:jsflow_image_loss_comparison} shows their image-loss
trajectories, with the final 200K iterations enlarged in each inset.

JsFlow$^{\dagger}$ yields a lower average image training loss for all five
encoders. The largest reductions occur with DINOv1 and DINOv2, for which the
full-trajectory loss decreases by 0.576\% and 0.540\%, respectively. The
reductions are smaller for CLIP, MAE, and MoCo-v3, suggesting that the benefit
of optimization decoupling depends on the semantic representation. Together
with Table~\ref{tab:semantic_jsflow_no_repa}, these results show that
informative and complementary semantic features improve generation, while
decoupling the semantic objective can further reduce interference with image
optimization. Since training loss is not itself a generation metric, we use
it as evidence about optimization behavior rather than as a substitute for
FID or sFID.

\noindent\textbf{Transport Schedule Choices.}
We compare three ways of transporting the semantic representation: Hard,
Global-soft, and Local-$C^1$. We use generation progress $t\in[0,1]$, from
noise to data, and set the transition point to $T\equiv t_c=0.7$. For the
local smoothing interval, we use $\delta=0.05$. We further define
\begin{equation}
u=\frac{t}{T},\qquad
x=\frac{T-t}{\delta},\qquad
g(u)=u+4u^3-7u^4+3u^5.
\end{equation}

\begin{figure*}[t]
    \centering
    \includegraphics[width=\textwidth]
    {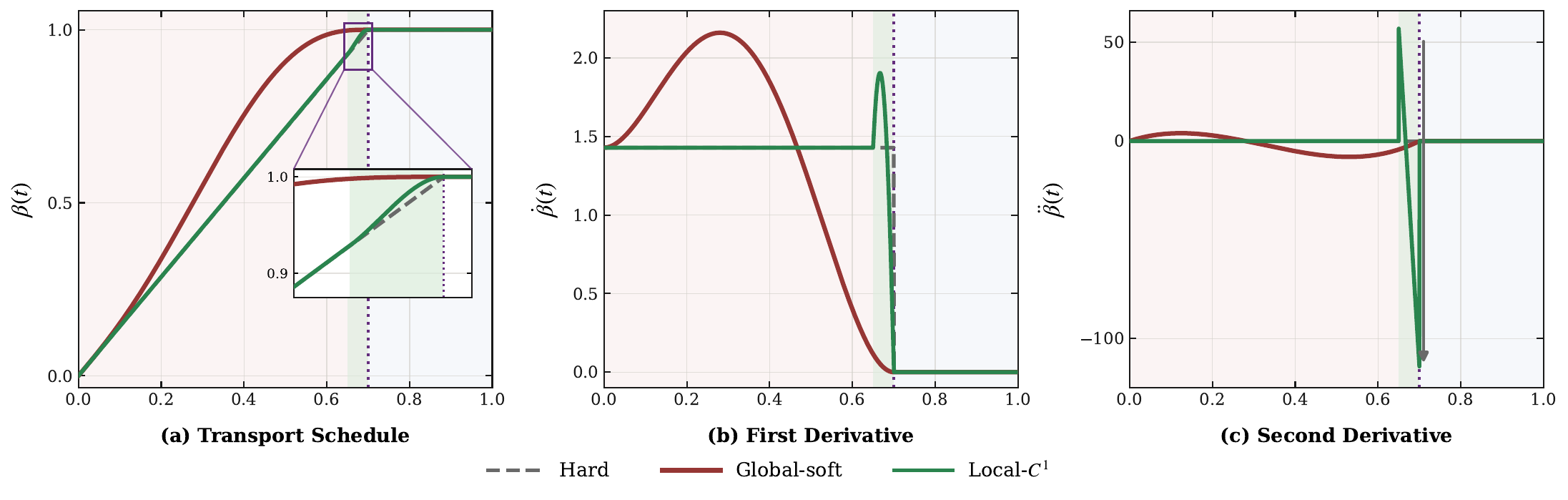}
    \caption{Displacement and its first two derivatives for the three
    transport schedules. The inset in \textbf{(a)} shows the local transition
    near $t_c=0.7$.}
    \label{fig:semantic-transport-kinematics}
\end{figure*}

Hard uses a linear ramp before $t_c$ and remains constant afterward.
Global-soft replaces the complete ramp with a polynomial whose first two
derivatives vanish at $t_c$. Local-$C^1$ keeps the linear Hard target over
most of the trajectory and smooths only the short interval
$[T-\delta,T]$. Their exact expressions and quantitative results are listed
in Table~\ref{tab:semantic-transport-schedules}; the corresponding
displacement, velocity, and acceleration curves are shown in
Figure~\ref{fig:semantic-transport-kinematics}.

\begin{table*}[t]
    \centering
    \caption{Semantic transport schedules and ablation results
    ($N=1{,}500$).}
    \label{tab:semantic-transport-schedules}
    \small
    \renewcommand{\arraystretch}{1.5}
    \setlength{\tabcolsep}{7pt}
    \begin{tabular}{@{}llccc@{}}
        \toprule
        Schedule
        & Semantic displacement $\beta(t)$
        & Continuity at $t_c$
        & FID $\downarrow$
        & $\Delta$ \\
        \midrule

        Hard
        & $\displaystyle
          \begin{cases}
          t/T, & t<T,\\
          1,   & t\ge T
          \end{cases}$
        & $C^0$
        & $\mathbf{32.662}$
        & --- \\

        Global-soft
        & $\displaystyle
          \begin{cases}
          g(u), & t<T,\\
          1,    & t\ge T
          \end{cases}$
        & $C^2$
        & $34.930$
        & $+2.269$ \\

        Local-$C^1$
        & $\displaystyle
          \begin{cases}
          t/T, & t\le T-\delta,\\
          1-\dfrac{\delta}{T}x^2(2-x),
              & T-\delta<t<T,\\
          1, & t\ge T
          \end{cases}$
        & $C^1$
        & $34.802$
        & $+2.140$ \\

        \bottomrule
    \end{tabular}
\end{table*}

Although the Hard schedule has a discontinuous first derivative at $t_c$, it
achieves the best FID of $32.662$. Global-soft and Local-$C^1$ improve the
smoothness of the transition, but obtain FIDs of $34.930$ and $34.802$,
respectively. One possible explanation is that Hard provides a simpler
supervision target: before $t_c$, its displacement is linear and its velocity
is constant. In contrast, the smoothed schedules introduce nonlinear targets
and larger local derivative variations, which may make optimization more
difficult under the same training budget. These results suggest that increased
schedule smoothness does not necessarily lead to better generation quality.


\subsubsection{Sampling Steps and Guidance Ablations}
\label{app:sampling_guidance_ablations}

\begin{figure*}[!htbp]
    \centering
    \includegraphics[width=0.8\textwidth]{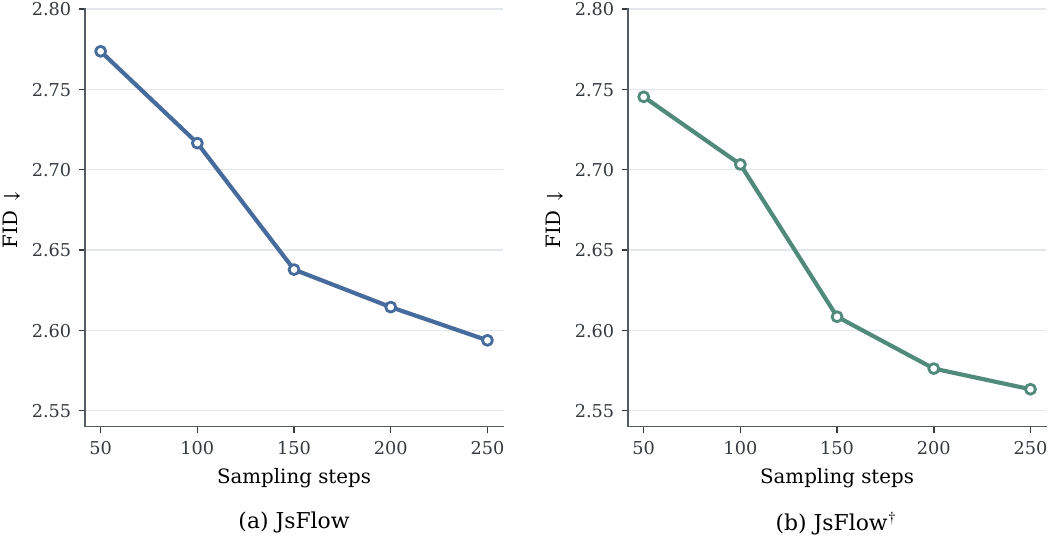}
    \caption{
    Effect of the number of sampling steps on generation quality for
    \textbf{(a) JsFlow} and \textbf{(b) JsFlow}$^{\dagger}$.
    FID is computed using 50K generated samples without classifier-free
    guidance. Both models exhibit a consistent reduction in FID as the
    sampling budget increases from 50 to 250 steps.
    }
    \label{fig:sampling_steps_fid}
\end{figure*}
\noindent\textbf{Sampling Steps. }
Figure~\ref{fig:sampling_steps_fid} studies the effect of the sampling
budget on the generation quality of JsFlow and JsFlow$^{\dagger}$.
For both models, FID decreases monotonically as the number of sampling
steps increases, indicating that the learned joint image--semantic
velocity field remains stable under increasingly accurate numerical
integration. Specifically, the FID of JsFlow decreases from 2.77 at
50 steps to 2.59 at 250 steps, while that of JsFlow$^{\dagger}$
decreases from 2.75 to 2.56. The largest improvement is obtained when
increasing the sampling budget from 100 to 150 steps, after which the
gain gradually saturates. JsFlow$^{\dagger}$ consistently achieves a
lower FID across all evaluated sampling budgets, with a final FID of
2.56 at 250 steps. These results show that both variants already
produce competitive samples with a relatively small number of
function evaluations, while additional sampling steps provide further,
though diminishing, improvements in generation quality.

\noindent\textbf{CFG Configuration.}
Table~\ref{tab:cfg_results} reports FID-5K for 16 representative CFG
configurations. All configurations are evaluated with the same JsFlow-XL
model trained for 400K steps, while all other sampling settings are kept
fixed.

\begin{table*}[!htbp]
    \centering
    \caption{Component-wise CFG ablations using the same JsFlow-XL model
    trained for 400K steps. Left: image and semantic guidance scales with
    interval $[0,0.90]$. Right: guidance interval configurations.}
    \label{tab:cfg_results}
    \small

    \begin{minipage}[t]{0.43\textwidth}
        \centering
        \textbf{(a) Guidance scales}\\[3pt]
        \setlength{\tabcolsep}{10pt}
        \begin{tabular}{ccc}
            \toprule
            $w_1$ (image)
            & $w_2$ (semantic)
            & FID-5K $\downarrow$ \\
            \midrule
            1.00 & 1.00  & 8.828 \\
            1.50 & 1.50  & 8.409 \\
            2.75 & 2.75  & 8.600 \\
            \textbf{3.00} & \textbf{3.00} & 8.693 \\
            3.50 & 3.50  & 8.897 \\
            4.00 & 4.00  & 9.075 \\
            2.75 & 1.125 & 8.330 \\
            3.00 & 1.25  & \textbf{8.325} \\
            \bottomrule
        \end{tabular}
    \end{minipage}
    \hfill
    \begin{minipage}[t]{0.53\textwidth}
        \centering
        \textbf{(b) Guidance intervals}\\[3pt]
        \setlength{\tabcolsep}{7pt}
        \begin{tabular}{cccc}
            \toprule
            $w_1$
            & $w_2$
            & Interval
            & FID-5K $\downarrow$ \\
            \midrule
            2.75 & 1.70 & $[0,0.800]$ & 8.525 \\
            2.75 & 1.70 & $[0,0.825]$ & 8.480 \\
            2.75 & 1.70 & $[0,0.850]$ & 8.439 \\
            2.75 & 1.70 & $[0,0.900]$ & 8.344 \\
            3.00 & 1.00 & $[0,0.900]$ & \textbf{8.339} \\
            3.00 & 1.00 & $[0.10,0.90]$ & 8.342 \\
            3.00 & 1.00 & $[0,0.950]$ & 9.382 \\
            3.00 & 1.00 & $[0,1.000]$ & 12.601 \\
            \bottomrule
        \end{tabular}
    \end{minipage}
\end{table*}

The scale sweep includes the $w_1=w_2=3.0$ configuration together
with representative symmetric and asymmetric alternatives. The interval
sweep shows that applying guidance throughout the full trajectory degrades
FID, while ending guidance before the final refinement stage performs better.

\begingroup

\subsubsection{Encoder and Design Ablations}
\label{app:encoder_design_ablations}

We evaluate different semantic encoders and their combinations using
Lightning-B/1 with JsFlow$^\dagger$, without temporal scheduling.
The comparison includes DINOv3, SigLIP~2, C-RADIOv4, and the
Haar2-stat128 statistical features.
ImageNet Top-1 accuracy measures classification using each encoder's
CLS-token features, serving as a proxy for discriminative representation
quality. Haar2-stat128 uses its corresponding statistical features.

\begin{table*}[t]
\centering
\caption{Encoder comparison.}
\label{tab:extended_encoder_comparison}
\setlength{\tabcolsep}{8pt}
\renewcommand{\arraystretch}{1.1}
\begin{tabular}{@{}lrrrr@{}}
\toprule
Encoder & Top-1 (\%) $\uparrow$
& FID $\downarrow$ & IS $\uparrow$ & sFID $\downarrow$ \\
\midrule
CLIP
& 75.09 & 15.84 & 74.50 & 7.44 \\
DINOv1
& 77.86 & 12.25 & 92.77 & 7.55 \\
DINOv2
& 83.94 & 14.53 & 83.60 & 7.48 \\
DINOv3
& 82.48 & 15.00 & 78.43 & 7.35 \\
SigLIP~2
& 84.20 & 15.50 & 76.51 & 7.23 \\
C-RADIOv4
& \textbf{87.19} & 15.42 & 76.74 & 7.11 \\
MoCo-v3
& 72.86 & 17.44 & 72.15 & \textbf{6.13} \\
Haar2-stat128
& 43.99 & 16.81 & 70.65 & 7.63 \\
\midrule
CLIP + DINOv1
& --- & 12.12 & 94.07 & 7.55 \\
DINOv1 + DINOv2
& --- & 12.22 & 97.30 & 7.56 \\
CLIP + DINOv2
& --- & 14.09 & 84.68 & 7.71 \\
CLIP + DINOv1 + DINOv2
& --- & \textbf{11.70} & \textbf{98.37} & 7.35 \\
\midrule
REPA baseline
& --- & 17.78 & 67.14 & 7.36 \\
\bottomrule
\end{tabular}
\end{table*}

Table~\ref{tab:extended_encoder_comparison} shows that higher
classification accuracy does not necessarily yield better generation.
For example, C-RADIOv4 achieves higher Top-1 accuracy than DINOv1
but a worse FID.
The three-encoder combination achieves the best FID and IS,
outperforming all tested single encoders on these metrics.
Removing any encoder worsens both metrics, supporting the value
of complementary semantic information.

We further isolate multiple semantic tokens, temporal scheduling,
and gradient decoupling under the same training setup.
To reduce architectural and parameter differences, all configurations
use the same two-layer semantic-tower architecture as JsFlow$^\dagger$
with Lightning-B/1, totaling approximately 187M parameters.
Single-semantic configurations use DINOv2, while multi-semantic
configurations combine CLIP, DINOv1, and DINOv2.

\begin{table*}[t]
\centering
\caption{Design ablations.}
\label{tab:controlled_design_ablations}
\setlength{\tabcolsep}{8pt}
\renewcommand{\arraystretch}{1.1}
\begin{tabular}{@{}lrrr@{}}
\toprule
Method & FID $\downarrow$ & IS $\uparrow$ & sFID $\downarrow$ \\
\midrule
Single-semantic REG-style baseline
& 15.40 & 85.31 & 8.37 \\
Single-semantic + temporal scheduling
& 14.57 & 89.33 & 8.32 \\
Multi-semantic
& 12.10 & 91.36 & 6.35 \\
Single-semantic + gradient decoupling
& 14.53 & 83.60 & 7.48 \\
Multi-semantic + temporal scheduling
& 9.68 & 108.35 & \textbf{6.26} \\
Multi-semantic + gradient decoupling
& 11.70 & 98.37 & 7.35 \\
Single-semantic + temporal scheduling + gradient decoupling
& 13.94 & 90.65 & 7.54 \\
All components
& \textbf{9.64} & \textbf{111.20} & 6.41 \\
\bottomrule
\end{tabular}
\end{table*}

As shown in Table~\ref{tab:controlled_design_ablations},
multiple semantic tokens provide the largest individual FID improvement,
reducing FID from 15.40 to 12.10.
Temporal scheduling further reduces FID to 9.68 in the multi-semantic
setting, and combining all components achieves the best FID and IS.
Gradient decoupling preserves semantic conditioning while preventing
the semantic loss from directly updating the image backbone,
mitigating interference from auxiliary semantic optimization.

\subsubsection{Compatibility with Other Frameworks}
\label{app:framework_compatibility}

Our variance-based design principle complements advances in
representation learning and tokenizer design.
RAE uses pretrained representations as the generative space;
RecTok introduces semantic distillation into flow trajectories;
REPA-E jointly optimizes the VAE and diffusion model through
representation alignment; and VTP combines contrastive,
self-supervised, and reconstruction objectives for tokenizer pretraining.
We evaluate the compatibility of JsFlow$^\dagger$ with configurations
associated with these methods.

\begin{table*}[t]
\centering
\caption{Compatibility results.}
\label{tab:framework_compatibility}
\setlength{\tabcolsep}{8pt}
\renewcommand{\arraystretch}{1.1}
\begin{tabular}{@{}lrrrr@{}}
\toprule
Method & Parameters (M)
& FID $\downarrow$ & IS $\uparrow$ & sFID $\downarrow$ \\
\midrule
REPA baseline
& 137.90 & 17.78 & 67.14 & 7.36 \\
JsFlow$^\dagger$
& 186.74 & 9.64 & 111.20 & 6.41 \\
\midrule
VTP + JsFlow$^\dagger$
& 186.79 & 10.11 & 111.10 & 6.19 \\
RecTok + JsFlow$^\dagger$
& 186.89 & 8.05 & 117.29 & 5.22 \\
REPA-E + JsFlow$^\dagger$
& 186.74 & 8.21 & 112.55 & \textbf{4.78} \\
RAE v1 + JsFlow$^\dagger$
& 187.87 & 36.21 & 51.54 & 25.05 \\
RAE v2 + JsFlow$^\dagger$
& \textbf{121.67} & \textbf{5.90} & \textbf{154.75} & 9.49 \\
\bottomrule
\end{tabular}
\end{table*}

Table~\ref{tab:framework_compatibility} reports generative-network
parameter counts and generation metrics.
The combinations with RecTok, REPA-E, and RAE v2 improve FID and IS
over the JsFlow$^\dagger$ baseline.
Although RAE v1 performs poorly in our setup, the RAE v2 configuration
achieves an FID of 5.90 with fewer generative-network parameters.
These results support the compatibility of JsFlow with different
representations and generative configurations.

\subsubsection{Text-to-image generation.}
We extend JsFlow to text-to-image generation on CC3M using a
text-conditioned MMDiT backbone. Specifically, we adopt a 24-layer
MMDiT with a hidden width of 768, a frozen Stable Diffusion VAE,
and a frozen CLIP-L text encoder. JsFlow additionally incorporates
semantic features from CLIP, DINOv1, and DINOv2.
Both REPA and JsFlow are trained with a batch size of 256 and
evaluated after 50K and 100K training updates.
Real CC3M image--text pairs are also evaluated as a reference
under the same evaluation protocol.

\begin{table}[!htbp]
    \centering
    \caption{
        Text-to-image generation on CC3M.
        Bold indicates the better result between REPA and JsFlow
        at the same number of training updates.
        Real images provide an empirical reference rather than
        a competing generation method.
    }
    \label{tab:cc3m_t2i}
        \renewcommand{\arraystretch}{1.5}
    \setlength{\tabcolsep}{7pt}
  {
        \begin{tabular}{lcrrrr}
            \toprule
            Method & Steps
            & FID $\downarrow$
            & IS $\uparrow$
            & sFID $\downarrow$
            & CLIPScore $\uparrow$ \\
            \midrule
            Real images & --
            & 19.75 & 27.37 & 95.61 & 23.77 \\
            \midrule
            REPA & 50K
            & 31.20 & 14.57 & \textbf{98.30} & 17.27 \\
            JsFlow & 50K
            & \textbf{27.00} & \textbf{17.17}
            & 100.17 & \textbf{18.54} \\
            \midrule
            REPA & 100K
            & 24.06 & 15.91 & \textbf{98.67} & 18.40 \\
            JsFlow & 100K
            & \textbf{22.04} & \textbf{20.07}
            & 99.77 & \textbf{19.74} \\
            \bottomrule
        \end{tabular}
    }
\end{table}

As shown in Table~\ref{tab:cc3m_t2i}, JsFlow achieves lower FID
and higher IS and CLIPScore at both checkpoints.
These results indicate improved generation quality and
text--image alignment at the same number of training updates,
although sFID remains higher than that of REPA.
Figure~\ref{fig:cc3m_t2i} provides selected qualitative comparisons
using matched text prompts and initial image noise.
Together, these results support the applicability of semantic-assisted
joint generation beyond class-conditional synthesis, including
settings with richer textual conditioning.

\begin{figure*}[t]
    \centering
    \includegraphics[width=\textwidth]{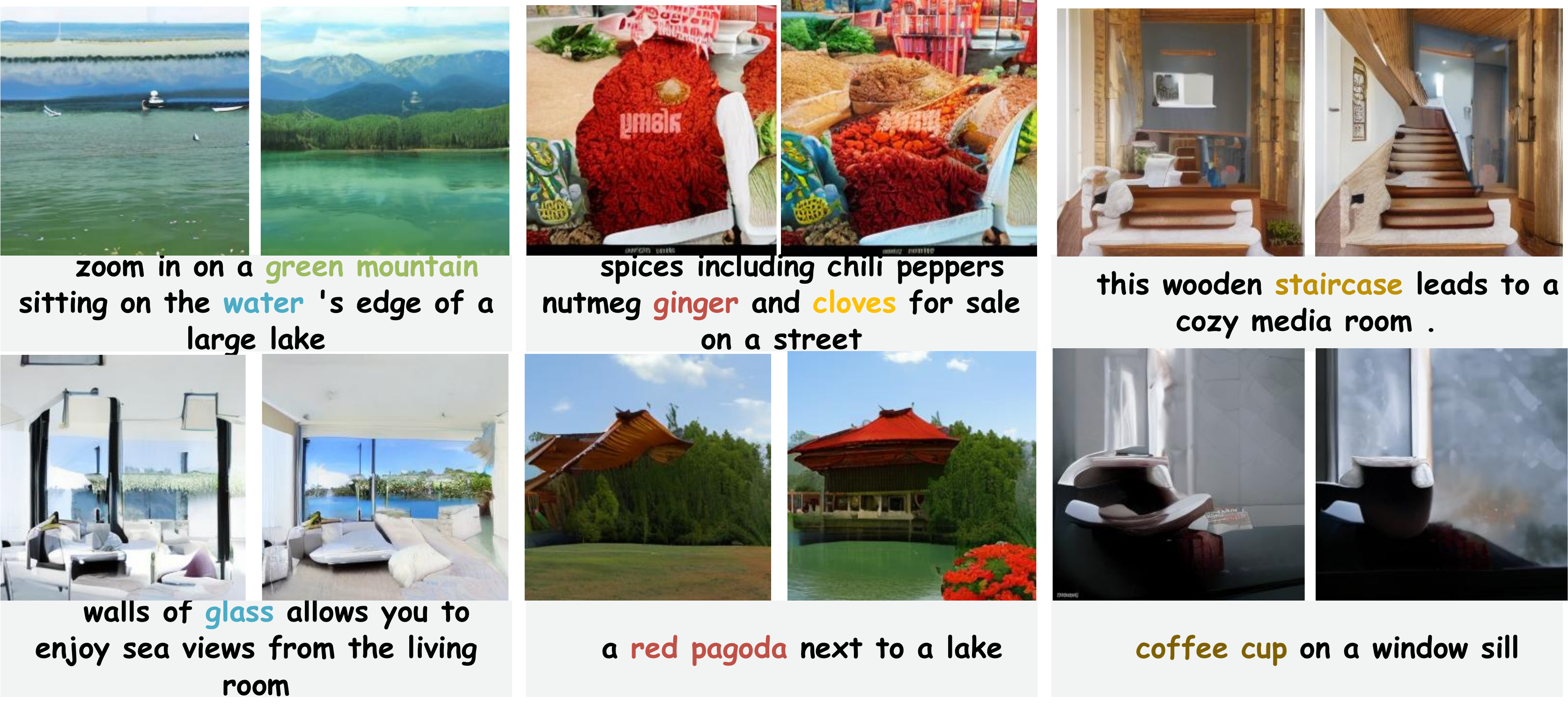}
    \caption{
        Selected qualitative comparisons of REPA and JsFlow
        on CC3M. Within each pair, REPA is shown on the left
        and JsFlow on the right, with the corresponding text
        prompt below.
        Both methods use their 100K-update EMA checkpoints,
        250 Euler ODE sampling steps, and CFG scale 1,
        with matched prompts and initial image noise.
        Examples are manually selected for qualitative illustration.
    }
    \label{fig:cc3m_t2i}
\end{figure*}
\par
\endgroup

\section{More Visualization Results}

\label{app:visualization_results}
In this section, we provide additional qualitative results. We first
visualize how the images generated by different methods evolve over the
course of training, illustrating their convergence behavior and the gradual
emergence of recognizable semantic structures. We then present additional
class-conditional samples from selected categories under both guided and
unguided sampling settings, providing a broader qualitative assessment of
generation quality, semantic consistency, and sample diversity.
\begin{figure*}[!htbp]
    \centering
    \includegraphics[width=\textwidth]{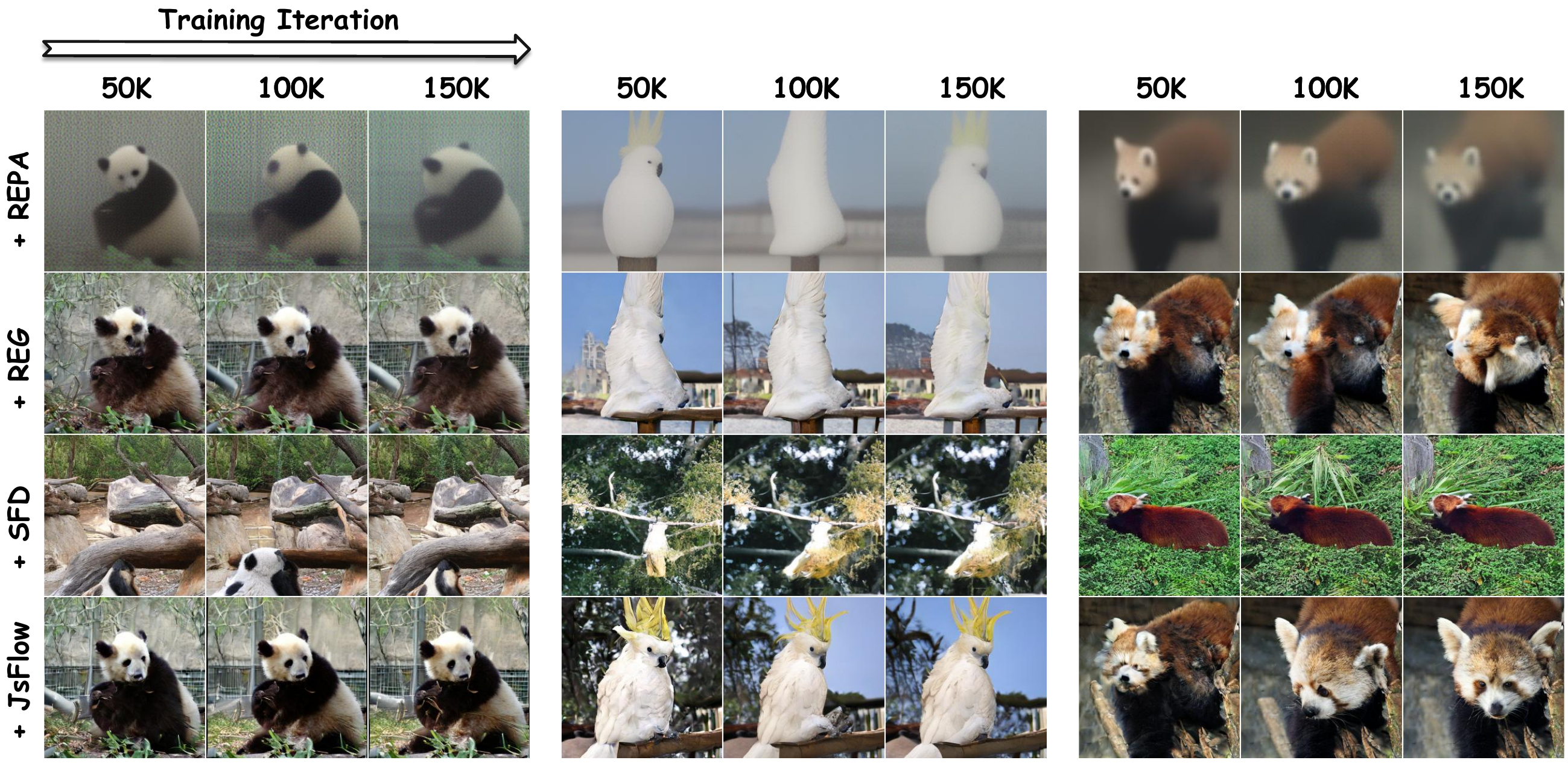}
    \caption{\textbf{Qualitative comparison across training iterations.}
    Generated samples from REPA, REG, SFD, and JsFlow at $50$K, $100$K,
    and $150$K training iterations. JsFlow forms recognizable and
    consistent semantic structures earlier than the compared methods.}
    \label{fig:qualitative_convergence}
\end{figure*}

\input{sec/app/visual}

%% file: sec/app/pre.tex
\section{Additional Preliminaries and Related Work}
\label{app:prelim_related}

The main paper presents the core Flow Matching formulation and the proposed augmented image--semantic transport. This section provides additional background of
 JsFlow.
\subsection{Additional Preliminaries}
\label{app:additional_preliminaries}

\textbf{Diffusion Transformer Backbones.} Diffusion Transformers (DiT)  parameterize generative models with a Vision Transformer operating on patchified image latents. Given an intermediate latent $\mathbf{x}_t \in \mathbb{R}^{L \times C_x}$ with $L$ image tokens of dimension $C_x$, the model first projects the input into the Transformer hidden space: \begin{equation} \mathbf{h}_t = \mathbf{x}_t\mathbf{W}_{\mathrm{emb}}, \qquad \mathbf{W}_{\mathrm{emb}} \in \mathbb{R}^{C_x\times D}. \end{equation} The Transformer processes $\mathbf{h}_t$ under timestep and class conditioning to produce $\mathbf{o}_t\in\mathbb{R}^{L\times D}$. For flow-based models, the final projection predicts the velocity field: \begin{equation} \mathbf{v}_{\theta}(\mathbf{x}_t,t,y) = \mathbf{o}_t\mathbf{W}_{\mathrm{dec}}, \qquad \mathbf{W}_{\mathrm{dec}} \in \mathbb{R}^{D\times C_x}. \end{equation} SiT and LightningDiT emphasize two complementary aspects of generative Transformer design. SiT extends the DiT backbone to the stochastic-interpolant framework, learning continuous-time velocity fields and supporting both ODE- and SDE-based sampling. LightningDiT instead focuses on training efficiency by combining vision-aligned VAE latents with optimized training strategies and architectural designs.

Despite their different objectives, both models operate on sequences of latent image tokens and expose intermediate token representations throughout the Transformer blocks. This shared interface allows JsFlow to prepend semantic tokens and jointly predict image and semantic velocities without redesigning the backbone. It also enables direct representation-level supervision on intermediate hidden states.

\textbf{Representation Alignment.}
REPA introduces an auxiliary objective that aligns the intermediate representations of a generative Transformer with visual features extracted from a frozen pretrained encoder. Given a clean image $\mathbf{x}$, the encoder produces patch-level target representations
\begin{equation}
    \mathbf{R}
    =
    E_{\mathrm{vis}}(\mathbf{x})
    \in
    \mathbb{R}^{N \times D_R},
\end{equation}
where $E_{\mathrm{vis}}$ remains frozen during training, $N$ denotes the number of visual tokens, and $D_R$ is their feature dimension. For an intermediate image latent $\mathbf{X}_t$, let $\mathbf{H}_t^{(\ell)}$ denote the image-token representations produced by the $\ell$-th Transformer block. A trainable projection head $g_{\phi}$ maps these representations into the feature space of the visual encoder:
\begin{equation}
    \widehat{\mathbf{R}}_t^{(\ell)}
    =
    g_{\phi}\left(\mathbf{H}_t^{(\ell)}\right)
    \in
    \mathbb{R}^{N \times D_R}.
\end{equation}
REPA encourages the projected hidden representations to match the clean encoder targets through a token-wise similarity objective:
\begin{equation}
    \mathcal{L}_{\mathrm{REPA}}
    =
    -
    \mathbb{E}
    \left[
        \frac{1}{N}
        \sum_{n=1}^{N}
        \operatorname{sim}
        \left(
            \mathbf{R}_{n},
            \widehat{\mathbf{R}}_{t,n}^{(\ell)}
        \right)
    \right],
\end{equation}
where $\operatorname{sim}(\cdot,\cdot)$ is typically instantiated as cosine similarity. The alignment objective is jointly optimized with the original Flow Matching objective:
\begin{equation}
    \mathcal{L}
    =
    \mathcal{L}_{\mathrm{FM}}
    +
    \lambda_{\mathrm{REPA}}
    \mathcal{L}_{\mathrm{REPA}}.
\end{equation}
In JsFlow, REPA and joint semantic transport operate at different but complementary levels. REPA provides auxiliary representation-level supervision for intermediate image tokens, without introducing the target representations into the flow state or defining a transport path for them. In contrast, JsFlow explicitly incorporates semantic variables $\mathbf{C}_t$ into the joint generative state, transports them along dedicated semantic paths, and jointly predicts the image and semantic velocity fields. Thus, REPA improves the internal representations of the backbone, while joint semantic transport directly augments the generative state and reduces velocity ambiguity.

\subsection{More Discussion on Related Work}
\label{app:additional_related_work}

\textbf{Generative Models for Image Generation.}
Diffusion models learn to reverse a gradual noising process and have
achieved strong image synthesis performance~\citep{ho2020ddpm,nichol2021improved,adm}.
Score-based formulations connect this process to stochastic differential
equations and an associated probability flow ODE~\citep{song2021score}.
Latent diffusion reduces computational cost by operating in a compressed
image space~\citep{latent_diffusion}, while Transformer backbones improve
scalability~\citep{dit,sit}.
Flow Matching trains continuous normalizing flows through velocity
regression along prescribed probability paths~\citep{lipman2023flow,albergo2023interpolants}.
Rectified Flow uses straight-line interpolations between paired source
and target samples; its reflow procedure progressively straightens
learned trajectories to support sampling with fewer numerical integration
steps~\citep{liu2023rectified}.
Rectified Noise learns to inject noise into the velocity field of a
pretrained Rectified Flow model~\citep{gu2026rectified}.
Large-scale text-to-image models also build on flow matching~\citep{esser2024scaling}.
For layout control, Laytrol initializes its control network with weights
from a pretrained multimodal diffusion transformer~\citep{huang2026laytrol}.
For multi-view generation, ViewMask-1-to-3 jointly predicts masked visual
tokens across views using discrete diffusion~\citep{zhu2026viewmask}.

\textbf{Efficient Training of Diffusion and Flow Models.}
Recent work accelerates training through improved training strategies,
latent representations, and supervision.
FasterDiT improves training strategies and timestep supervision without
changing the architecture~\citep{yao2024fasterdit}, while LightningDiT
combines vision-aligned latents with an efficient training
recipe~\citep{lightningdit}.
Masked training reduces computation or strengthens representation
learning~\citep{zheng2024maskdit,gao2023mdt}, and REPA and REPA-E exploit
pretrained visual features through representation alignment and
end-to-end VAE tuning~\citep{repa,repae}.
Contrastive Flow Matching introduces a contrastive objective to improve
separation between conditional flows~\citep{stoica2025contrastive}.
Joint image--feature modeling provides another route: REG and ReDi
jointly generate image latents and semantic features~\citep{reg,redi},
while SFD coordinates semantic and texture generation through
asynchronous schedules~\citep{sfd}.

\textbf{Semantic Guidance beyond Generation.}
In robotics, visual information about objects and their spatial
relationships helps guide action selection and path
planning~\citep{shi2026intelligent}.
SATATrack uses target language descriptions to guide
temporal context propagation and applies online feature-distribution
alignment for UAV tracking~\citep{qiao2026semantic}.
For vision-language models, TPT adapts prompts through entropy
minimization over confidence-selected augmented
views~\citep{shu2022tpt}, while TDA uses a dynamic key--value cache
for adaptation without backpropagation~\citep{karmanov2024tda}.
DPE jointly evolves visual and textual prototypes to accumulate
task-specific knowledge~\citep{zhang2024dpe}.
BPRE further couples feature-quality assessment with prototype
refinement through bidirectional feedback~\citep{qiao2026bidirectional},
and CPL-NC combines a class-aware prototype cache with negative
contrastive learning to mitigate prototype degradation and confusion
between similar classes~\citep{qiao2025class}.
Together, these methods explore complementary uses of semantic
guidance, prompt adaptation, and prototype refinement to improve
visual recognition under changing conditions.
\clearpage

%% file: sec/app/theoretical.tex
\section{Theoretical Analysis and Proofs}
\label{app:theory}

\subsection{Proofs of Main Theoretical Results}
\label{app:main_proofs}
\noindent
\begin{figure}[t]
    \centering
    \includegraphics[width=\linewidth]{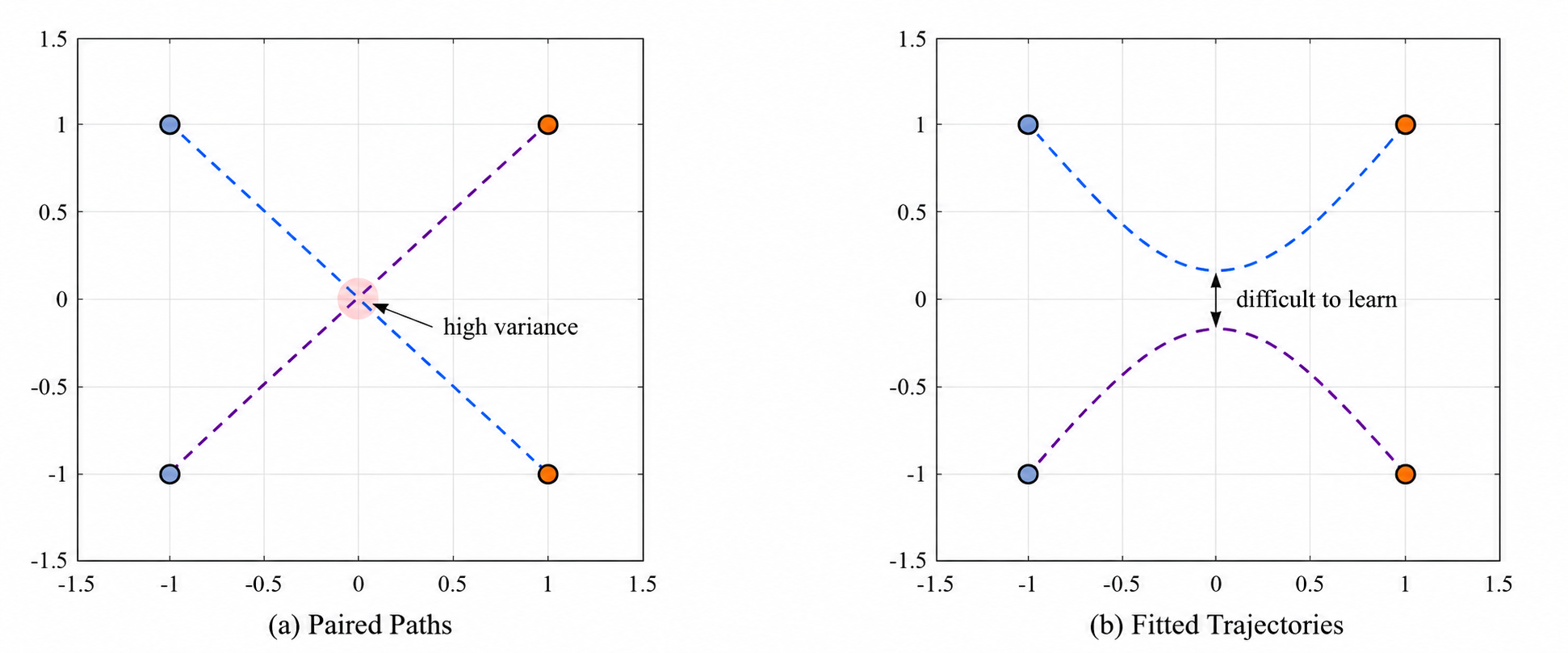}
    \caption{\textbf{Geometric interpretation of velocity variance.}
    (a) Intersecting paired paths induce conflicting velocity targets at the same intermediate state, leading to high conditional variance.
    (b) Consequently, fitting the velocity field around such ambiguous regions becomes more difficult.}
    \label{fig:velocity_ambiguity}
\end{figure}
\textbf{Theorem 1 (Bias--variance decomposition of Flow Matching).}
\textit{
Assume finite second moments and that the training randomness
$\mathcal{D}$ is independent of the evaluation source--target pair.
Let $\widehat{\theta}(\mathcal{D})$ denote the parameters obtained
under $\mathcal{D}$, and write
}
\[
    \widehat{\mathbf{v}}_{\mathcal{D}}^{X}(\mathbf{Z}_t,t)
    :=
    \mathbf{v}_{\widehat{\theta}(\mathcal{D})}^{X}(\mathbf{Z}_t,t).
\]
\textit{
For squared image-velocity regression, the conditional prediction risk
decomposes as
}
\begin{align*}
    &
    \mathbb{E}_{\mathcal{D},\,\mathbf{U}_X\mid\mathbf{Z}_t,t}
    \left[
        \left\|
            \widehat{\mathbf{v}}_{\mathcal{D}}^{X}(\mathbf{Z}_t,t)
            -
            \mathbf{U}_X(t)
        \right\|_2^2
    \right]
    \\[3pt]
    &=
    \underbrace{
        \left\|
            \overline{\mathbf{v}}^{X}(\mathbf{Z}_t,t)
            -
            \mathbf{m}_{Z}(\mathbf{Z}_t,t)
        \right\|_2^2
    }_{\text{squared bias}}
    +
    \underbrace{
        \operatorname{Tr}
        \operatorname{Cov}_{\mathcal{D}}
        \left(
            \widehat{\mathbf{v}}_{\mathcal{D}}^{X}(\mathbf{Z}_t,t)
            \mid
            \mathbf{Z}_t,t
        \right)
    }_{\text{estimation variance}}
    +
    \underbrace{
        \operatorname{Tr}
        \operatorname{Cov}
        \left(
            \mathbf{U}_X(t)
            \mid
            \mathbf{Z}_t,t
        \right)
    }_{\text{irreducible velocity variance}},
\end{align*}
\textit{where}
\[
    \mathbf{m}_{Z}(\mathbf{Z}_t,t)
    :=
    \mathbb{E}
    \left[
        \mathbf{U}_X(t)\mid\mathbf{Z}_t,t
    \right],
    \qquad
    \overline{\mathbf{v}}^{X}(\mathbf{Z}_t,t)
    :=
    \mathbb{E}_{\mathcal{D}}
    \left[
        \widehat{\mathbf{v}}_{\mathcal{D}}^{X}(\mathbf{Z}_t,t)
    \right].
\]

\medskip
\noindent
\textit{Proof.}
Fix $(\mathbf{Z}_t,t)$ and abbreviate
\[
    \widehat{\mathbf{V}}_{\mathcal{D}}
    :=
    \widehat{\mathbf{v}}_{\mathcal{D}}^{X}(\mathbf{Z}_t,t),
    \qquad
    \mathbf{U}:=\mathbf{U}_X(t),
\]
and write
\[
    \overline{\mathbf{V}}
    :=
    \mathbb{E}_{\mathcal{D}}
    [\widehat{\mathbf{V}}_{\mathcal{D}}],
    \qquad
    \mathbf{m}
    :=
    \mathbb{E}[\mathbf{U}].
\]
All expectations and covariances below are conditional on
$(\mathbf{Z}_t,t)$. Then
\begin{alignat}{2}
    &
    \mathbb{E}
    \left[
        \|\widehat{\mathbf{V}}_{\mathcal{D}}-\mathbf{U}\|_2^2
    \right]
    &&
    \nonumber\\[5pt]
    &=
    \mathbb{E}
    \left[
        \|(\widehat{\mathbf{V}}_{\mathcal{D}}-\mathbf{m})
        +(\mathbf{m}-\mathbf{U})\|_2^2
    \right]
    &&
    \nonumber\\[5pt]
    &=
    \mathbb{E}
    \left[
        \|\widehat{\mathbf{V}}_{\mathcal{D}}-\mathbf{m}\|_2^2
    \right]
    +
    \mathbb{E}
    \left[
        \|\mathbf{U}-\mathbf{m}\|_2^2
    \right]
    &&
    \quad\text{\small$//\;
        \mathbb{E}[\mathbf{U}-\mathbf{m}\mid\mathcal{D}]
        =\mathbf{0}$}
    \nonumber\\[5pt]
    &=
    \|\overline{\mathbf{V}}-\mathbf{m}\|_2^2
    +
    \mathbb{E}
    \left[
        \|\widehat{\mathbf{V}}_{\mathcal{D}}
        -\overline{\mathbf{V}}\|_2^2
    \right]
    +
    \mathbb{E}
    \left[
        \|\mathbf{U}-\mathbf{m}\|_2^2
    \right]
    &&
    \quad\text{\small$//\;
        \mathbb{E}_{\mathcal{D}}
        [\widehat{\mathbf{V}}_{\mathcal{D}}
        -\overline{\mathbf{V}}]
        =\mathbf{0}$}
    \nonumber\\[5pt]
    &=
    \|\overline{\mathbf{V}}-\mathbf{m}\|_2^2
    +
    \operatorname{Tr}
    \operatorname{Cov}_{\mathcal{D}}
    (\widehat{\mathbf{V}}_{\mathcal{D}})
    +
    \operatorname{Tr}
    \operatorname{Cov}(\mathbf{U}).
    &&
    \quad\text{\small$//\;
        \mathbb{E}
        \|\mathbf{Y}-\mathbb{E}\mathbf{Y}\|_2^2
        =
        \operatorname{Tr}\operatorname{Cov}(\mathbf{Y})$}
    \label{eq:app_bias_variance}
\end{alignat}

The first two terms are nonnegative and vanish when
$\widehat{\mathbf{V}}_{\mathcal{D}}=\mathbf{m}$ almost surely.
Hence, among all square-integrable predictors of $(\mathbf{Z}_t,t)$,
the conditional risk is minimized by
\[
    \mathbf{v}_{X}^{\star}(\mathbf{Z}_t,t)
    =
    \mathbf{m}_{Z}(\mathbf{Z}_t,t)
    =
    \mathbb{E}
    \left[
        \mathbf{U}_X(t)\mid\mathbf{Z}_t,t
    \right],
\]
with minimum
\[
    \operatorname{Tr}
    \operatorname{Cov}
    \left(
        \mathbf{U}_X(t)\mid\mathbf{Z}_t,t
    \right).
\]
Averaging over $\mathbf{Z}_t$ at fixed $t$ gives
Eq.~(\ref{eq:bayes_velocity_risk}).
\hfill$\square$
\\
\begin{figure}[t]
    \centering
    \includegraphics[width=\linewidth]{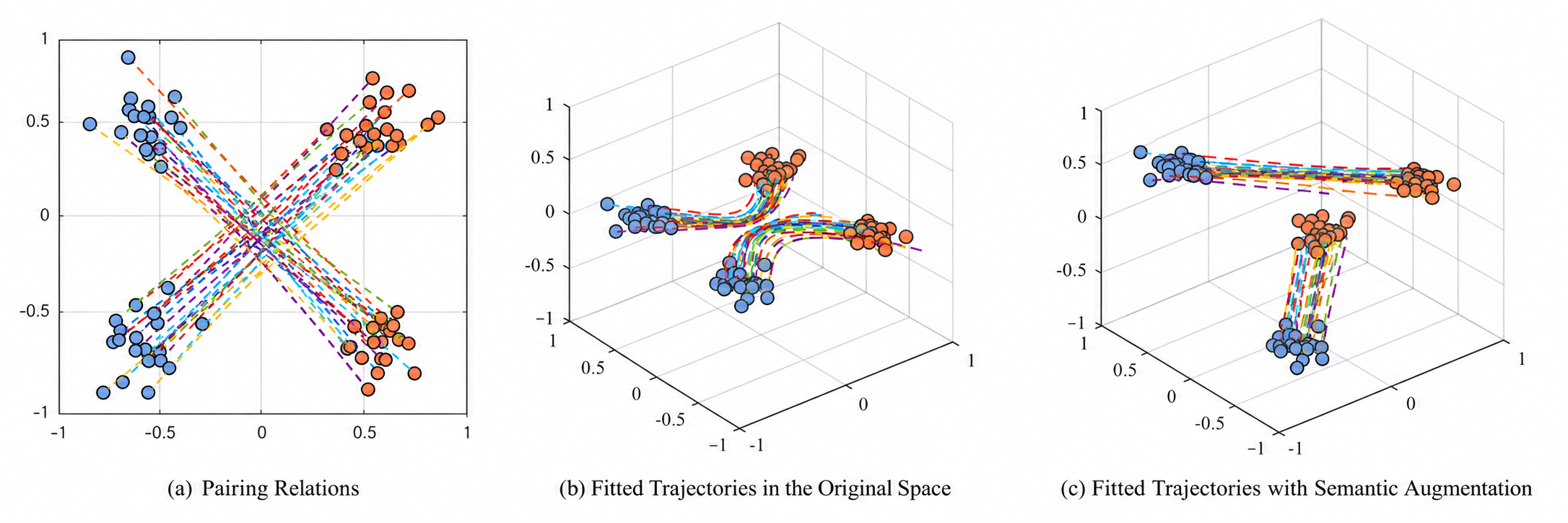}
    \caption{\textbf{Geometric interpretation of semantic disambiguation through state augmentation.}
(a) In the original image space, different source–target pairings can intersect at the same intermediate state, producing ambiguous velocity targets.
(b) After augmenting the state with an additional semantic dimension, the paired trajectories are lifted into a higher-dimensional space and become separable.
(c) Consequently, the fitted trajectories in the augmented space no longer suffer from crossing-induced ambiguity, leading to a simpler and more learnable velocity field}
    \label{fig:velocity_ambiguity}
\end{figure}
\noindent
\textbf{Theorem 2 (Semantic augmentation reduces velocity ambiguity).}
\textit{
Let $\mathbf{Z}_{t}=[\mathbf{X}_{t};\mathbf{C}_{t}]$, and define
}
\[
    \mathcal{V}_{X}(t)
    :=
    \mathbb{E}
    \left[
        \operatorname{Tr}
        \operatorname{Cov}
        \left(
            \mathbf{U}_{X}(t)\mid\mathbf{X}_{t},t
        \right)
    \right],
    \qquad
    \mathcal{V}_{Z}(t)
    :=
    \mathbb{E}
    \left[
        \operatorname{Tr}
        \operatorname{Cov}
        \left(
            \mathbf{U}_{X}(t)\mid\mathbf{Z}_{t},t
        \right)
    \right].
\]
\textit{
Then the reduction in the minimum achievable image-velocity
regression risk is
}
\begin{align}
    \Delta\mathcal{L}_{\mathrm{image}}^{\star}(t)
    &:=
    \mathcal{V}_{X}(t)-\mathcal{V}_{Z}(t)=
    \mathbb{E}
    \left[
        \left\|
            \mathbb{E}
            [\mathbf{U}_{X}(t)\mid\mathbf{Z}_{t},t]
            -
            \mathbb{E}
            [\mathbf{U}_{X}(t)\mid\mathbf{X}_{t},t]
        \right\|_{2}^{2}
    \right]
    \geq 0.
    \label{eq:app_semantic_reduction}
\end{align}

\medskip
\noindent
\textit{Proof.}
Fix $t$ and define
\[
    \mathbf{m}_{X}
    :=
    \mathbb{E}[\mathbf{U}\mid\mathbf{X}_{t},t],
    \qquad
    \mathbf{m}_{Z}
    :=
    \mathbb{E}[\mathbf{U}\mid\mathbf{Z}_{t},t].
\]
For any square-integrable vector $\mathbf{Y}$, denote
\[
    \mathrm{D}(\mathbf{Y})
    :=
    \operatorname{Tr}\operatorname{Cov}(\mathbf{Y}),
    \qquad
    \mathrm{D}(\mathbf{Y}\mid\mathbf{A})
    :=
    \operatorname{Tr}\operatorname{Cov}
    (\mathbf{Y}\mid\mathbf{A}).
\]
Since $\mathbf{Z}_{t}$ contains $\mathbf{X}_{t}$, we have
$\mathbb{E}[\mathbf{m}_{Z}\mid\mathbf{X}_{t},t]
=\mathbf{m}_{X}$.
Therefore,
\begin{alignat}{2}
    &
    \mathcal{V}_{X}(t)-\mathcal{V}_{Z}(t)
    &&
    \nonumber\\[4pt]
    &=
    \mathbb{E}
    [\mathrm{D}(\mathbf{U}\mid\mathbf{X}_{t},t)]
    -
    \mathbb{E}
    [\mathrm{D}(\mathbf{U}\mid\mathbf{Z}_{t},t)]
    &&
    \nonumber\\[4pt]
    &=
    \mathrm{D}(\mathbf{m}_{Z})
    -
    \mathrm{D}(\mathbf{m}_{X})
    &&
    \quad\text{\footnotesize$//\;
    \mathrm{D}(\mathbf{Y})
    =
    \mathbb{E}[\mathrm{D}(\mathbf{Y}\mid\mathbf{A})]
    +
    \mathrm{D}(\mathbb{E}[\mathbf{Y}\mid\mathbf{A}])$}
    \nonumber\\[4pt]
    &=
    \mathbb{E}
    [\mathrm{D}(\mathbf{m}_{Z}\mid\mathbf{X}_{t},t)]
    &&
    \quad\text{\footnotesize$//\;
    \mathbb{E}[\mathbf{m}_{Z}\mid\mathbf{X}_{t},t]
    =\mathbf{m}_{X}$}
    \nonumber\\[4pt]
    &=
    \mathbb{E}
    \left[
        \|\mathbf{m}_{Z}-\mathbf{m}_{X}\|_{2}^{2}
    \right]
    &&
    \quad\text{\footnotesize$//\;
    \mathbb{E}\|\mathbf{Y}-\mathbb{E}[\mathbf{Y}\mid\mathbf{A}]\|_2^2
    =
    \mathbb{E}[\mathrm{D}(\mathbf{Y}\mid\mathbf{A})]$}
    \nonumber\\[4pt]
    &=
    \mathbb{E}
    \left[
        \left\|
            \mathbb{E}
            [\mathbf{U}_{X}(t)\mid\mathbf{Z}_{t},t]
            -
            \mathbb{E}
            [\mathbf{U}_{X}(t)\mid\mathbf{X}_{t},t]
        \right\|_{2}^{2}
    \right]
    \geq 0.
    &&
\end{alignat}
Thus,
$\mathcal{V}_{Z}(t)\leq\mathcal{V}_{X}(t)$, with equality if and only if
$\mathbf{m}_{Z}=\mathbf{m}_{X}$ almost surely.
Equivalently, the reduction is strict precisely when
$\mathbb{P}(\mathbf{m}_{Z}\neq\mathbf{m}_{X})>0$.
\hfill$\square$

\medskip
\noindent
Theorem~2 further yields two special cases.

\medskip
\noindent
\textbf{Deterministic semantic coordinates.}
If $\mathbf{C}_{t}=g_{t}(\mathbf{X}_{t})$ almost surely for a
measurable function $g_t$, then
\[
    \mathbf{m}_{Z}
    =
    \mathbb{E}
    [\mathbf{U}\mid\mathbf{X}_{t},g_t(\mathbf{X}_{t}),t]
    =
    \mathbb{E}
    [\mathbf{U}\mid\mathbf{X}_{t},t]
    =
    \mathbf{m}_{X}
    \qquad\text{a.s.}
\]
Hence,
\[
    \mathcal{V}_{Z}(t)=\mathcal{V}_{X}(t).
\]
Thus, semantics that are fully determined by the current image state
cannot reduce the irreducible velocity ambiguity.

\medskip
\noindent
\textbf{Complete velocity disambiguation.}
At the opposite extreme,
\begin{alignat}{2}
    \mathcal{V}_{Z}(t)=0
    &\Longleftrightarrow
    \mathbb{E}
    \left[
        \|\mathbf{U}-\mathbf{m}_{Z}\|_{2}^{2}
    \right]
    =0
    &&
    \quad\text{\footnotesize$//\;
    \mathcal{V}_{Z}(t)
    =
    \mathbb{E}\|\mathbf{U}-\mathbf{m}_{Z}\|_2^2$}
    \nonumber\\[4pt]
    &\Longleftrightarrow
    \mathbf{U}=\mathbf{m}_{Z}
    \qquad\text{a.s.}
    &&
    \nonumber\\[4pt]
    &\Longleftrightarrow
    \exists\,g_t\ \text{measurable}:
    \mathbf{U}=g_t(\mathbf{Z}_{t})
    \qquad\text{a.s.}
    &&
    \quad\text{\footnotesize$//\;\text{Doob--Dynkin lemma}$}
\end{alignat}
Hence, $\mathcal{V}_{Z}(t)=0$ exactly when the augmented state fully
determines the image velocity.

The same augmented-matrix formulation also covers standard class-conditional generation. Let \(\mathbf Y\) denote the representation of a class label, and define the augmented endpoints as
\[
\widetilde{\mathbf Z}_0
=
\begin{bmatrix}
\mathbf X_0\\
\mathbf Y\\
0
\end{bmatrix},
\qquad
\widetilde{\mathbf Z}_1
=
\begin{bmatrix}
\mathbf X_1\\
\mathbf Y\\
1
\end{bmatrix}.
\]
Using the block-diagonal interpolation operator
\[
\widetilde{\boldsymbol{\Lambda}}(t)
=
\begin{bmatrix}
\alpha(t)\mathbf I_X & \mathbf 0 & \mathbf 0\\
\mathbf 0 & \gamma(t)\mathbf I_Y & \mathbf 0\\
\mathbf 0^{\mathsf T} & \mathbf 0^{\mathsf T} & t
\end{bmatrix},
\]
the augmented path is written as
\[
\widetilde{\mathbf Z}_t
=
\bigl(\mathbf I-\widetilde{\boldsymbol{\Lambda}}(t)\bigr)
\widetilde{\mathbf Z}_0
+
\widetilde{\boldsymbol{\Lambda}}(t)
\widetilde{\mathbf Z}_1
=
\begin{bmatrix}
(1-\alpha(t))\mathbf X_0+\alpha(t)\mathbf X_1\\
(1-\gamma(t))\mathbf Y+\gamma(t)\mathbf Y\\
(1-t)\cdot 0+t\cdot  1
\end{bmatrix}
=
\begin{bmatrix}
\mathbf X_t\\
\mathbf Y\\
t
\end{bmatrix}.
\]
Differentiating this path gives the corresponding augmented ordinary differential equation,

\[
\frac{\mathrm d\widetilde{\mathbf Z}_t}{\mathrm dt}
=
\dot{\widetilde{\boldsymbol{\Lambda}}}(t)
\bigl(
\widetilde{\mathbf Z}_1-\widetilde{\mathbf Z}_0
\bigr)
=
\begin{bmatrix}
\dot{\alpha}(t)(\mathbf X_1-\mathbf X_0)\\
\dot{\gamma}(t)(\mathbf Y-\mathbf Y)\\
1
\end{bmatrix}
=
\begin{bmatrix}
\mathbf U_X(t)\\
\mathbf 0\\
1
\end{bmatrix}.
\]

Thus, the class label enters as a fixed coordinate of the augmented state, while the time coordinate evolves with unit velocity. Standard class-conditional generation can therefore be described within the same augmented-matrix framework. Therefore, the performance gains from conditional generation can also be explained by the reduction in conditional variance.
\\

\subsection{VARIANCE ANALYSIS OF JSFLOW DESIGN}
\label{app:informative_expansion}
In this section, we analyze how the design choices in JsFlow affect velocity variance.
\subsubsection{Multi-view semantic augmentation.}
We first analyze multi-view semantic augmentation. The following corollary shows that successively incorporating complementary semantic representations monotonically reduces the conditional variance of the target image velocity.

\noindent
\textbf{Corollary 1 (Monotonic reduction with complementary semantics).}
\textit{
Let
}
\begin{equation}
    \mathbf{Z}_{t}^{(k)}
    =
    \left[
        \mathbf{X}_{t}^{\top},
        \mathbf{C}_{t}^{(1)\top},
        \ldots,
        \mathbf{C}_{t}^{(k)\top}
    \right]^{\top}.
\end{equation}
\textit{
Then
}
\begin{equation}
    \mathcal{V}_{X}(t)
    \geq
    \mathcal{V}_{Z^{(1)}}(t)
    \geq
    \mathcal{V}_{Z^{(2)}}(t)
    \geq
    \cdots
    \geq
    \mathcal{V}_{Z^{(K)}}(t)
    \geq 0.
\end{equation}

\medskip
\noindent
\textit{Proof.}
Let
\[
    \mathbf{Z}_{t}^{(0)}
    :=
    \mathbf{X}_{t},
    \qquad
    \mathbf{m}_{k}
    :=
    \mathbb{E}
    \left[
        \mathbf{U}
        \mid
        \mathbf{Z}_{t}^{(k)},t
    \right],
    \qquad
    k=0,\ldots,K.
\]
Since $\mathbf{Z}_{t}^{(k)}$ is obtained by augmenting
$\mathbf{Z}_{t}^{(k-1)}$ with $\mathbf{C}_{t}^{(k)}$,
Theorem~2 gives
\begin{align}
    \mathcal{V}_{Z^{(k-1)}}(t)
    -
    \mathcal{V}_{Z^{(k)}}(t)
    &=
    \mathbb{E}
    \left[
        \left\|
            \mathbf{m}_{k}
            -
            \mathbf{m}_{k-1}
        \right\|_{2}^{2}
    \right]
    \geq 0,
    \qquad
    k=1,\ldots,K.
\end{align}
With
$\mathcal{V}_{Z^{(0)}}(t)=\mathcal{V}_{X}(t)$,
repeated application yields
\begin{equation}
    \mathcal{V}_{X}(t)
    \geq
    \mathcal{V}_{Z^{(1)}}(t)
    \geq
    \mathcal{V}_{Z^{(2)}}(t)
    \geq
    \cdots
    \geq
    \mathcal{V}_{Z^{(K)}}(t)
    \geq 0.
\end{equation}
Moreover, the $k$-th reduction is strict if and only if
\[
    \mathbb{P}
    \left(
        \mathbf{m}_{k}
        \neq
        \mathbf{m}_{k-1}
    \right)
    >0.
\]
Thus, an additional semantic coordinate strictly reduces velocity
ambiguity exactly when it provides velocity-relevant information
beyond the preceding augmented state.
\hfill$\square$

\subsubsection{Semantic-first asynchronous transport.}

We next examine how the semantic transport schedule affects velocity
ambiguity. The following proposition shows that revealing the semantic
endpoint earlier reduces uncertainty in the image velocity.

\medskip
\noindent
\textbf{Proposition 1 (Semantic-first transport reduces velocity ambiguity).}
\textit{
Consider
}
\begin{equation}
    \mathbf{X}_t
    =
    (1-\alpha(t))\mathbf{X}_0+\alpha(t)\mathbf{X}_1,
    \qquad
    \mathbf{C}_t^{(j)}
    =
    (1-\beta_j(t))\mathbf{C}_0^{(j)}
    +
    \beta_j(t)\mathbf{C}_1,
    \quad j\in\{1,2\},
\end{equation}
\textit{
where the Gaussian sources are mutually independent and independent of
$(\mathbf{X}_1,\mathbf{C}_1)$. If
$\quad0\leq\beta_1(t)\leq\beta_2(t)\leq1$, then
}
\begin{equation}
    \mathcal{V}_{\beta_2}(t)
    \leq
    \mathcal{V}_{\beta_1}(t),
\end{equation}
\textit{
where
}
\begin{equation}
    \mathcal{V}_{\beta_j}(t)
    :=
    \mathbb{E}
    \left[
        \operatorname{Tr}
        \operatorname{Cov}
        \left(
            \mathbf{U}_X(t)
            \mid
            \mathbf{X}_t,\mathbf{C}_t^{(j)},t
        \right)
    \right].
\end{equation}

\medskip
\noindent
\textit{Proof.}
For $\alpha(t)<1$, the image velocity can be written as
\begin{equation}
    \mathbf{U}_X(t)
    =
    \frac{\dot{\alpha}(t)}{1-\alpha(t)}
    \bigl(\mathbf{X}_1-\mathbf{X}_t\bigr).
\end{equation}
Therefore,
\begin{equation}
    \mathcal{V}_{\beta_j}(t)
    =
    \left(
        \frac{\dot{\alpha}(t)}{1-\alpha(t)}
    \right)^2
    \mathbb{E}
    \left[
        \operatorname{Tr}
        \operatorname{Cov}
        \left(
            \mathbf{X}_1
            \mid
            \mathbf{X}_t,\mathbf{C}_t^{(j)},t
        \right)
    \right].
    \label{eq:velocity_endpoint_variance}
\end{equation}
Thus, image-velocity ambiguity is proportional to the remaining uncertainty
of the image endpoint.

Fix $t$ and write $b_j=\beta_j(t)$. For $b_2>0$, define
\begin{equation}
    \widetilde{\mathbf{C}}_t^{(1)}
    =
    \frac{b_1}{b_2}\mathbf{C}_t^{(2)}
    +
    \left[
        (1-b_1)^2
        -
        \frac{b_1^2}{b_2^2}(1-b_2)^2
    \right]^{1/2}
    \boldsymbol{\epsilon},
    \label{eq:degraded_semantic_state}
\end{equation}
where $\boldsymbol{\epsilon}\sim\mathcal{N}(\mathbf{0},\mathbf{I})$ is
independent of all other variables. Since $b_1\leq b_2$, the variance of the
added noise is nonnegative. By construction,
$\widetilde{\mathbf{C}}_t^{(1)}$ has the same distribution as
$\mathbf{C}_t^{(1)}$. Hence, the semantic state under $\beta_1$ is
statistically equivalent to a noisy version of the semantic state under
$\beta_2$.

The conditional variance decomposition therefore gives
\begin{equation}
    \mathbb{E}
    \left[
        \operatorname{Tr}
        \operatorname{Cov}
        \left(
            \mathbf{X}_1
            \mid
            \mathbf{X}_t,\mathbf{C}_t^{(2)},t
        \right)
    \right]
    \leq
    \mathbb{E}
    \left[
        \operatorname{Tr}
        \operatorname{Cov}
        \left(
            \mathbf{X}_1
            \mid
            \mathbf{X}_t,\mathbf{C}_t^{(1)},t
        \right)
    \right].
\end{equation}
Combining this inequality with
Eq.~(\ref{eq:velocity_endpoint_variance}) proves the result. The inequality is
strict when the additional semantic information revealed by $\beta_2(t)$
improves the prediction of $\mathbf{X}_1$.
\hfill$\square$

\subsection{Further Analysis}
\label{app:further_analysis}
\subsubsection{From Velocity Ambiguity to Gradient Variance}

The preceding results characterize the irreducible ambiguity of the image
velocity. We next show how this ambiguity propagates to stochastic gradients
during training.

\medskip
\noindent
\textbf{Proposition 2 (Velocity ambiguity induces gradient variance).}
\textit{
Consider the per-sample image-velocity objective
}
\begin{equation}
    \ell_{\theta}
    =
    \frac{1}{2}
    \left\|
        \mathbf{v}_{\theta}^{X}(\mathbf{Z}_t,t)
        -
        \mathbf{U}_X(t)
    \right\|_2^2,
    \label{eq:per_sample_image_loss}
\end{equation}
\textit{
and let
}
\begin{equation}
    \mathbf{J}_{\theta}(\mathbf{Z}_t,t)
    :=
    \frac{
        \partial\mathbf{v}_{\theta}^{X}(\mathbf{Z}_t,t)
    }{
        \partial\theta
    }
    \in\mathbb{R}^{d_x\times p}.
\end{equation}
\textit{
Then the target-induced conditional gradient covariance is
}
\begin{equation}
    \operatorname{Cov}
    \left(
        \nabla_{\theta}\ell_{\theta}
        \mid
        \mathbf{Z}_t,t
    \right)
    =
    \mathbf{J}_{\theta}^{\top}
    \boldsymbol{\Sigma}_{Z}
    \mathbf{J}_{\theta},
    \qquad
    \boldsymbol{\Sigma}_{Z}
    :=
    \operatorname{Cov}
    \left(
        \mathbf{U}_X(t)
        \mid
        \mathbf{Z}_t,t
    \right).
    \label{eq:target_gradient_covariance}
\end{equation}
\textit{
Consequently,
}
\begin{equation}
    \operatorname{Tr}
    \operatorname{Cov}
    \left(
        \nabla_{\theta}\ell_{\theta}
        \mid
        \mathbf{Z}_t,t
    \right)
    \leq
    \left\|
        \mathbf{J}_{\theta}
    \right\|_{\mathrm{op}}^2
    \operatorname{Tr}\boldsymbol{\Sigma}_{Z}.
    \label{eq:gradient_variance_bound}
\end{equation}

\medskip
\noindent
\textit{Proof.}
Conditioned on $(\mathbf{Z}_t,t)$, both
$\mathbf{v}_{\theta}^{X}(\mathbf{Z}_t,t)$ and
$\mathbf{J}_{\theta}(\mathbf{Z}_t,t)$ are deterministic. Writing
\[
    \mathbf{m}_{Z}
    :=
    \mathbb{E}
    \left[
        \mathbf{U}_X(t)
        \mid
        \mathbf{Z}_t,t
    \right],
\]
the centered per-sample gradient is
\begin{equation}
    \nabla_{\theta}\ell_{\theta}
    -
    \mathbb{E}
    \left[
        \nabla_{\theta}\ell_{\theta}
        \mid
        \mathbf{Z}_t,t
    \right]
    =
    -\mathbf{J}_{\theta}^{\top}
    \left(
        \mathbf{U}_X(t)-\mathbf{m}_{Z}
    \right).
\end{equation}
Taking the conditional covariance gives
Eq.~(\ref{eq:target_gradient_covariance}). Moreover,
\begin{align}
    \operatorname{Tr}
    \left(
        \mathbf{J}_{\theta}^{\top}
        \boldsymbol{\Sigma}_{Z}
        \mathbf{J}_{\theta}
    \right)
    &=
    \operatorname{Tr}
    \left(
        \boldsymbol{\Sigma}_{Z}
        \mathbf{J}_{\theta}
        \mathbf{J}_{\theta}^{\top}
    \right)
    \leq
    \left\|
        \mathbf{J}_{\theta}
    \right\|_{\mathrm{op}}^2
    \operatorname{Tr}\boldsymbol{\Sigma}_{Z},
\end{align}
which proves Eq.~(\ref{eq:gradient_variance_bound}).
\hfill$\square$

If
$\|\mathbf{J}_{\theta}(\mathbf{Z}_t,t)\|_{\mathrm{op}}\leq L$
almost surely, averaging Eq.~(\ref{eq:gradient_variance_bound}) over
$\mathbf{Z}_t$ gives
\begin{equation}
    \mathbb{E}
    \left[
        \operatorname{Tr}
        \operatorname{Cov}
        \left(
            \nabla_{\theta}\ell_{\theta}
            \mid
            \mathbf{Z}_t,t
        \right)
    \right]
    \leq
    L^2\mathcal{V}_{Z}(t).
    \label{eq:expected_gradient_variance_bound}
\end{equation}
Thus, the reduction in $\mathcal{V}_{Z}(t)$ established by Theorem~2 also
reduces an upper bound on the target-induced gradient variance, provided that
the Jacobian amplification remains comparable.

This connection can also be expressed in terms of gradient disagreement.
Let $\mathbf{U}_X^{(1)}(t)$ and $\mathbf{U}_X^{(2)}(t)$ be conditionally
independent samples from
$p(\mathbf{U}_X(t)\mid\mathbf{Z}_t,t)$, and let
$\mathbf{g}_{\theta}^{(1)}$ and $\mathbf{g}_{\theta}^{(2)}$ be their
corresponding gradients at the same state. Then
\begin{equation}
    \mathbb{E}
    \left[
        \left\|
            \mathbf{g}_{\theta}^{(1)}
            -
            \mathbf{g}_{\theta}^{(2)}
        \right\|_2^2
        \mid
        \mathbf{Z}_t,t
    \right]
    =
    2\operatorname{Tr}
    \left(
        \mathbf{J}_{\theta}^{\top}
        \boldsymbol{\Sigma}_{Z}
        \mathbf{J}_{\theta}
    \right).
    \label{eq:pairwise_gradient_disagreement}
\end{equation}
Hence, velocity targets compatible with the same observed state can produce
conflicting gradients, while semantic augmentation reduces the target-side
ambiguity responsible for this disagreement.

These results characterize the target-induced component of gradient variance.
They do not imply an unconditional ordering of the complete SGD covariance
between different architectures, since state augmentation may also change the
network Jacobian, optimization trajectory, and minibatch statistics.
\label{app:gradient_variance}

The preceding covariance identity is local to each observed state. We now
average over the training distribution and show that velocity ambiguity enters
explicitly into a standard convergence bound for stochastic gradient descent.

Let
\begin{equation}
    \mathcal{L}(\theta)
    :=
    \mathbb{E}
    \left[
        \ell_{\theta}
    \right],
    \qquad
    \overline{\mathcal{V}}_{Z}
    :=
    \mathbb{E}_{t}
    \left[
        \mathcal{V}_{Z}(t)
    \right],
    \label{eq:population_loss_and_average_variance}
\end{equation}
and define the conditional mean gradient
\begin{equation}
    \overline{\mathbf{g}}_{\theta}(\mathbf{Z}_t,t)
    :=
    \mathbb{E}
    \left[
        \nabla_{\theta}\ell_{\theta}
        \mid
        \mathbf{Z}_t,t
    \right].
\end{equation}

\medskip
\noindent
\textbf{Theorem 3(Velocity variance controls the stochastic convergence term).}
\textit{
Assume that $\mathcal{L}$ is $L_{\mathcal L}$-smooth and bounded below by
$\mathcal{L}^{\star}$. Suppose that, along the optimization trajectory,
}
\begin{equation}
    \left\|
        \mathbf{J}_{\theta}(\mathbf{Z}_t,t)
    \right\|_{\mathrm{op}}
    \leq G,
    \label{eq:bounded_parameter_jacobian}
\end{equation}
\textit{
and that the gradient variation caused by sampling different observed states
is bounded as
}
\begin{equation}
    \mathbb{E}
    \left[
        \left\|
            \overline{\mathbf{g}}_{\theta}(\mathbf{Z}_t,t)
            -
            \nabla\mathcal{L}(\theta)
        \right\|_2^2
    \right]
    \leq
    \sigma_{\mathrm{state}}^2.
    \label{eq:state_gradient_variance}
\end{equation}
\textit{
Consider minibatch SGD with batch size $B$,
}
\begin{equation}
    \theta_{k+1}
    =
    \theta_k-\eta\mathbf{g}_k,
    \qquad
    \mathbb{E}
    \left[
        \mathbf{g}_k
        \mid
        \theta_k
    \right]
    =
    \nabla\mathcal{L}(\theta_k).
\end{equation}
\textit{
Then, for any constant step size
$\eta\leq1/L_{\mathcal L}$,
}
\begin{align}
    \frac{1}{T}
    \sum_{k=0}^{T-1}
    \mathbb{E}
    \left[
        \left\|
            \nabla\mathcal{L}(\theta_k)
        \right\|_2^2
    \right]
    &\leq
    \frac{
        2\bigl(
            \mathcal{L}(\theta_0)-\mathcal{L}^{\star}
        \bigr)
    }{
        \eta T
    }+
    \frac{
        L_{\mathcal L}\eta
    }{
        B
    }
    \left(
        \sigma_{\mathrm{state}}^2
        +
        G^2\overline{\mathcal{V}}_{Z}
    \right).
    \label{eq:sgd_convergence_velocity_variance}
\end{align}

\medskip
\noindent
\textit{Proof.}
For a single-sample gradient
$\mathbf{g}_{\theta}:=\nabla_{\theta}\ell_{\theta}$, write
\begin{align}
    \mathbf{g}_{\theta}
    -
    \nabla\mathcal{L}(\theta)
    &=
    \left(
        \mathbf{g}_{\theta}
        -
        \overline{\mathbf{g}}_{\theta}(\mathbf{Z}_t,t)
    \right)+
    \left(
        \overline{\mathbf{g}}_{\theta}(\mathbf{Z}_t,t)
        -
        \nabla\mathcal{L}(\theta)
    \right).
\end{align}
The first term has zero conditional mean given $(\mathbf{Z}_t,t)$, so the
cross term vanishes after taking expectation. Therefore,
\begin{align}
\mathbb{E}
\left[
    \left\|
        \mathbf{g}_{\theta}
        -
        \nabla\mathcal{L}(\theta)
    \right\|_2^2
\right]&=
\mathbb{E}
\left[
    \left\|
        \mathbf{g}_{\theta}
        -
        \overline{\mathbf{g}}_{\theta}(\mathbf{Z}_t,t)
    \right\|_2^2
\right]
+
\mathbb{E}
\left[
    \left\|
        \overline{\mathbf{g}}_{\theta}(\mathbf{Z}_t,t)
        -
        \nabla\mathcal{L}(\theta)
    \right\|_2^2
\right]
\nonumber\\
&\leq
G^2\overline{\mathcal{V}}_{Z}
+
\sigma_{\mathrm{state}}^2,
\label{eq:total_gradient_variance_from_velocity}
\end{align}
where the inequality follows from
Eqs.~(\ref{eq:expected_gradient_variance_bound}) and
(\ref{eq:state_gradient_variance}).

For a minibatch of $B$ independent samples,
Eq.~(\ref{eq:total_gradient_variance_from_velocity}) gives
\begin{equation}
    \mathbb{E}
    \left[
        \left\|
            \mathbf{g}_k
            -
            \nabla\mathcal{L}(\theta_k)
        \right\|_2^2
        \mid
        \theta_k
    \right]
    \leq
    \frac{
        \sigma_{\mathrm{state}}^2
        +
        G^2\overline{\mathcal{V}}_{Z}
    }{
        B
    }.
    \label{eq:minibatch_gradient_variance}
\end{equation}

By the $L_{\mathcal L}$-smoothness of $\mathcal{L}$,
\begin{align}
    \mathcal{L}(\theta_{k+1})
    &\leq
    \mathcal{L}(\theta_k)
    -
    \eta
    \left\langle
        \nabla\mathcal{L}(\theta_k),
        \mathbf{g}_k
    \right\rangle
    +
    \frac{
        L_{\mathcal L}\eta^2
    }{
        2
    }
    \left\|
        \mathbf{g}_k
    \right\|_2^2.
\end{align}
Taking conditional expectation and using the unbiasedness of
$\mathbf{g}_k$ together with
Eq.~(\ref{eq:minibatch_gradient_variance}) yields
\begin{align}
&
\mathbb{E}
\left[
    \mathcal{L}(\theta_{k+1})
    \mid
    \theta_k
\right]
\leq
\mathcal{L}(\theta_k)
-
\eta
\left(
    1-\frac{L_{\mathcal L}\eta}{2}
\right)
\left\|
    \nabla\mathcal{L}(\theta_k)
\right\|_2^2
+
\frac{
    L_{\mathcal L}\eta^2
}{
    2B
}
\left(
    \sigma_{\mathrm{state}}^2
    +
    G^2\overline{\mathcal{V}}_{Z}
\right).
\end{align}
Since $\eta\leq1/L_{\mathcal L}$,
\begin{align}
    \frac{\eta}{2}
    \mathbb{E}
    \left[
        \left\|
            \nabla\mathcal{L}(\theta_k)
        \right\|_2^2
    \right]
    &\leq
    \mathbb{E}
    \left[
        \mathcal{L}(\theta_k)
        -
        \mathcal{L}(\theta_{k+1})
    \right]
+
    \frac{
        L_{\mathcal L}\eta^2
    }{
        2B
    }
    \left(
        \sigma_{\mathrm{state}}^2
        +
        G^2\overline{\mathcal{V}}_{Z}
    \right).
\end{align}
Summing over $k=0,\ldots,T-1$ and using
$\mathcal{L}(\theta_T)\geq\mathcal{L}^{\star}$ proves
Eq.~(\ref{eq:sgd_convergence_velocity_variance}).
\hfill$\square$

Let
\begin{equation}
    \Delta_0
    :=
    \mathcal{L}(\theta_0)-\mathcal{L}^{\star},
    \qquad
    \sigma_Z^2
    :=
    \sigma_{\mathrm{state}}^2
    +
    G^2\overline{\mathcal{V}}_{Z}.
\end{equation}
Choosing
\begin{equation}
    \eta
    =
    \min
    \left\{
        \frac{1}{L_{\mathcal L}},
        \sqrt{
            \frac{
                2B\Delta_0
            }{
                L_{\mathcal L}\sigma_Z^2T
            }
        }
    \right\}
\end{equation}
gives
\begin{equation}
    \frac{1}{T}
    \sum_{k=0}^{T-1}
    \mathbb{E}
    \left[
        \left\|
            \nabla\mathcal{L}(\theta_k)
        \right\|_2^2
    \right]
    =
    \mathcal{O}
    \left(
        \frac{
            L_{\mathcal L}\Delta_0
        }{
            T
        }
        +
        \sqrt{
            \frac{
                L_{\mathcal L}\Delta_0
                \left(
                    \sigma_{\mathrm{state}}^2
                    +
                    G^2\overline{\mathcal{V}}_{Z}
                \right)
            }{
                BT
            }
        }
    \right).
    \label{eq:sgd_rate_velocity_variance}
\end{equation}
Hence, under comparable smoothness, Jacobian amplification, and state-sampling
variance, reducing $\overline{\mathcal{V}}_{Z}$ improves the stochastic term in
the SGD convergence bound.

\subsubsection{Geometric Characterization of Semantic Disambiguation}

The probabilistic conditions above also admit a local geometric
interpretation. Let
\begin{equation}
    \mathbf{A}
    :=
    \bigl(
        \mathbf{Z}_0,
        \mathbf{Z}_1,
        \boldsymbol{\xi}
    \bigr)
    \in\mathcal{A},
    \qquad
    \mathbf{Z}_i
    =
    \begin{bmatrix}
        \mathbf{X}_i\\
        \mathbf{C}_i
    \end{bmatrix},
    \quad i\in\{0,1\},
\end{equation}
collect the source and target endpoints together with any additional
randomness $\boldsymbol{\xi}$ required to determine a conditional trajectory.
When the trajectory is fully determined by its endpoints,
$\boldsymbol{\xi}$ can be omitted.

For a realization $\mathbf{a}\in\mathcal{A}$ and a fixed time $t$, define the
image-state, semantic-state, and image-velocity maps as
\begin{equation}
    F_t(\mathbf{a})
    :=
    \mathbf{X}_t(\mathbf{a}),
    \qquad
    H_t(\mathbf{a})
    :=
    \mathbf{C}_t(\mathbf{a}),
    \qquad
    W_t(\mathbf{a})
    :=
    \mathbf{U}_X(t;\mathbf{a}).
    \label{eq:trajectory_maps}
\end{equation}

\medskip
\noindent
\textbf{Image-invisible velocity ambiguity.}
An infinitesimal perturbation $\delta\mathbf{a}$ is invisible from the current
image state but relevant to its velocity if
\begin{equation}
    DF_t(\mathbf{a})\delta\mathbf{a}
    =
    \mathbf{0},
    \qquad
    DW_t(\mathbf{a})\delta\mathbf{a}
    \neq
    \mathbf{0}.
    \label{eq:velocity_ambiguous_direction}
\end{equation}
Such a direction represents locally indistinguishable image states that
require different image-velocity targets.

\medskip
\noindent
\textbf{Ambiguity-resolving semantic feature.}
The semantic coordinate resolves the ambiguous direction in
Eq.~(\ref{eq:velocity_ambiguous_direction}) when
\begin{equation}
    DH_t(\mathbf{a})\delta\mathbf{a}
    \neq
    \mathbf{0}.
    \label{eq:semantic_lifting_condition}
\end{equation}
Thus, an informative semantic feature must respond to velocity-relevant
variations that remain invisible from $\mathbf{X}_t$ alone.

\medskip
\noindent
\textbf{Locally velocity-sufficient semantic feature.}
All local velocity ambiguity is resolved when
\begin{equation}
    \ker\bigl(DF_t(\mathbf{a})\bigr)
    \cap
    \ker\bigl(DH_t(\mathbf{a})\bigr)
    \subseteq
    \ker\bigl(DW_t(\mathbf{a})\bigr).
    \label{eq:local_velocity_sufficiency}
\end{equation}
Under this condition, every perturbation that remains invisible after
observing both $\mathbf{X}_t$ and $\mathbf{C}_t$ also leaves the image velocity
unchanged. This is the local geometric counterpart of velocity sufficiency.

\medskip
\noindent
\textbf{Image-derived semantic feature.}
Suppose that the semantic-state map factors through the image-state map:
\begin{equation}
    H_t
    =
    h_t\circ F_t
    \label{eq:image_derived_semantic_map}
\end{equation}
for some differentiable function $h_t$. Equivalently, for every
$\mathbf{a}\in\mathcal{A}$,
\begin{equation}
    \mathbf{C}_t(\mathbf{a})
    =
    h_t\bigl(\mathbf{X}_t(\mathbf{a})\bigr).
\end{equation}
The chain rule gives
\begin{equation}
    DH_t(\mathbf{a})
    =
    Dh_t\bigl(F_t(\mathbf{a})\bigr)
    DF_t(\mathbf{a}).
\end{equation}
Consequently,
\begin{equation}
    DF_t(\mathbf{a})\delta\mathbf{a}
    =
    \mathbf{0}
    \quad\Longrightarrow\quad
    DH_t(\mathbf{a})\delta\mathbf{a}
    =
    \mathbf{0}.
    \label{eq:image_derived_zero_transverse_response}
\end{equation}
Therefore, a semantic feature computed only from the current image state cannot
separate source--target trajectories that produce exactly the same
$\mathbf{X}_t$. This recovers the probabilistic result that deterministic
features of $\mathbf{X}_t$ cannot reduce the irreducible velocity variance.

\medskip
\noindent
\textbf{Complementary semantic views.}
For semantic views
$H_t^{(1)},\ldots,H_t^{(k)}$, define the directions that remain invisible to
the image state and the first $k$ semantic views as
\begin{equation}
    \mathcal{K}_t^{(k)}(\mathbf{a})
    :=
    \ker\bigl(DF_t(\mathbf{a})\bigr)
    \cap
    \bigcap_{j=1}^{k}
    \ker\bigl(DH_t^{(j)}(\mathbf{a})\bigr).
    \label{eq:remaining_ambiguity_subspace}
\end{equation}
A new view $H_t^{(k+1)}$ is locally complementary if there exists
$\delta\mathbf{a}\in\mathcal{K}_t^{(k)}(\mathbf{a})$ such that
\begin{equation}
    DW_t(\mathbf{a})\delta\mathbf{a}
    \neq
    \mathbf{0},
    \qquad
    DH_t^{(k+1)}(\mathbf{a})\delta\mathbf{a}
    \neq
    \mathbf{0}.
    \label{eq:geometric_complementarity}
\end{equation}
In other words, the new view exposes a velocity-relevant direction that
remains invisible to the image state and all preceding semantic views.

A collection of $K$ semantic views completely resolves local velocity
ambiguity when
\begin{equation}
    \ker\bigl(DF_t(\mathbf{a})\bigr)
    \cap
    \bigcap_{k=1}^{K}
    \ker\bigl(DH_t^{(k)}(\mathbf{a})\bigr)
    \subseteq
    \ker\bigl(DW_t(\mathbf{a})\bigr).
    \label{eq:multi_view_local_sufficiency}
\end{equation}
This provides a local geometric interpretation of the probabilistic condition
that a semantic feature reduces velocity variance only when it reveals
additional velocity-relevant information.

\subsubsection{Fisher-Information Characterization of Velocity Variance}

Under the standard Gaussian source and linear interpolation, the irreducible
velocity variance admits an exact characterization in terms of Fisher
information. This characterization makes explicit how semantic conditioning
reduces velocity ambiguity.

\medskip
\noindent
\textbf{Fisher characterization.}
\textit{
Assume
}
\begin{equation}
    \mathbf{X}_0
    \sim
    \mathcal{N}(\mathbf{0},\mathbf{I}_d),
    \qquad
    \mathbf{X}_t
    =
    (1-t)\mathbf{X}_0+t\mathbf{X}_1,
    \qquad
    \mathbf{U}_X(t)
    =
    \mathbf{X}_1-\mathbf{X}_0,
\end{equation}
\textit{
where $\mathbf{X}_0$ is independent of
$(\mathbf{X}_1,\mathbf{C}_t)$. Assume further that the relevant marginal and
conditional densities are differentiable and have finite Fisher information.
Define
}
\begin{align}
    \mathcal{J}_{X}(t)
    &:=
    \mathbb{E}
    \left[
        \left\|
            \nabla_{\mathbf{x}}
            \log p_t(\mathbf{x})
            \big|_{\mathbf{x}=\mathbf{X}_t}
        \right\|_2^2
    \right],\quad    \mathcal{J}_{X\mid C}(t)
    :=
    \mathbb{E}
    \left[
        \left\|
            \nabla_{\mathbf{x}}
            \log p_t(\mathbf{x}\mid\mathbf{C}_t)
            \big|_{\mathbf{x}=\mathbf{X}_t}
        \right\|_2^2
    \right].
    \label{eq:fisher_information_definitions}
\end{align}
\textit{
Then, for $t\in(0,1)$,
}
\begin{equation}
    \mathcal{V}_{X}(t)
    =
    \frac{1}{t^2}
    \left[
        d-(1-t)^2\mathcal{J}_{X}(t)
    \right], \quad  \mathcal{V}_{Z}(t)
    =
    \frac{1}{t^2}
    \left[
        d-(1-t)^2\mathcal{J}_{X\mid C}(t)
    \right].
    \label{eq:fisher_velocity_baseline}
\end{equation}

\medskip
\noindent
\textit{Proof.}
The conditional score of the Gaussian perturbation satisfies
\begin{equation}
    \nabla_{\mathbf{x}}
    \log p_t(\mathbf{x}\mid\mathbf{C}_t)
    \big|_{\mathbf{x}=\mathbf{X}_t}
    =
    -
    \frac{1}{1-t}
    \mathbb{E}
    \left[
        \mathbf{X}_0
        \mid
        \mathbf{X}_t,\mathbf{C}_t,t
    \right].
    \label{eq:conditional_gaussian_score}
\end{equation}
Moreover, the linear path gives
\begin{equation}
    \mathbf{U}_X(t)
    =
    \frac{\mathbf{X}_t-\mathbf{X}_0}{t}.
\end{equation}
Hence,
\begin{align}
    \mathcal{V}_{Z}(t)
    &=
    \frac{1}{t^2}
    \mathbb{E}
    \left[
        \operatorname{Tr}
        \operatorname{Cov}
        \left(
            \mathbf{X}_0
            \mid
            \mathbf{X}_t,\mathbf{C}_t,t
        \right)
    \right]
    \nonumber\\
    &=
    \frac{1}{t^2}
    \left\{
        \mathbb{E}
        \left[
            \|\mathbf{X}_0\|_2^2
        \right]
        -
        \mathbb{E}
        \left[
            \left\|
                \mathbb{E}
                \left[
                    \mathbf{X}_0
                    \mid
                    \mathbf{X}_t,\mathbf{C}_t,t
                \right]
            \right\|_2^2
        \right]
    \right\}
    \nonumber\\
    &=
    \frac{1}{t^2}
    \left[
        d-(1-t)^2\mathcal{J}_{X\mid C}(t)
    \right],
\end{align}
where the last equality follows from
Eq.~(\ref{eq:conditional_gaussian_score}) and
$\mathbb{E}[\|\mathbf{X}_0\|_2^2]=d$. Removing $\mathbf{C}_t$ from the
conditioning gives Eq.~(\ref{eq:fisher_velocity_baseline}).
\hfill$\square$

Eq.~(\ref{eq:fisher_velocity_baseline}) gives the exact variance reduction
\begin{equation}
    \mathcal{V}_{X}(t)-\mathcal{V}_{Z}(t)
    =
    \frac{(1-t)^2}{t^2}
    \left[
        \mathcal{J}_{X\mid C}(t)
        -
        \mathcal{J}_{X}(t)
    \right].
    \label{eq:fisher_variance_reduction}
\end{equation}

The Fisher-information difference also admits a direct semantic
interpretation. By Bayes' rule,
\begin{equation}
    \nabla_{\mathbf{x}}
    \log p_t(\mathbf{x}\mid\mathbf{c})
    =
    \nabla_{\mathbf{x}}
    \log p_t(\mathbf{x})
    +
    \nabla_{\mathbf{x}}
    \log p_t(\mathbf{c}\mid\mathbf{x}).
\end{equation}
The cross term vanishes after taking expectation because
\begin{equation}
    \mathbb{E}
    \left[
        \nabla_{\mathbf{x}}
        \log p_t(\mathbf{C}_t\mid\mathbf{x})
        \mid
        \mathbf{X}_t=\mathbf{x}
    \right]
    =
    \mathbf{0}.
\end{equation}
Consequently,
\begin{equation}
    \mathcal{J}_{X\mid C}(t)-\mathcal{J}_{X}(t)
    =
    \mathbb{E}
    \left[
        \left\|
            \nabla_{\mathbf{x}}
            \log p_t(\mathbf{C}_t\mid\mathbf{x})
            \big|_{\mathbf{x}=\mathbf{X}_t}
        \right\|_2^2
    \right]
    \geq 0.
    \label{eq:conditional_fisher_gain}
\end{equation}
Combining Eqs.~(\ref{eq:fisher_variance_reduction}) and
(\ref{eq:conditional_fisher_gain}) yields
\begin{equation}
    \mathcal{V}_{X}(t)-\mathcal{V}_{Z}(t)
    =
    \frac{(1-t)^2}{t^2}
    \mathbb{E}
    \left[
        \left\|
            \nabla_{\mathbf{x}}
            \log p_t(\mathbf{C}_t\mid\mathbf{x})
            \big|_{\mathbf{x}=\mathbf{X}_t}
        \right\|_2^2
    \right]
    \geq 0.
    \label{eq:semantic_fisher_variance_gain}
\end{equation}

Equations~(\ref{eq:fisher_velocity_baseline})--%
(\ref{eq:semantic_fisher_variance_gain}) show that the velocity variance is
determined by three immediate quantities: the image dimension $d$, the
timestep-dependent scaling, and the Fisher information of the observed state.
For the image-only state, the relevant quantity is
$\mathcal{J}_{X}(t)$; after semantic augmentation, it becomes
$\mathcal{J}_{X\mid C}(t)$.

Therefore, the velocity variance is jointly determined by the source
distribution, the target data distribution, the source--target coupling, and
the interpolation path. In JsFlow, it is further affected by the semantic
representation and the semantic transport schedule, which determine how much
additional information $\mathbf{C}_t$ provides about the ambiguous image
velocity. This contribution is quantified by the conditional Fisher-information
gain
$\mathcal{J}_{X\mid C}(t)-\mathcal{J}_{X}(t)$.

%% file: sec/app/implementation.tex

\section{Implementation Details}
\label{app:implementation}

\subsection{Comparison with Related Methods}
\label{app:method_comparison}

\begin{figure*}[!htbp]
    \centering
    \includegraphics[width=\textwidth]{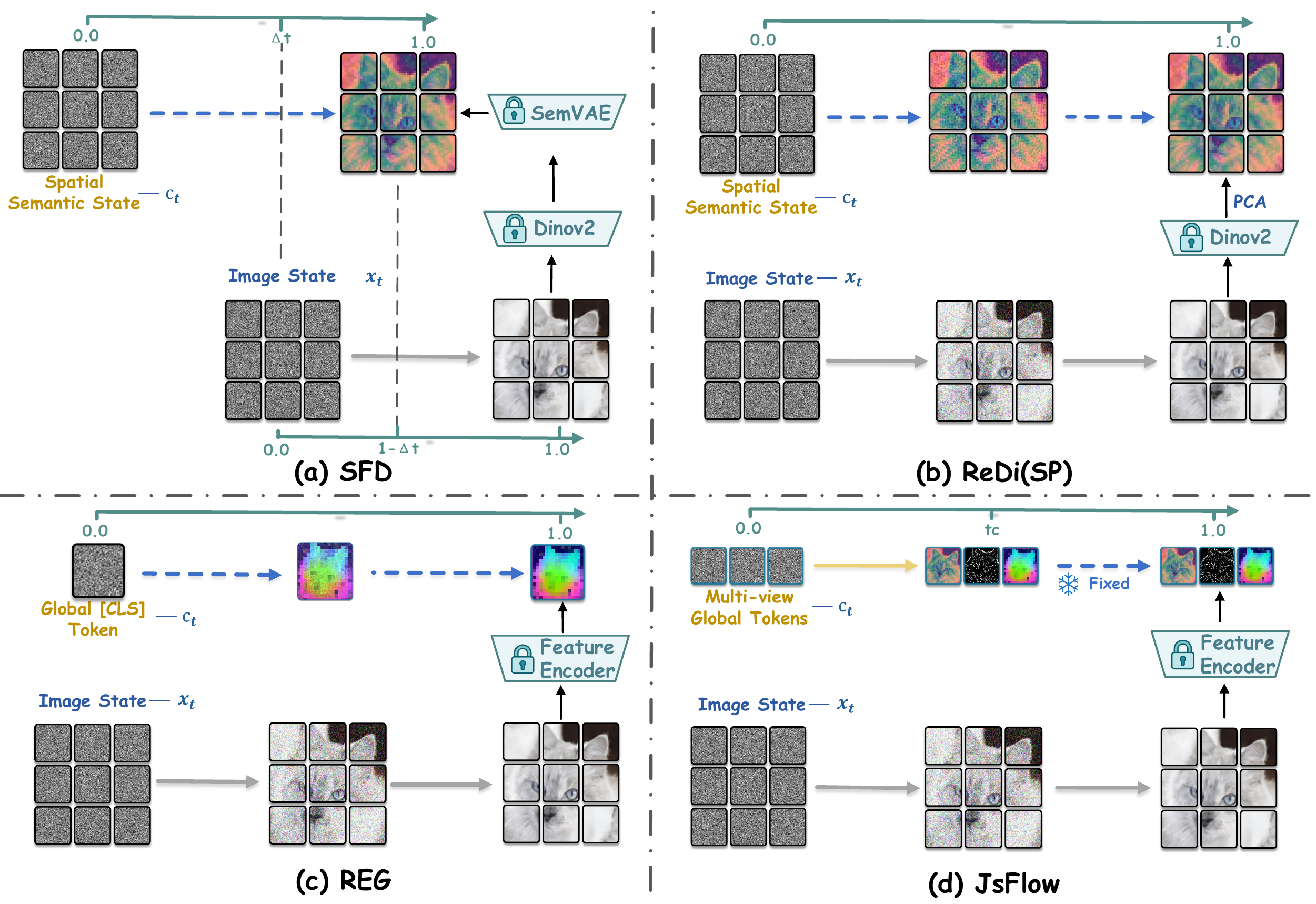}
    \caption{
        \textbf{Comparison of semantic-guided generation methods.}
        (a) SFD compresses DINOv2 patch features into spatial semantic latents
        using a separately pretrained SemVAE and adopts a three-stage schedule:
        semantic-only initialization, joint generation with a temporal offset
        $\Delta t$, and image-only refinement with fixed semantics.
        (b) ReDi jointly generates PCA-reduced DINOv2 patch features and
        image latents under a shared noise schedule.
        (c) REG uses a single global \texttt{[CLS]} token.
        (d) JsFlow jointly evolves image latents and multi-view global tokens,
        completing semantic generation at $t_c<1$ and holding the tokens fixed
        during the remaining image transport.
    }
    \label{fig:method_comparison}
\end{figure*}
\noindent\textbf{Semantic representations.}
As shown in Fig.~\ref{fig:method_comparison}, SFD~\citep{sfd}
compresses DINOv2 patch features with a separately trained SemVAE
and concatenates the resulting spatial semantic latents with image
latents along the channel dimension. ReDi~\citep{redi} uses PCA-reduced
DINOv2 patch features; its default implementation merges image and
feature tokens, while Fig.~\ref{fig:method_comparison}(b) depicts its
separate-token variant. REG~\citep{reg} adds a single global class
token to the image-token sequence. JsFlow instead adds three global
tokens from CLIP, DINOv1, and DINOv2, obtaining complementary semantic
views without a separately trained semantic autoencoder.

\noindent\textbf{Generation schedules.}
REG and ReDi evolve image and semantic states under a shared schedule.
Both SFD and JsFlow assign semantics a distinct schedule so that they
reach their targets before image generation finishes. SFD uses a fixed
temporal offset $\Delta t$, resulting in semantic-only initialization,
joint evolution, and image-only refinement. JsFlow instead evolves the
image throughout the trajectory: semantic tokens reach their targets
at $t_c<1$ and remain fixed during the remaining image transport,
without an initial semantic-only phase. In our early-checkpoint
comparison, SFD exhibits a lower IS than JsFlow. Its staggered evolution,
particularly the semantic-only phase, may limit sample diversity.


\subsection{JsFlow Design and Implementation}
\label{app:jsflow_details}

\begin{figure*}[t]
    \centering
    \includegraphics[width=\textwidth]{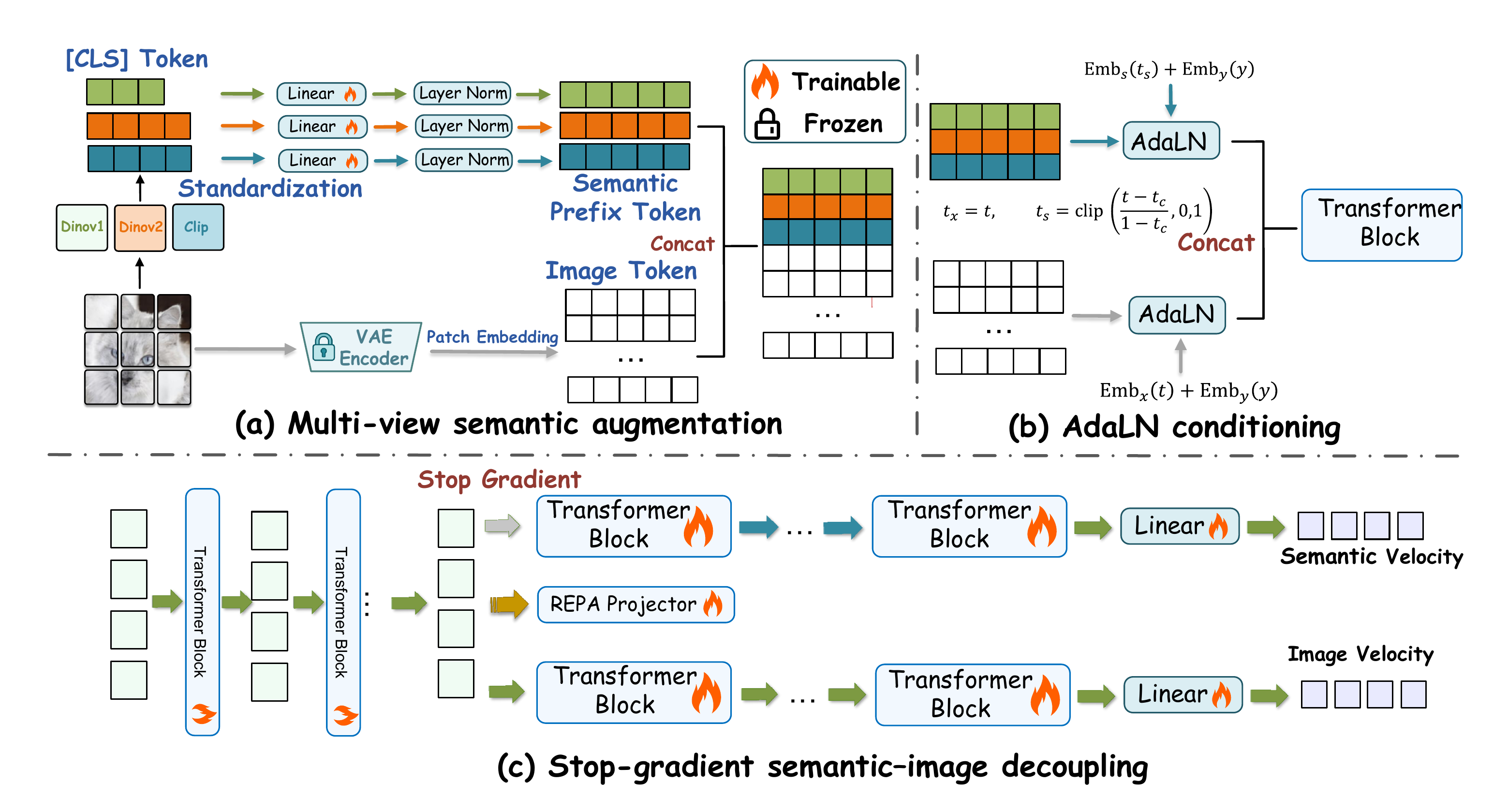}
    \caption{
        \textbf{Overview of the JsFlow design.}
        (a) Multi-view semantic augmentation using global class tokens
        from complementary frozen vision encoders.
        (b) Semantic-first asynchronous transport with group-wise AdaLN
        conditioning for semantic and image tokens.
        (c) Stop-gradient semantic--image decoupling in
        JsFlow$^\dagger$, where the semantic branch does not update the
        shared image backbone.
    }
    \label{fig:jsflow_design}
\end{figure*}

As illustrated in Fig.~\ref{fig:jsflow_design}, JsFlow combines
multi-view semantic augmentation with semantic-first asynchronous
transport. We further enhance JsFlow with gradient-decoupled semantic
prediction and denote this variant by JsFlow$^\dagger$.

\noindent\textbf{Multi-view semantic augmentation.}
We augment the image state with multiple complementary semantic
coordinates. Given an image $\mathbf{x}$, its global semantic
representations are extracted as
\begin{equation}
    \mathbf{c}^{(k)}_0
    =
    \operatorname{CLS}
    \left(
        \mathcal{E}_k(\mathcal{T}_k(\mathbf{x}))
    \right),
    \qquad
    k=1,\ldots,K,
\end{equation}
where $\mathcal{E}_k$ and $\mathcal{T}_k$ denote the $k$-th encoder and
its image preprocessing operation, respectively. We use $K=3$ frozen
encoders: CLIP ViT-B, DINOv1 ViT-B, and DINOv2 ViT-B
\citep{clip,dino,dinov2}. Their class-token dimensions are $512$, $768$,
and $768$, respectively. All semantic features are extracted offline.

Because features from different encoders have different coordinate
scales, each semantic coordinate is standardized using training-set
statistics:
\begin{equation}
    \overline{\mathbf{c}}^{(k)}_t
    =
    \frac{
        \mathbf{c}^{(k)}_t-\boldsymbol{\mu}_k
    }{
        \max(\boldsymbol{\sigma}_k,\epsilon_{\mathrm{sem}})
    },
    \qquad
    \epsilon_{\mathrm{sem}}=10^{-2}.
\end{equation}
The standardized features are mapped to the Transformer hidden
dimension through independent trainable Linear--LayerNorm projections:
\begin{equation}
    \mathbf{s}^{(k)}_t
    =
    \operatorname{LN}_k
    \left(
        \mathbf{W}_k\overline{\mathbf{c}}^{(k)}_t
        +\mathbf{b}_k
    \right).
\end{equation}
For LightningDiT-XL/1, the common hidden dimension is $H=1152$.

In parallel, the frozen VA-VAE encodes the image into a
$16\times16\times32$ latent tensor. With patch size one, patch embedding
produces $N=256$ image tokens. The semantic prefix and image tokens are
concatenated along the sequence dimension:
\begin{equation}
    \mathbf{Z}_t
    =
    \left[
        \mathbf{S}_t;
        \mathbf{X}_t
    \right]
    \in\mathbb{R}^{(K+N)\times H},
    \qquad
    \mathbf{S}_t
    =
    \left[
        \mathbf{s}^{(1)}_t;
        \ldots;
        \mathbf{s}^{(K)}_t
    \right].
    \label{eq:jsflow_joint_tokens}
\end{equation}
These semantic coordinates complement the image state with information
that is not already captured by the current image tokens.

\medskip
\noindent\textbf{Semantic-first asynchronous transport.}
We let semantic transport finish before image transport. Under the
reverse clock used by our implementation, where $t=1$ denotes noise and
$t=0$ denotes data, the image and semantic clocks are
\begin{equation}
    t_x=t,
    \qquad
    t_s
    =
    \operatorname{clip}
    \left(
        \frac{t-t_c}{1-t_c},
        0,1
    \right),
    \qquad
    t_c=0.3.
    \label{eq:jsflow_clocks}
\end{equation}
The implementation value $t_c=0.3$ corresponds to $t_c=0.7$ under the
generation-progress clock used in the main paper. The image and semantic
states follow
\begin{equation}
    \mathbf{x}_t
    =
    (1-t)\mathbf{x}_0+t\boldsymbol{\epsilon}_x,
    \qquad
    \mathbf{c}^{(k)}_t
    =
    (1-t_s)\mathbf{c}^{(k)}_0
    +
    t_s\boldsymbol{\epsilon}^{(k)}_c.
    \label{eq:jsflow_paths}
\end{equation}
Consequently, for $t\leq t_c$, the semantic coordinates have reached
their clean endpoints and their target velocities are zero. This makes
richer semantic information available throughout the remaining image
transport.

As shown in Fig.~\ref{fig:jsflow_design}(b), semantic and image tokens
receive separate AdaLN conditions:
\begin{equation}
    \mathbf{a}_s
    =
    \operatorname{Emb}_s(t_s)
    +
    \operatorname{Emb}_y(y),
    \qquad
    \mathbf{a}_x
    =
    \operatorname{Emb}_x(t)
    +
    \operatorname{Emb}_y(y).
    \label{eq:jsflow_adaln}
\end{equation}
The same AdaLN module maps these conditions to the shift, scale, and
gate parameters used in each Transformer block. Semantic prefix tokens
use $\mathbf{a}_s$, while image tokens use $\mathbf{a}_x$. Thus, the two
token groups follow their respective transport clocks while sharing the
attention and MLP backbone.

\begin{table*}[t]
\caption{
Architecture, JsFlow, optimization, and sampling configurations across
different backbone scales.
}
\label{tab:architecture}
\centering
\small
\setlength{\tabcolsep}{5pt}
\renewcommand{\arraystretch}{1.08}
\begin{tabular}{lcccc}
\toprule
\textbf{Backbone}
& \textbf{SiT-XL}
& \textbf{LightningDiT-B}
& \textbf{LightningDiT-L}
& \textbf{LightningDiT-XL} \\
\midrule

\multicolumn{5}{l}{\textbf{Architecture}} \\
\#Params
& 675M
& 130M
& 458M
& 675M \\
Latent tokenizer
& SD-VAE
& VA-VAE
& VA-VAE
& VA-VAE \\
Latent input
& $32\times32\times4$
& $16\times16\times32$
& $16\times16\times32$
& $16\times16\times32$ \\
Patch size
& 2
& 1
& 1
& 1 \\
Layers
& 28
& 12
& 24
& 28 \\
Hidden dimension
& 1152
& 768
& 1024
& 1152 \\
Number of attention heads
& 16
& 12
& 16
& 16 \\
\midrule

\multicolumn{5}{l}{\textbf{JsFlow settings}} \\
$t_c$
& 0.7
& 0.7
& 0.7
& 0.7 \\
REPA visual encoder
& DINOv2-B-reg
& DINOv2-B-reg
& DINOv2-B-reg
& DINOv2-B-reg \\
REPA weight $\lambda$
& 0.5
& 0.5
& 0.5
& 0.5\\
REPA alignment depth
& 2
& 2
& 2
& 2 \\
REPA similarity
& cosine
& cosine
& cosine
& cosine \\
\midrule

\multicolumn{5}{l}{\textbf{Optimization}} \\
Global batch size
& 256
& 256
& 256
& 256 \\
Optimizer
& AdamW
& AdamW
& AdamW
& AdamW \\
Weight decay
& 0
& 0
& 0
& 0 \\
AdamW $\beta_1$
& 0.9
& 0.9
& 0.9
& 0.9 \\
AdamW $\beta_2$ (80 epochs)
& 0.95
& 0.95
& 0.95
& 0.95 \\
AdamW $\beta_2$ (800 epochs)
& 0.999
& 0.999
& 0.999
& 0.999 \\
lr, epochs 1--40
& $2\times10^{-4}$
& $2\times10^{-4}$
& $2\times10^{-4}$
& $2\times10^{-4}$ \\
lr, epochs 41--80
& $2\times10^{-6}$
& $2\times10^{-6}$
& $2\times10^{-6}$
& $2\times10^{-6}$ \\
lr, epochs 1--400
& $1\times10^{-4}$
& $1\times10^{-4}$
& $1\times10^{-4}$
& $1\times10^{-4}$ \\
lr, epochs 401--800
& $2\times10^{-6}$
& $2\times10^{-6}$
& $2\times10^{-6}$
& $2\times10^{-6}$ \\
\midrule

\multicolumn{5}{l}{\textbf{Sampling}} \\
Sampling steps (before/after $t_c$)
& 175/75
& 175/75
& 175/75
& 175/75 \\
Image CFG scale $w_1$
& 3.0
& 3.0
& 3.0
& 3.0 \\
Semantic CFG scale $w_2$
& 1.25
& 1.25
& 1.25
& 1.25 \\
\bottomrule
\end{tabular}
\end{table*}

\medskip
\noindent\textbf{Gradient-decoupled semantic prediction.}
Standard JsFlow predicts image and semantic velocities with the shared
network. To prevent semantic supervision from directly interfering with
image optimization, JsFlow$^\dagger$ predicts semantic velocities
through a dedicated branch.

As shown in Fig.~\ref{fig:jsflow_design}(c), the semantic branch is
attached after the first $L_f=8$ Transformer blocks. Let
\begin{equation}
    \mathbf{H}_f
    =
    F_{1:L_f}(\mathbf{Z}_t)
\end{equation}
denote the intermediate joint feature. Before passing this feature to
the semantic branch, we apply a stop-gradient operation:
\begin{equation}
    \widehat{\mathbf{u}}_C
    =
    \operatorname{Head}_C
    \left(
        G_{1:L_s}
        \left(
            \operatorname{sg}(\mathbf{H}_f)
        \right)
    \right),
    \qquad
    L_s=4,
    \qquad
    \frac{
        \partial\operatorname{sg}(\mathbf{H}_f)
    }{
        \partial\mathbf{H}_f
    }
    =\mathbf{0}.
    \label{eq:jsflow_stop_gradient}
\end{equation}
The semantic tower and its prediction heads remain trainable, but the
semantic loss does not update the shared image backbone. Meanwhile, the
image branch continues through the remaining Transformer blocks to
predict the image velocity.

Both JsFlow and JsFlow$^\dagger$ use REPA to align intermediate image
features with frozen DINOv2 patch features extracted from clean images
\citep{repa}. Unlike the semantic branch, the REPA path is not detached,
so its supervision continues to optimize the shared backbone.

\noindent\textbf{Wavelet and Fourier features.}
For the auxiliary comparison in Table~\ref{tab:semantic_comparison}, we replace
the pretrained-encoder tokens with a single 128-dimensional deterministic
semantic endpoint extracted from the normalized VA-VAE latent
$x\in\mathbb{R}^{32\times16\times16}$. For Wavelet, we apply a two-level
orthonormal Haar transform to each latent channel and collect the mean and
centered log-RMS of the second-level low-frequency coefficients, together
with the log-RMS of the level-1 and level-2 detail coefficients. For Fourier,
we compute the spatial averages of
$\sin(2^n\pi x)$ and $\cos(2^n\pi x)$ for $n\in\{7,8\}$ in each channel.
Both constructions produce $32\times4=128$ features. We apply a
full-covariance whitening transform fitted on the training set and use the
whitened vector as the semantic endpoint in the same JsFlow$^{\dagger}$
transport and detached semantic branch. These features are extracted offline
and require no pretrained visual encoder.


\subsection{Training and Sampling Configurations}
\label{app:training_sampling}

\noindent\textbf{Training.}
We evaluate JsFlow with SiT-XL and three LightningDiT backbones
(B/L/XL). All models are trained on ImageNet-1K at a resolution of
$256\times256$. Images are center-cropped and resized before being encoded
into the latent space. We use a frozen DINOv2-B-reg encoder to provide patch-level targets and apply REPA with weight $\lambda=0.5$ at two
alignment layers. The transition point is $t_c=0.7$ in the
generation-progress clock used in this paper, which corresponds to $0.3$
in the reverse clock used by the implementation.

All models are optimized with AdamW using a global batch size of 256, no
weight decay, and $\beta_1=0.9$. For the 80-epoch setting, we use
$\beta_2=0.95$, with a learning rate of $2\times10^{-4}$ for the first
40 epochs and $2\times10^{-6}$ afterward. For the 800-epoch setting, we use
$\beta_2=0.999$, with a learning rate of $1\times10^{-4}$ for the first
400 epochs and $2\times10^{-6}$ for the remaining epochs. The complete
settings are summarized in Table~\ref{tab:architecture}.

\noindent\textbf{Sampling.}
We use the segmented JsFlow sampler with 250 steps: 175 steps before the
semantic transition and 75 steps afterward. After the semantic state reaches
its endpoint, it is kept fixed while the image state continues to evolve.
We use EMA model weights and generate 50,000 samples for FID evaluation.

JsFlow predicts the image and semantic velocities jointly. Since these two
components have different roles during generation, we apply separate CFG
scales:
\begin{equation}
\begin{aligned}
\widetilde{\mathbf{v}}^{\mathrm{img}}_t
&=
\mathbf{v}^{\mathrm{img}}_{u,t}
+w_1\left(
\mathbf{v}^{\mathrm{img}}_{c,t}
-\mathbf{v}^{\mathrm{img}}_{u,t}
\right),\\
\widetilde{\mathbf{v}}^{\mathrm{sem}}_t
&=
\mathbf{v}^{\mathrm{sem}}_{u,t}
+w_2\left(
\mathbf{v}^{\mathrm{sem}}_{c,t}
-\mathbf{v}^{\mathrm{sem}}_{u,t}
\right),
\end{aligned}
\label{eq:component_cfg}
\end{equation}
where $c$ and $u$ denote the class-conditional and unconditional predictions,
respectively. We set the image guidance scale to $w_1=3.0$ and the semantic
guidance scale to $w_2=1.25$. The smaller semantic guidance scale prevents
over-guidance of the semantic trajectory while retaining sufficiently strong
image-level class guidance.


%% file: sec/app/visual.tex
\clearpage
\begingroup
\raggedbottom

\setlength{\parindent}{0pt}
\setlength{\parskip}{0pt}
\setlength{\abovecaptionskip}{4pt}
\setlength{\belowcaptionskip}{0pt}



  \par\noindent
  \begin{minipage}{\linewidth}
    \centering
    \expandafter\def\csname @captype\endcsname{figure}%
    \includegraphics[width=\linewidth]{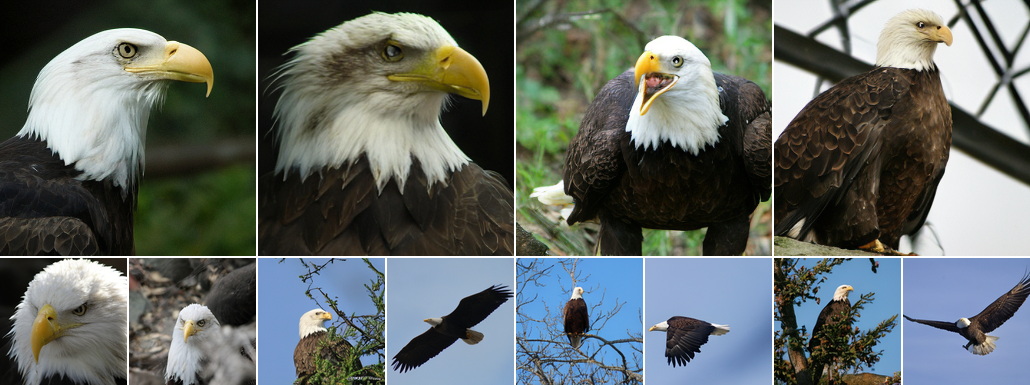}\par
    \caption[JsFlow samples for Bald eagle (22)]{%
      Selected samples from JsFlow with the LightningDiT-XL/1
      backbone after 4M training iterations, using classifier-free guidance with $w=3.0$.
      All images are generated with the ImageNet class label
      ``Bald eagle (22)''. %
    }
    \label{fig:jsflow-gallery-cfg-022_bald_eagle}
  \end{minipage}
  \par

\vspace{32pt}

  \par\noindent
  \begin{minipage}{\linewidth}
    \centering
    \expandafter\def\csname @captype\endcsname{figure}%
    \includegraphics[width=\linewidth]{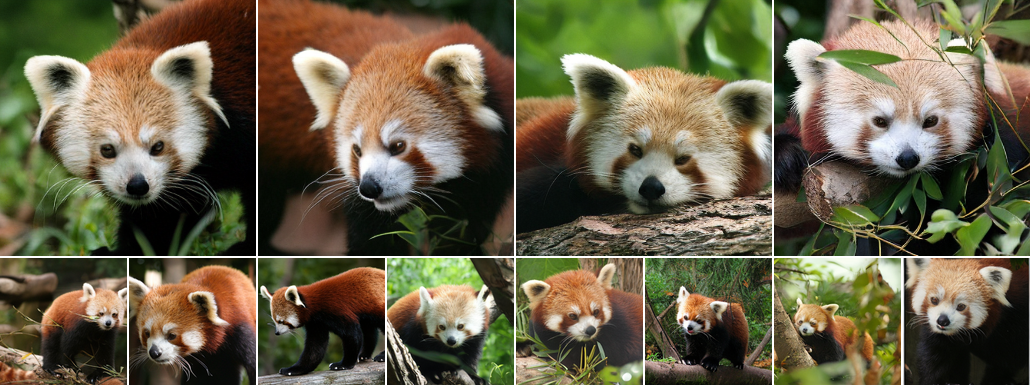}\par
    \caption[JsFlow samples for Red panda (387)]{%
      Selected samples from JsFlow with the LightningDiT-XL/1
      backbone after 4M training iterations, using classifier-free guidance with $w=3.0$.
      All images are generated with the ImageNet class label
      ``Red panda (387)''. %
    }
    \label{fig:jsflow-gallery-cfg-387_red_panda}
  \end{minipage}
  \par

\vspace{32pt}

  \par\noindent
  \begin{minipage}{\linewidth}
    \centering
    \expandafter\def\csname @captype\endcsname{figure}%
    \includegraphics[width=\linewidth]{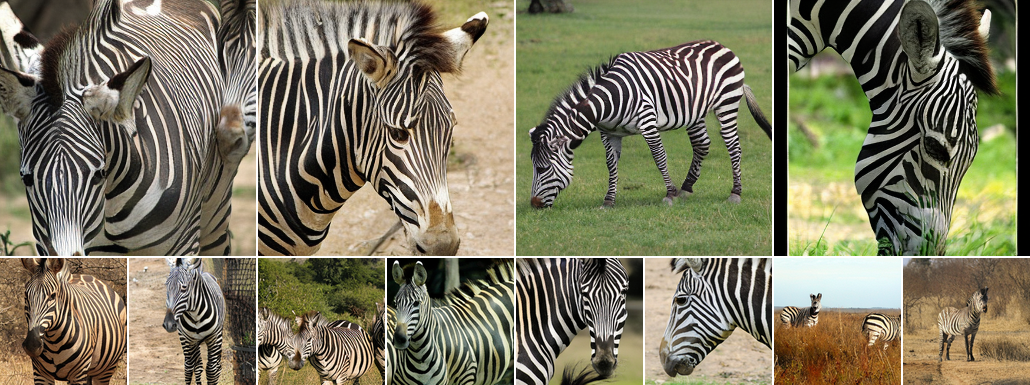}\par
    \caption[JsFlow samples for Zebra (340)]{%
      Selected samples from JsFlow with the LightningDiT-XL/1
      backbone after 4M training iterations, using classifier-free guidance with $w=3.0$.
      All images are generated with the ImageNet class label
      ``Zebra (340)''. %
    }
    \label{fig:jsflow-gallery-cfg-340_zebra}
  \end{minipage}
  \par

\clearpage


  \par\noindent
  \begin{minipage}{\linewidth}
    \centering
    \expandafter\def\csname @captype\endcsname{figure}%
    \includegraphics[width=\linewidth]{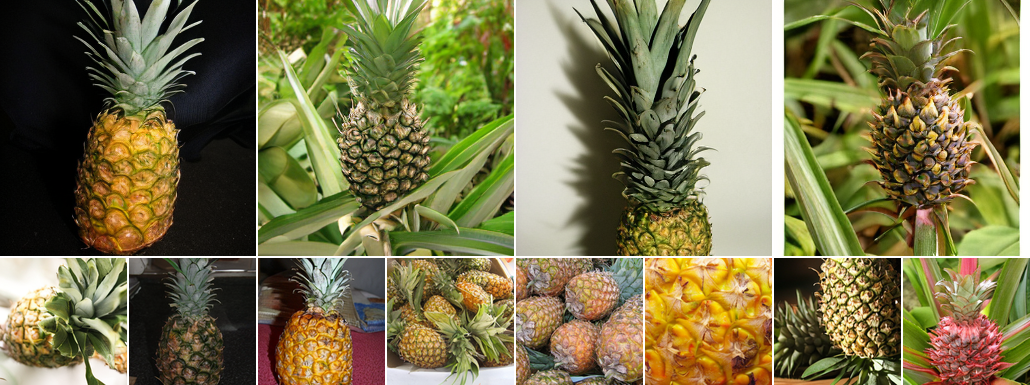}\par
    \caption[JsFlow samples for Pineapple (953)]{%
      Selected samples from JsFlow with the LightningDiT-XL/1
      backbone after 4M training iterations, using classifier-free guidance with $w=3.0$.
      All images are generated with the ImageNet class label
      ``Pineapple (953)''. %
    }
    \label{fig:jsflow-gallery-cfg-953_pineapple}
  \end{minipage}
  \par

\vspace{32pt}

  \par\noindent
  \begin{minipage}{\linewidth}
    \centering
    \expandafter\def\csname @captype\endcsname{figure}%
    \includegraphics[width=\linewidth]{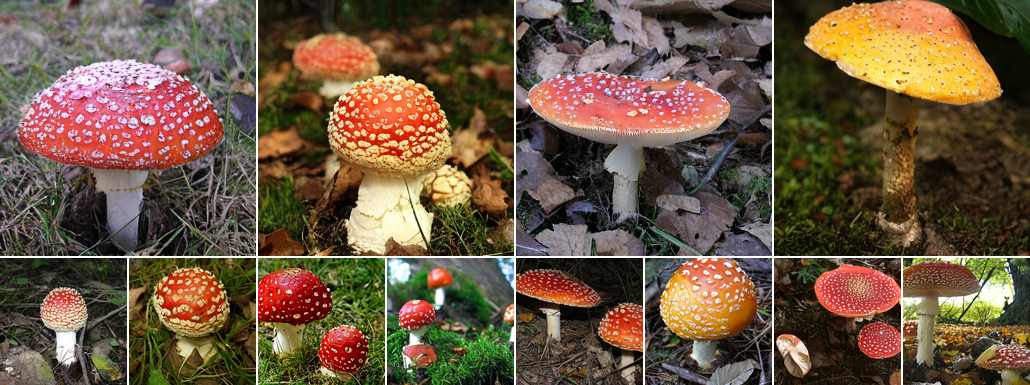}\par
    \caption[JsFlow samples for Agaric mushroom (992)]{%
      Selected samples from JsFlow with the LightningDiT-XL/1
      backbone after 4M training iterations, using classifier-free guidance with $w=3.0$.
      All images are generated with the ImageNet class label
      ``Agaric mushroom (992)''. %
    }
    \label{fig:jsflow-gallery-cfg-992_agaric}
  \end{minipage}
  \par

\vspace{32pt}

  \par\noindent
  \begin{minipage}{\linewidth}
    \centering
    \expandafter\def\csname @captype\endcsname{figure}%
    \includegraphics[width=\linewidth]{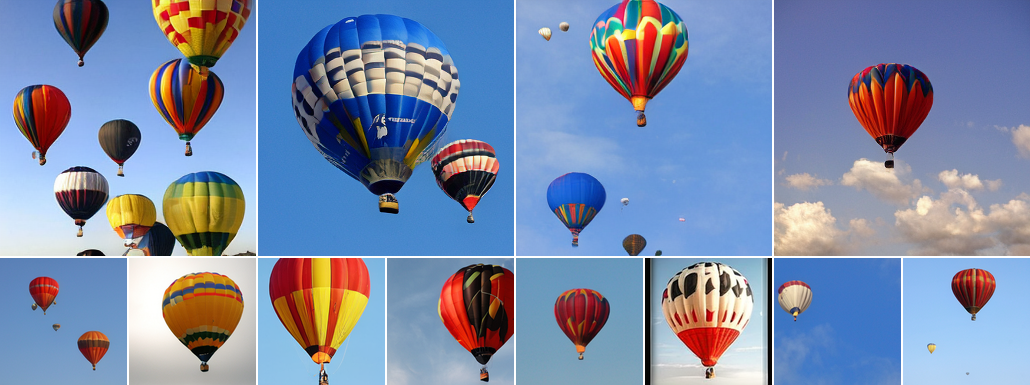}\par
    \caption[JsFlow samples for Hot-air balloon (417)]{%
      Selected samples from JsFlow with the LightningDiT-XL/1
      backbone after 4M training iterations, using classifier-free guidance with $w=3.0$.
      All images are generated with the ImageNet class label
      ``Hot-air balloon (417)''. %
    }
    \label{fig:jsflow-gallery-cfg-417_hot_air_balloon}
  \end{minipage}
  \par

\clearpage


  \par\noindent
  \begin{minipage}{\linewidth}
    \centering
    \expandafter\def\csname @captype\endcsname{figure}%
    \includegraphics[width=\linewidth]{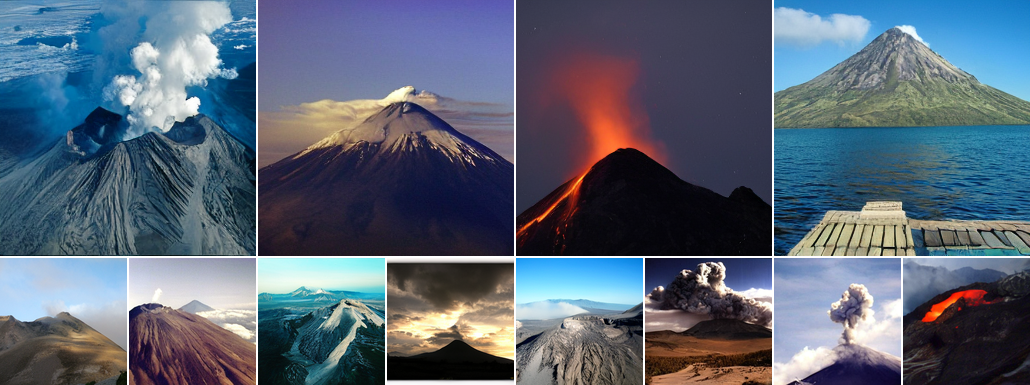}\par
    \caption[JsFlow samples for Volcano (980)]{%
      Selected samples from JsFlow with the LightningDiT-XL/1
      backbone after 4M training iterations, using classifier-free guidance with $w=3.0$.
      All images are generated with the ImageNet class label
      ``Volcano (980)''. %
    }
    \label{fig:jsflow-gallery-cfg-980_volcano}
  \end{minipage}
  \par

\vspace{32pt}

  \par\noindent
  \begin{minipage}{\linewidth}
    \centering
    \expandafter\def\csname @captype\endcsname{figure}%
    \includegraphics[width=\linewidth]{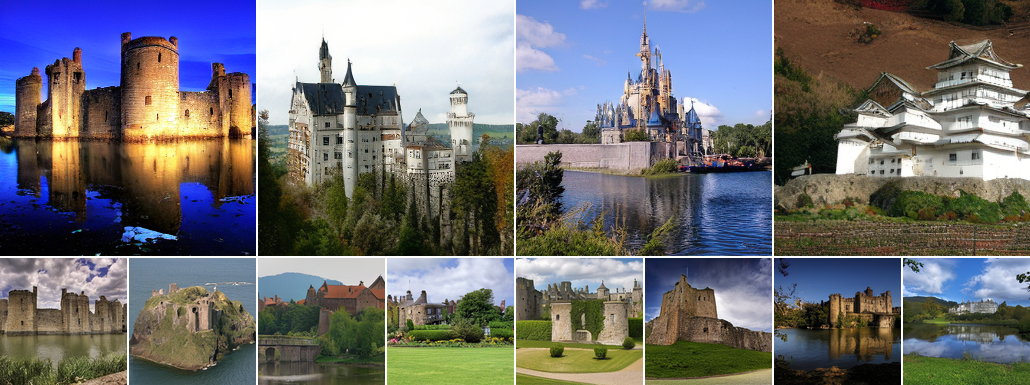}\par
    \caption[JsFlow samples for Castle (483)]{%
      Selected samples from JsFlow with the LightningDiT-XL/1
      backbone after 4M training iterations, using classifier-free guidance with $w=3.0$.
      All images are generated with the ImageNet class label
      ``Castle (483)''. %
    }
    \label{fig:jsflow-gallery-cfg-483_castle}
  \end{minipage}
  \par

\vspace{32pt}

  \par\noindent
  \begin{minipage}{\linewidth}
    \centering
    \expandafter\def\csname @captype\endcsname{figure}%
    \includegraphics[width=\linewidth]{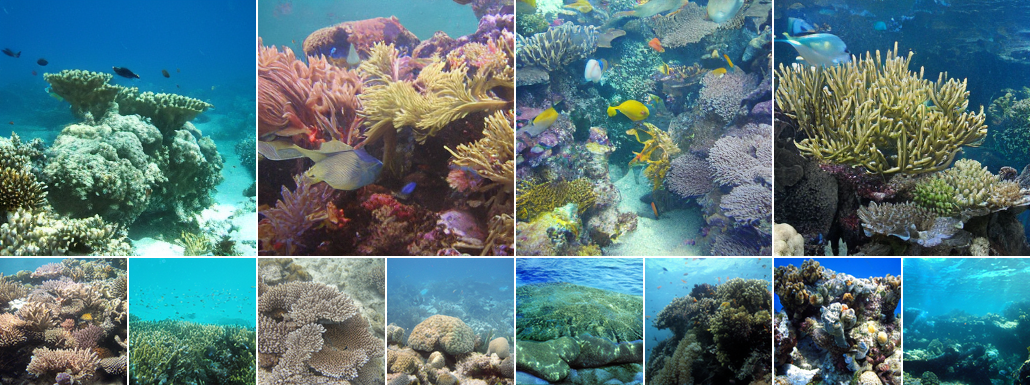}\par
    \caption[JsFlow samples for Coral reef (973)]{%
      Selected samples from JsFlow with the LightningDiT-XL/1
      backbone after 4M training iterations, using classifier-free guidance with $w=3.0$.
      All images are generated with the ImageNet class label
      ``Coral reef (973)''. %
    }
    \label{fig:jsflow-gallery-cfg-973_coral_reef}
  \end{minipage}
  \par

\clearpage


  \par\noindent
  \begin{minipage}{\linewidth}
    \centering
    \expandafter\def\csname @captype\endcsname{figure}%
    \includegraphics[width=\linewidth]{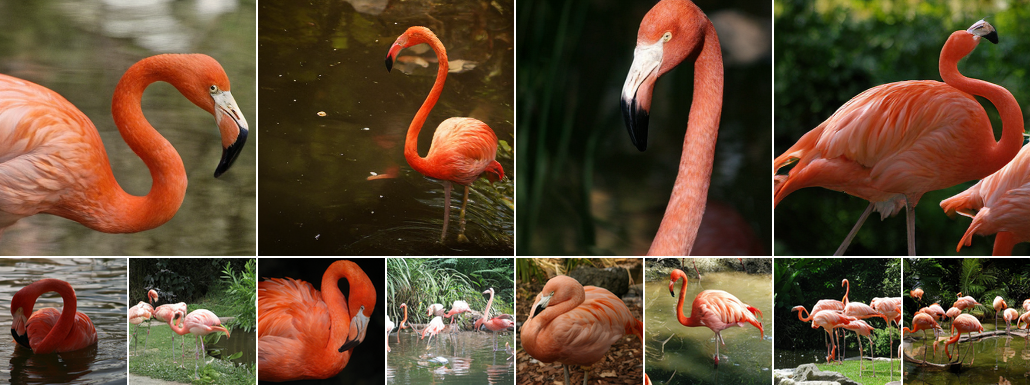}\par
    \caption[JsFlow samples for Flamingo (130)]{%
      Selected samples from JsFlow with the LightningDiT-XL/1
      backbone after 4M training iterations, without classifier-free guidance ($w=1.0$).
      All images are generated with the ImageNet class label
      ``Flamingo (130)''. %
    }
    \label{fig:jsflow-gallery-no_cfg-130_flamingo}
  \end{minipage}
  \par

\vspace{32pt}

  \par\noindent
  \begin{minipage}{\linewidth}
    \centering
    \expandafter\def\csname @captype\endcsname{figure}%
    \includegraphics[width=\linewidth]{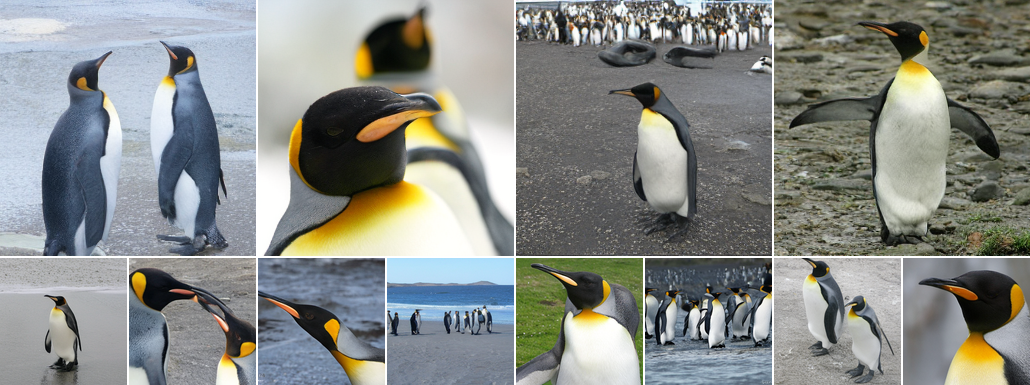}\par
    \caption[JsFlow samples for King penguin (145)]{%
      Selected samples from JsFlow with the LightningDiT-XL/1
      backbone after 4M training iterations, without classifier-free guidance ($w=1.0$).
      All images are generated with the ImageNet class label
      ``King penguin (145)''. %
    }
    \label{fig:jsflow-gallery-no_cfg-145_king_penguin}
  \end{minipage}
  \par

\vspace{32pt}

  \par\noindent
  \begin{minipage}{\linewidth}
    \centering
    \expandafter\def\csname @captype\endcsname{figure}%
    \includegraphics[width=\linewidth]{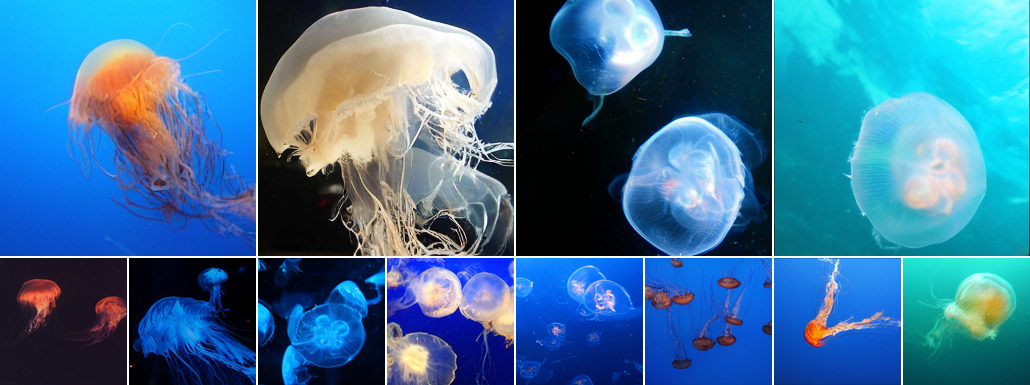}\par
    \caption[JsFlow samples for Jellyfish (107)]{%
      Selected samples from JsFlow with the LightningDiT-XL/1
      backbone after 4M training iterations, without classifier-free guidance ($w=1.0$).
      All images are generated with the ImageNet class label
      ``Jellyfish (107)''. %
    }
    \label{fig:jsflow-gallery-no_cfg-107_jellyfish}
  \end{minipage}
  \par

\clearpage


  \par\noindent
  \begin{minipage}{\linewidth}
    \centering
    \expandafter\def\csname @captype\endcsname{figure}%
    \includegraphics[width=\linewidth]{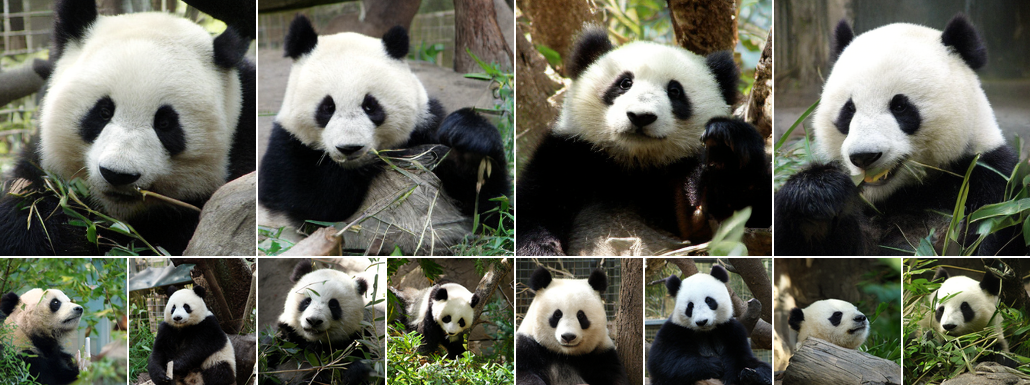}\par
    \caption[JsFlow samples for Giant panda (388)]{%
      Selected samples from JsFlow with the LightningDiT-XL/1
      backbone after 4M training iterations, without classifier-free guidance ($w=1.0$).
      All images are generated with the ImageNet class label
      ``Giant panda (388)''. %
    }
    \label{fig:jsflow-gallery-no_cfg-388_giant_panda}
  \end{minipage}
  \par

\vspace{32pt}

  \par\noindent
  \begin{minipage}{\linewidth}
    \centering
    \expandafter\def\csname @captype\endcsname{figure}%
    \includegraphics[width=\linewidth]{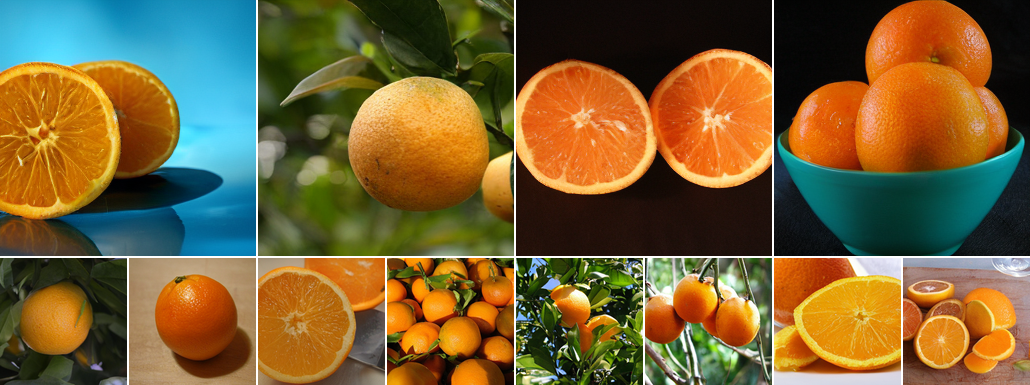}\par
    \caption[JsFlow samples for Orange (950)]{%
      Selected samples from JsFlow with the LightningDiT-XL/1
      backbone after 4M training iterations, without classifier-free guidance ($w=1.0$).
      All images are generated with the ImageNet class label
      ``Orange (950)''. %
    }
    \label{fig:jsflow-gallery-no_cfg-950_orange}
  \end{minipage}
  \par

\vspace{32pt}

  \par\noindent
  \begin{minipage}{\linewidth}
    \centering
    \expandafter\def\csname @captype\endcsname{figure}%
    \includegraphics[width=\linewidth]{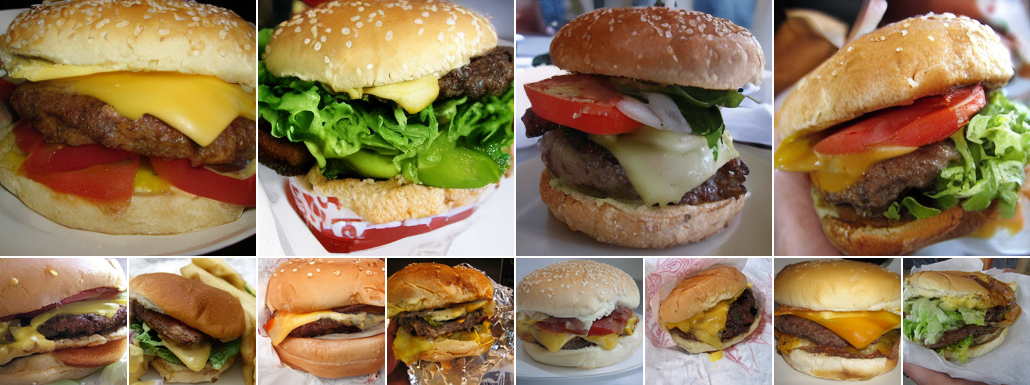}\par
    \caption[JsFlow samples for Cheeseburger (933)]{%
      Selected samples from JsFlow with the LightningDiT-XL/1
      backbone after 4M training iterations, without classifier-free guidance ($w=1.0$).
      All images are generated with the ImageNet class label
      ``Cheeseburger (933)''. %
    }
    \label{fig:jsflow-gallery-no_cfg-933_cheeseburger}
  \end{minipage}
  \par

\clearpage


  \par\noindent
  \begin{minipage}{\linewidth}
    \centering
    \expandafter\def\csname @captype\endcsname{figure}%
    \includegraphics[width=\linewidth]{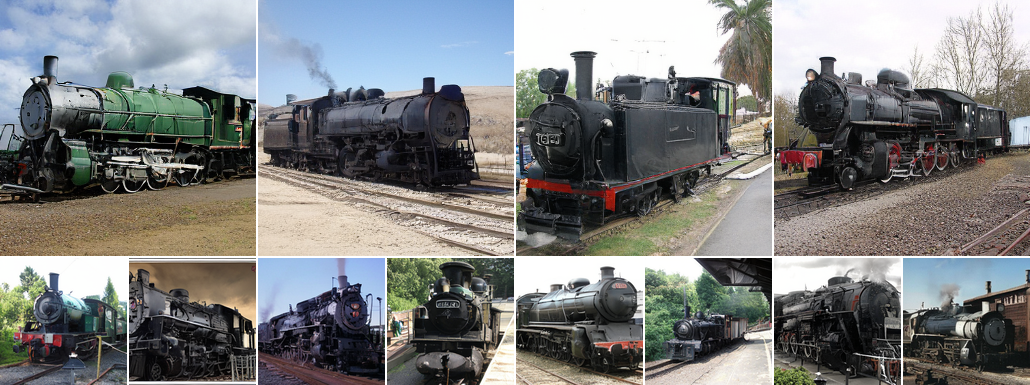}\par
    \caption[JsFlow samples for Steam locomotive (820)]{%
      Selected samples from JsFlow with the LightningDiT-XL/1
      backbone after 4M training iterations, without classifier-free guidance ($w=1.0$).
      All images are generated with the ImageNet class label
      ``Steam locomotive (820)''. %
    }
    \label{fig:jsflow-gallery-no_cfg-820_steam_locomotive}
  \end{minipage}
  \par

\vspace{32pt}

  \par\noindent
  \begin{minipage}{\linewidth}
    \centering
    \expandafter\def\csname @captype\endcsname{figure}%
    \includegraphics[width=\linewidth]{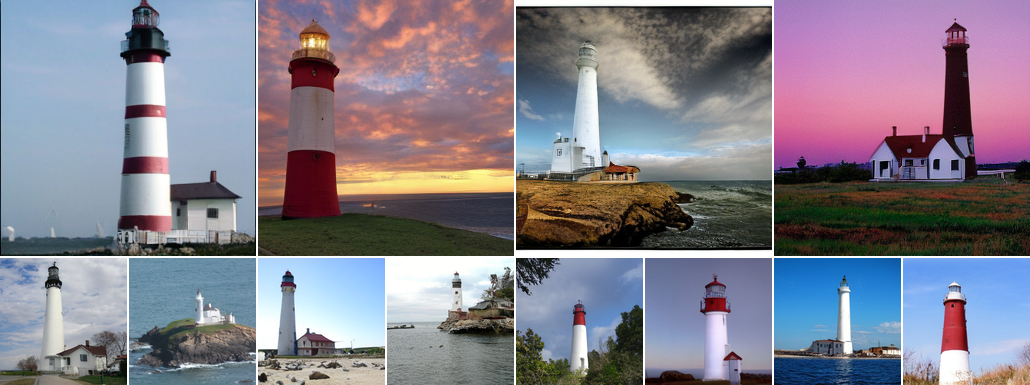}\par
    \caption[JsFlow samples for Lighthouse (437)]{%
      Selected samples from JsFlow with the LightningDiT-XL/1
      backbone after 4M training iterations, without classifier-free guidance ($w=1.0$).
      All images are generated with the ImageNet class label
      ``Lighthouse (437)''. %
    }
    \label{fig:jsflow-gallery-no_cfg-437_lighthouse}
  \end{minipage}
  \par

\vspace{32pt}

  \par\noindent
  \begin{minipage}{\linewidth}
    \centering
    \expandafter\def\csname @captype\endcsname{figure}%
    \includegraphics[width=\linewidth]{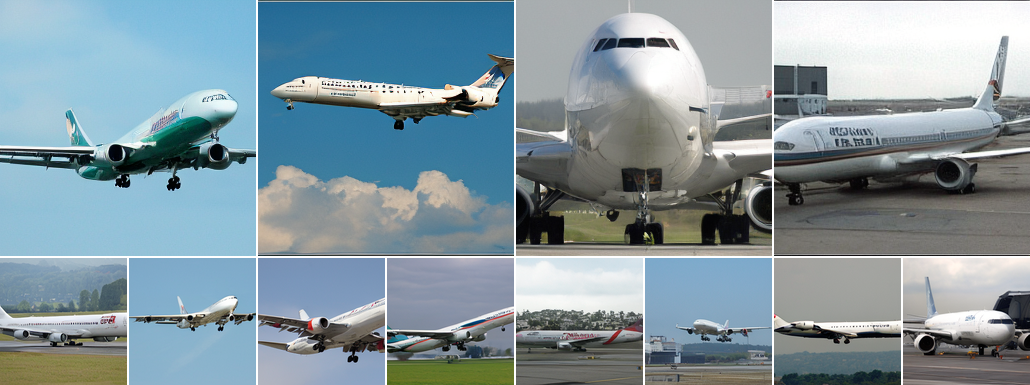}\par
    \caption[JsFlow samples for Airliner (404)]{%
      Selected samples from JsFlow with the LightningDiT-XL/1
      backbone after 4M training iterations, without classifier-free guidance ($w=1.0$).
      All images are generated with the ImageNet class label
      ``Airliner (404)''. %
    }
    \label{fig:jsflow-gallery-no_cfg-404_airliner}
  \end{minipage}
  \par

\clearpage
\endgroup